\documentclass{article}
\usepackage{iclr2027_conference,times}

\usepackage{graphicx}
\usepackage{url}

\usepackage{algorithm}
\usepackage{algorithmic}
\usepackage{booktabs}
\usepackage{amsmath}
\usepackage{amssymb}
\usepackage[table]{xcolor}
\usepackage{array}
\usepackage{longtable}
\usepackage{multirow}
\usepackage{makecell}
\usepackage{wrapfig}
\usepackage{pdflscape}
\usepackage[skins,breakable]{tcolorbox}
\usepackage{tikz}
\usetikzlibrary{arrows.meta,positioning,fit,backgrounds,calc,shapes.geometric}
\usepackage{pgfplots}
\pgfplotsset{compat=1.17}
\usepackage[hypertexnames=false,hidelinks]{hyperref}
\let\standardaddcontentsline\addcontentsline
\renewcommand{\addcontentsline}[3]{}

\renewenvironment{figure*}{\begin{figure}}{\end{figure}}

\definecolor{fgink}{HTML}{1A1A1A}
\definecolor{fgmute}{HTML}{8A8A8A}
\definecolor{fgbad}{HTML}{C0392B}
\definecolor{fggood}{HTML}{1F6F8B}
\definecolor{fgwarn}{HTML}{D98C1F}
\definecolor{fgfill}{HTML}{F2F2F2}

\newcommand{\sonos}{\textsc{SonoArena}}
\newcommand{\hydra}{\textsc{Hydra}}

\title{SonoArena: Formulating and Benchmarking
Agentic Decision-Making in Ultrasound Examination}

\author{%
\textbf{Anjie Le$^{1}$, Zhiyuan Zhu$^{2}$, Can Peng$^{1}$, Jacques Souquet$^{3}$,} \\
\textbf{Xin Yang$^{2}$, Cheng Ouyang$^{1}$, J. Alison Noble$^{1}$} \\
{\normalfont\small $^{1}$University of Oxford \quad
$^{2}$Shenzhen University \quad
$^{3}$eSonic Imaging}
}

\hypersetup{
  colorlinks=true,
  citecolor=fggood,
  linkcolor=fgink,
  urlcolor=fgink,
  filecolor=fgink,
  pdftitle={SonoArena: Formulating and Benchmarking Agentic Decision-Making in Ultrasound Examination},
  pdfauthor={Anjie Le, Zhiyuan Zhu, Can Peng, Jacques Souquet, Xin Yang, Cheng Ouyang, J. Alison Noble}
}

\iclrfinalcopy

\begin{document}

\maketitle

\begin{abstract}

Ultrasound examination is a sequential decision-making process: a sonographer interprets the evidence acquired so far, decides where to scan next, and stops once the evidence is sufficient. Previous work on ultrasound AI has largely overlooked this decision loop.
In this work, we formulate ultrasound examination as a partially observable Markov decision process (POMDP), in which diagnostic evidence is revealed only when the corresponding acquisition action is taken. Building on this formulation, we introduce \sonos{}, an interactive benchmark in which ultrasound agents sequentially acquire diagnostic evidence and decide what to report. We theoretically characterize the operating regimes of different policy types, which is then supported by the empirical results. We benchmark 24 Large Language Model (LLM)-based policy configurations, spanning general-purpose and task-trained policies.
The strongest task-trained policy outperforms the evaluated baselines overall, but remains below the reference, leaving room for more targeted training methods. These results demonstrate the necessity and feasibility of evaluating and training ultrasound agents not only by how well they interpret acquired observations, but also by whether they can make the right decision about what to acquire to support their conclusions.
Code is available at \url{https://github.com/ale256/SonoArena}.

\end{abstract}

\section{Introduction}

\begin{figure}[t]
\vspace{-6mm}
\centering
\includegraphics[width=0.97\linewidth,trim=0 0 0 7,clip]{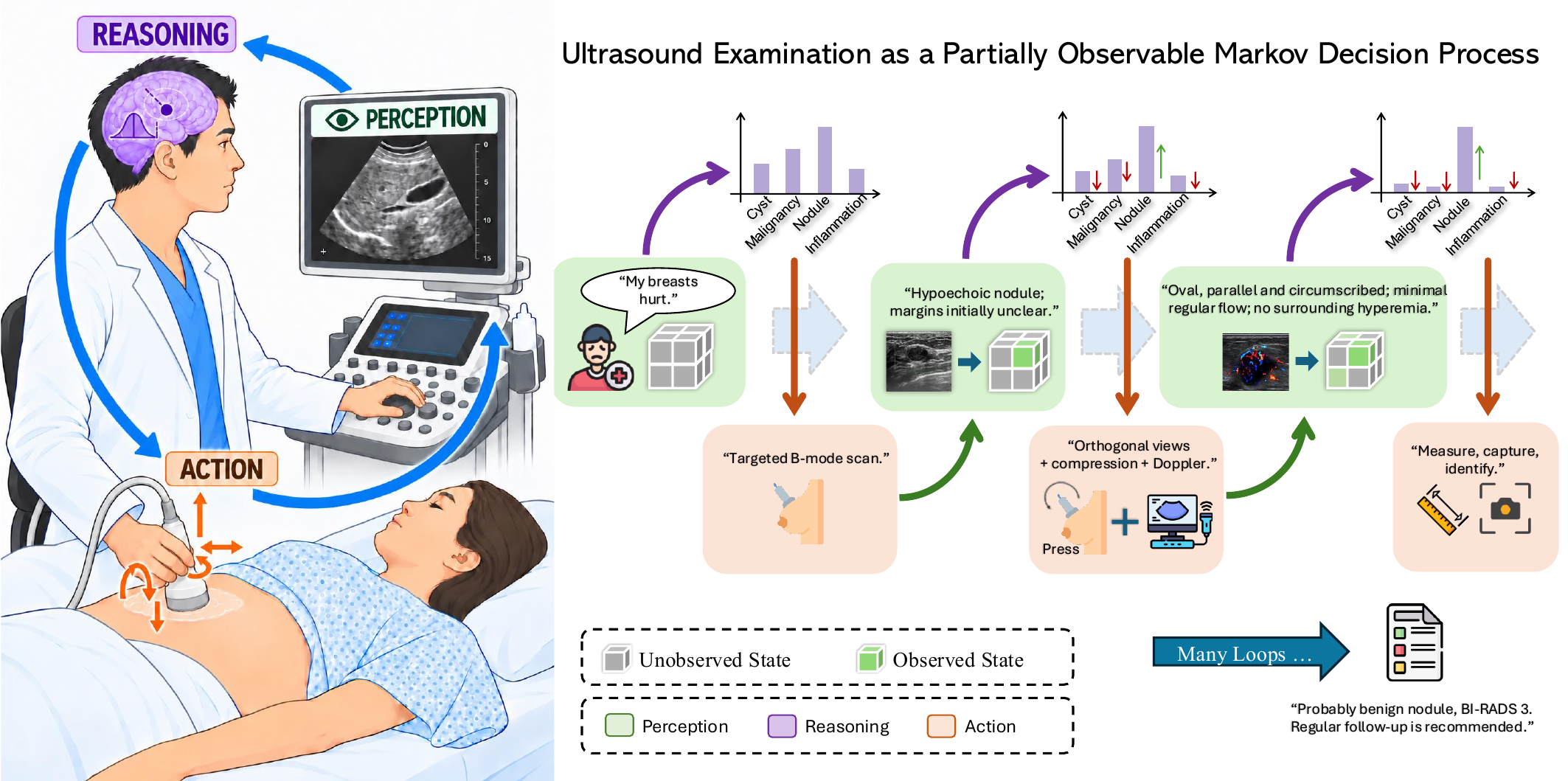}
\vspace{-4mm}
\caption{\textbf{Ultrasound examination as a POMDP.} The examiner
alternates among perception of the current view, a belief over findings not
yet observed, and the next acquisition action (left). Each scan reveals only
part of the latent state; subsequent actions are chosen from the updated
belief, and the loop repeats until the evidence licenses a report (right).
}
\label{fig:loop}
\vspace{-6mm}
\end{figure}

Ultrasound is among the most widely used imaging modalities, yet conducting an effective examination requires expertise that is often scarce, particularly in primary care, emergency medicine, and low-resource settings~\citep{andersen2019pocus,abrokwa2022taskshifting}.
Unlike radiography, CT, and MRI, where acquisition typically precedes
interpretation, ultrasound interleaves the two. In ultrasound, each image is an
examiner-selected view whose diagnostic content depends on probe position and
orientation. The examiner interprets
each view in real time, uses the evidence to select the next acquisition, and
stops when sufficient evidence has been collected. What can be diagnosed from an examination
therefore varies according to what has been acquired, while what should be acquired
depends on what has already been observed~\citep{activeus}. Ultrasound examination is thus not simply the interpretation of a given input, but a closed loop between evidence
acquisition and diagnostic reasoning (Figure~\ref{fig:loop}).

Despite this closed-loop nature, existing ultrasound AI captures only parts
of the examination loop. Vision models interpret pre-acquired images or
videos~\citep{u2bench,dolphin,usrg_standardized,breast_us_rg} while providing limited support for acquisition decisions.
Guidance and robotic systems pursue predefined views~\citep{echoworld,sonogym,
jiang2025towards,bi2026scanning} while overlooking the adaptive nature of acquisition which may affect diagnostic effectiveness.
Beyond ultrasound, interactive medical agents gather evidence through follow-up
questions, diagnostic tests, or record navigation~\citep{li2024mediq,
nori2025sequential,MedExAgent,ClinSeekAgent, qiu2025diagagent}, but they operate over high-level clinical decisions that require little physical interaction.
Taken together, prior work does not address the within-modality policy for ultrasound examination: selecting acquisition actions, deciding when to stop, and ensuring that each report claim is sufficiently supported. Detailed related work is deferred
to Appendix~\ref{sec:related}.
In ultrasound scanning, absence of evidence does not imply evidence of absence. An unobserved finding may be truly absent or merely missed, while adequate acquisition supports reporting absence and inadequate acquisition calls for reacquisition. Static evaluations fail to capture this dynamic nature of ultrasound examination.

To address this gap, we propose \sonos{}, an interactive benchmark that turns static ultrasound reports into a dynamic environment.
Given an indication and a limited budget, an agent can
acquire action-dependent evidence, decide when to stop, and
produce a diagnostic report within the environment. A post-hoc scoring pipeline evaluates the acquisition trajectory, verdict, and report.
Formally, we model ultrasound examination as a partially
observable Markov decision process (POMDP), whose latent state captures
patient findings and acoustic-window adequacy.
The formulation enables us to theoretically characterize the conditions for each type of policy to work more effectively:
when a typical patient
state dominates the prior and acquisitions are reliable, replaying a fixed
protocol has bounded loss; when an observation changes whether a later
acquisition is worthwhile, every predefined policy can incur non-zero loss.
Empirical evidence supports these analyses.

We benchmark 24 LLM-based policies, spanning general-purpose and
task-trained policies, alongside programmatic reference policies.
Performance varies across evidence acquisition, structured verdicts, and
free-text faithfulness. General-purpose LLM-based policies perform better in
settings that require redirection, but sometimes trail simple programmatic
policies when the scanning protocol is stable. Task-trained policies show the
reverse pattern: supervised fine-tuning (SFT) learns protocol following and reacquisition, while group relative policy optimization (GRPO)
recovers adaptation. This variation across examination
settings matches our theoretical analysis. Performance generally improves with backbone model scale, and no policy leads in every regime. Interestingly, better acquisition does not always yield a more
faithful report. Several agents that collect more evidence also add more
unsupported claims in free text. Task-trained policies make fewer such errors
despite having no dedicated objective for report faithfulness.

Together, our contributions are threefold:
\begin{enumerate}
\setlength{\itemsep}{0em}

\item \textbf{Problem formulation.}
We formulate ultrasound examination as a POMDP that separates patient findings
from acoustic-window adequacy, and characterize when fixed protocols suffice
and when observation-conditioned acquisition is required.

\item \textbf{\sonos{} benchmark.}
We introduce a closed-loop benchmark with three report-grounded families and a
synthetic stress test. It provides action-dependent observations and
counterfactual trajectories, and separately evaluates acquisition, verdicts,
and reports. The benchmark targets the reasoning layer
of ultrasound agents, with perception and probe control abstracted through the
observation interface.

\item \textbf{Policy diagnosis.}
Across 24 LLM-based policies and programmatic references, we show that policy
rankings vary across acquisition regimes and evaluation axes, exposing
complementary failures in general-purpose and task-trained policies.

\end{enumerate}

\section{SonoArena: Ultrasound Examination as a POMDP}
\label{sec:formulation}

\begin{figure}[t]
\centering
\vspace{-2mm}
\includegraphics[width=0.95\linewidth,trim={10 26 55 30},clip]{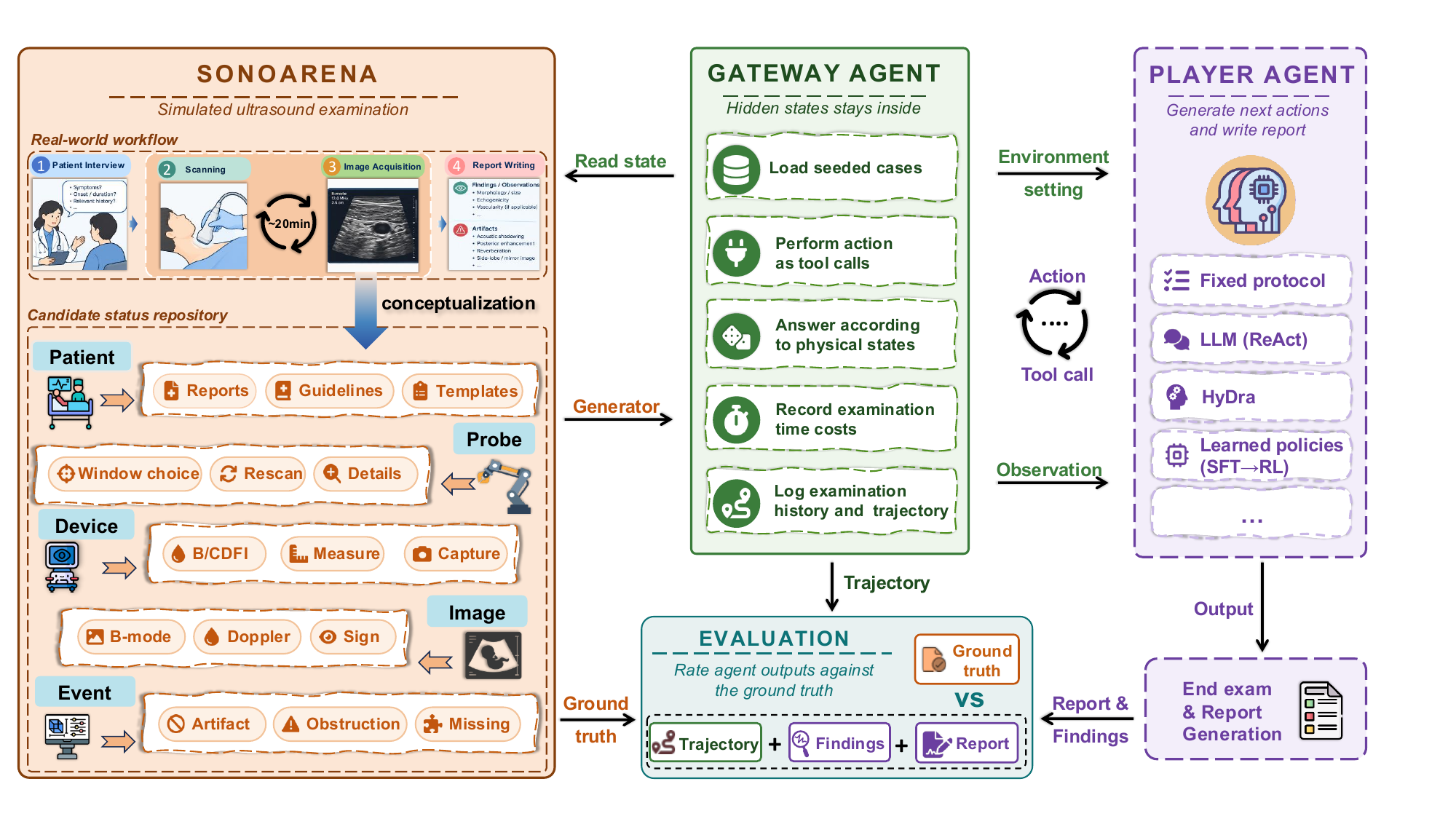}
\vspace{-2mm}
\caption{\textbf{SonoArena overview.} The environment separates patient
state, device controls, probe actions, ultrasound observations, and contingency
events. A gateway keeps the state hidden while executing the examination agent's tool
calls, metering time, and recording the episode. After termination, the scorer
evaluates the trajectory, structured findings, and report against ground truth.}
\vspace{-2mm}
\label{fig:sim}
\end{figure}

In this section, we formalize ultrasound examination as sequential decision-making
under partial observability, then describe how \sonos{} instantiates and
evaluates that process. Figure~\ref{fig:sim} summarizes the interaction: a
player requests scans through a gateway, receives the resulting evidence,
and eventually submits findings and a report. Section~\ref{sec:players} then develops a series of theoretical
analyses of player policies.

\subsection{Ultrasound Examination as a POMDP}
\label{sec:state}

A partially observable Markov decision process (POMDP) models sequential
decision-making when agents can reveal only parts of a hidden environment
through their actions and must infer its state from the resulting
observations~\citep{pomdp}.
It is specified by a tuple
$\mathcal{M}=(\mathcal{S},\mathcal{A},\mathcal{O},T,Z,R,b_0)$, consisting of state, action,
and observation spaces; transition and observation models; a reward; and an
initial belief. The interaction history
$h_t=(a_1,o_1,\ldots,a_t,o_t)$ induces a posterior belief
$b_t(s)=\Pr(s\mid h_t)$, which can be used for choosing
the next action.

Ultrasound has precisely this structure. The pathology is hidden, and even a
present finding may not be visible from every probe position. Each acquisition
therefore reveals only a window-dependent, imperfect view; and its result may
change where to scan next or what work-up is required.
Additional views can improve the report, but also consume the limited examination time.

Formally, the hidden patient state can be denoted by $s=(y,\Omega)$, where $y$ records which
findings are present, and $\Omega$ records whether each finding is visible
through each acoustic window. The action space $\mathcal{A}$ contains probe, device, work-up,
and terminal reporting actions. Each non-terminal action returns an observation
$o_t$, which accumulates in $h_t$.

We assume that pathology and acoustic access do not change during an examination,
therefore the transition model is the identity,
$T(s'\mid s,a)=\mathbf{1}[s'=s]$. Uncertainty lies in the observation model $Z(o\mid s,a)$. For a finding $i$
anatomically reachable from window $w$, we use
\[
\Pr(\text{sign}\mid y_i{=}1,\Omega_{wi}{=}1)=1-\beta_i,\quad
\Pr(\text{sign}\mid y_i{=}0,\Omega_{wi}{=}1)=0,\quad
\Pr(\text{sign}\mid y_i,\Omega_{wi}{=}0)=0.
\]
The parameter $\beta_i$ describes a stochastic miss that rescanning may
repair. When $\Omega_{wi}=0$, the finding remains invisible from window $w$
and must be sought from another window. Thus, failure to observe a sign can
mean either that the finding is absent or that the acquisition was
unsuccessful.

\label{sec:reward}
The terminal return trades report utility against acquisition cost:
\begin{equation}
R(s, \tau, \hat r)=\sum_{i=1}^{m}u(\hat r_i,y_i,\Omega_{\cdot i},h_T)
-\lambda\sum_{a\in\tau}c(a).
\label{eq:return}
\end{equation}
Here, $\hat r_i$ is the verdict for finding $i$, $h_T$ is the final
history with action sequence $\tau$,
and $\Omega_{\cdot i}=(\Omega_{wi})_{w\in\mathcal W}$ collects
this visibility across windows (\S\ref{sec:sim}).

\begin{wraptable}[9]{r}{0.48\textwidth}
    \vspace{-\baselineskip}
    \centering
    \vspace{-0.9\baselineskip}
    \caption{Core default parameters. }
    \label{tab:core-defaults}
    \setlength{\tabcolsep}{1.5pt}
    \scriptsize
    \resizebox{\linewidth}{!}{%
    \begin{tabular}{@{}lll@{}}
    \toprule
    Component & Parameter & Default \\
    \midrule
    Utility
    & $(u_{\rm TP},u_{\rm FP},u_{\rm FN},u_{\rm TN})$
    & $(10,-1,-19,2)$ \\
    & $(u^+_{\rm IND},u^-_{\rm IND},\phi)$
    & $(-3,-0.5,-3)$ \\
    & Biopsy threshold $p^\star$
    & $0.05$ \\
    \midrule
    Cost
    & Probe-time weight $\lambda$
    & $0.02$ \\
    & \makecell[l]{Budget for thyroid, breast,\\liver, and focused emergency}
    & $(192,160,152,240)$ \\
    \midrule
    Observation
    & Usable-plane probability
    & $0.9$ \\
    & Reveal probability (lesion/diffuse/flow)
    & $(0.5,0.8,0.7)$ \\
    \bottomrule
    \end{tabular}%
    }
\end{wraptable}

The utility $u$ evaluates each verdict against the hidden finding and the
acquired evidence. A negative verdict is licensed only by a usable plane from
a scanned window with $\Omega_{wi}=1$, whereas a positive verdict requires an
observed sign. Table~\ref{tab:core-defaults} summarizes the utility,
cost, budget, and observation parameters used in the main experiments.
Utilities are measured in units of one unnecessary biopsy; the miss penalty
is derived from an illustrative biopsy threshold. Full details are in
Appendices~\ref{app:reward} and~\ref{app:sim}.

The action cost $c(a)$ is probe time, and $\lambda$ is the probe-time weight.
The clinical indication defines the initial belief $b_0(y,\Omega)$, which is
updated from observations throughout the examination.

\subsection{Five Components of the Ultrasound World}
\label{sec:sim}

\sonos{} implements the model as a seeded, interactive ultrasound environment.
Its five components define the patient state, the action space and the possible observations.

\paragraph{Patient state $(y, \Omega)$.}
The variable $y_i\in\{0,1\}$ indicates whether finding $i$ is
present.
Let the family-level map $A_{wi}\in\{0,1\}$ indicate whether window $w$ anatomically
reaches finding $i$, and the patient-specific variable
$\omega_w\in\{0,1\}$ indicate whether that window is accessible. Their
product,
$
\Omega_{wi}=A_{wi}\omega_w,
$
determines whether finding $i$ can be revealed through $w$. In ultrasound examination,
for example, bowel gas may set $\omega_w=0$ even when $A_{wi}=1$.

\paragraph{Scanning actions.}
Scanning is the primary means of acquiring diagnostic evidence in ultrasound.
Automated scanning methods have focused on probe control and image
quality~\citep{echoworld,jiang2025towards,bi2026scanning}. We abstract these
low-level controls and evaluate whether the examination has acquired enough
diagnostic information. The action $\textsc{scan}(w)$ places the probe at
window $w$ and returns a survey view, which may reveal partial evidence. The
player can repeat the scan or move to another
window when the current one is inadequate. These are the examination-level
choices to ``keep scanning'' or ``look elsewhere.''

\paragraph{Ultrasound device actions.}
Device controls determine what anatomical information is acquired and which
views are retained as evidence. The device maintains an imaging mode
$\mu\in\{\text{B-mode},\text{CDFI}\}$. The action $\textsc{mode}(\mu)$
changes this mode, while $\textsc{capture}(w)$ stores an acquired view as evidence for the final
report.

\paragraph{Ultrasound observations.}
Ultrasound image interpretation is well studied~\citep{u2bench, usrg_standardized, dolphin}. To separate visual perception from planning, we
give every player the same natural-language interpretation of each acquired
image. The player decides whether the resulting evidence is diagnostically
adequate and uses it to write the report. It may also call
$\textsc{detail}(w)$ for morphological features or $\textsc{measure}(w)$ for
measurements.

\paragraph{Contingency events.}
At the start of each episode, the environment samples persistent access
obstacles into $\omega$ and then holds them fixed. The observation model $Z$
samples retryable misses and transient acquisition or device failures when an
action is executed. If the source report does not specify a counterfactual
outcome, declared and auditable rules supply it and such content is not treated
as observed ground truth. A shared seed governs all stochastic events, so
repeated actions remain meaningful and players can be compared under paired
conditions.

\subsection{Gateway and Evaluation}
\label{sec:gateway}

The gateway mediates all interaction between the player and the arena. At
reset, it loads a fixed case and seed while keeping the hidden state
$(y,\Omega)$ inside the environment. The player observes only the indication,
available tools, remaining budget, and action--observation history. For each
requested action, the gateway executes the corresponding tool call, applies
$T$ and $Z$, returns the observation, charges $cost(a)$, and records the
transition in the episode log. The episode ends when the player submits a
report or exhausts the budget.

\label{sec:evaluation}\label{sec:attributor}
Evaluation occurs after the episode and cannot influence the examination. The
scorer compares the hidden ground truth with three artifacts produced by the
player: the acquisition trajectory, structured findings, and the free-text
report. The trajectory records coverage, usable views, and acquisition time.
Structured findings determine the episode return $R$
(Eq.~\ref{eq:return}) and whether negative claims are licensed by the
acquired evidence. An LLM attributor parses the report into claims, which are
then checked by deterministic rules for unsupported or inconsistent content.
Details are in Appendix~\ref{app:artifacts}.

\section{Player Policies: Limits, References, and Learning}
\label{sec:players}

We investigate three aspects of player policies: (i) when adaptation is
necessary, (ii) what can serve as a reference when the optimal policy is
intractable, and (iii) whether a language model can learn such a policy.

\subsection{When Does Adaptivity Matter?}
\label{sec:conditions}
We begin by asking whether acquisition decisions need to depend on observations.
A \emph{fixed protocol} follows a predefined procedure, while an
\emph{adaptive policy} conditions its decisions on the interaction history.
We show that when a typical patient state
dominates the prior, a fixed protocol is near optimal. Let $V^\pi$ denote its expected return, $V^\star$ the
optimal value, and $\Delta$ the return range.

\noindent\textbf{Proposition 1 (Predictable examinations need little
adaptation).} \emph{Suppose one state $s^\star$ has prior probability at least
$1-\delta$, and its optimal noiseless trajectory contains $N$ observations,
each corrupted with probability at most $\beta$. Replaying that trajectory as
a fixed protocol $\pi_{\mathrm{OL}}$ gives}
\[
V^\star-V^{\pi_{\mathrm{OL}}}\le(\delta+N\beta)\Delta.
\]
When the typical state has high prior probability and acquisitions are
reliable, small $\delta$ and $\beta$ yield a small return gap
(proof in Appendix~\ref{app:prop}). This regime resembles screening
ultrasound, where clinicians apply a standardized protocol to a relatively
predictable population.

Fixed protocols become insufficient when an observation changes the value of a later
acquisition. Consider a cue observed at $w_0$, after which the policy may
acquire $w'$. Let $q$ denote the probability mass of states in which $w'$
reveals a present finding, $p$ the mass in which its $k'$ findings are absent,
and $e$ the remaining mass. Let $g$ and $g^-$ denote the corresponding gains
over abstention.

\noindent\textbf{Proposition 2 (Actionable observations require adaptation).}
\emph{If $w_0$ reaches neither the target finding nor those assessed at $w'$,
and prepending $w_0$ does not lower open-loop value, then every open-loop
policy $\pi$ satisfies}
\[
V^\star-V^\pi\ge
\min\!\left\{p\bigl(\lambda c(w')-k'g^-\bigr),
q\bigl(g-\lambda c(w')\bigr)\right\}-e\Delta.
\]
\emph{Observation error at most $\beta$ reduces this bound by at most
$\beta\Delta$.}

A fixed protocol must either always acquire $w'$ or always skip it. Always
acquiring $w'$ incurs excess cost $\lambda c(w')-k'g^-$ on the $p$ states;
always skipping it forfeits net diagnostic gain $g-\lambda c(w')$ on the $q$
states. An adaptive policy in contrast can follow the cue. This occurs in diagnostic examinations,
where a finding or a failed window may change the next action
(proof in Appendix~\ref{app:prop2}).

\subsection{Two References: Clairvoyance and \hydra}
\label{sec:hydra}
Evaluating and training adaptive policies requires tractable references. Since
computing $V^\star$ is generally intractable, we use a \emph{clairvoyant} policy as a
performance ceiling and a custom Hypothesis Driven Agent (\hydra{}) as an
executable teacher.

The \emph{clairvoyant} has access to the hidden state $(y,\Omega)$ and selects
the best route for that state. This yields a prize-collecting weighted
set-cover problem, which we solve exactly by exhaustively enumerating all
window subsets. We denote its maximum return by $\bar V$, then we have
\vspace{-1mm}
\[
V^\pi\le V^\star\le\bar V,
\qquad
\bar V-V^\pi=
\underbrace{\bar V-V^\star}_{\text{price of clairvoyance}}+
\underbrace{V^\star-V^\pi}_{\text{policy gap}}.
\]
\vspace{-4mm}

The clairvoyant policy observes the hidden state and therefore provides a
performance ceiling rather than realistic examination behavior. \hydra{}
receives no hidden-state information. It instead maintains a belief $b$ using
the observed history and the case generator. Let $U^\ast(b)$ denote the
maximum expected utility of reporting immediately under belief $b$. For each action $a$, \hydra{} considers plans of up to $M$ repeated looks
that stop at the first observed sign. Let $b_m^a$ denote the resulting belief
under a plan of $m$ looks. The expected value of information is
\[
\mathrm{EVOI}(a)
=
\max_{1\le m\le M}
\left\{
\mathbb{E}\!\left[U^\ast(b_m^a)\right]
-U^\ast(b)-\lambda m\,c(a)
\right\}.
\]
At each step, \hydra{} executes the action with the largest
positive EVOI, updates its belief, and replans. It stops when no acquisition
has positive EVOI or the budget is exhausted. We use $M=4$ in our experiments.

When $M=1$, this decision rule is Bayes-optimal under one-step lookahead by
construction. Such local optimality does not generally imply global
optimality. Several acquisitions that are individually unprofitable may
become valuable together, for example by crossing an evidence threshold or
revealing an accessible route across windows. Proposition~3 identifies a
canonical repeated-acquisition setting in which the one-step rule is
nevertheless globally optimal.

Consider one finding and one known-open window that can be scanned repeatedly.
Let $b$ be the prior probability that the finding is present, $\beta$ the miss
probability, $c$ the cost of one look,
$G=u_{\textsc{tp}}-u_{\textsc{fn}}$, and
$g=u_{\textsc{tp}}-u^{+}_{\textsc{ind}}$. Let $p^\dagger$ denote the reporting
threshold.

\noindent\textbf{Proposition 3 (Canonical repeated acquisition).}
\emph{For a policy that takes $n\ge1$ looks and reports \textsc{absent},}
\[
\bar V-V(n,\textsc{absent})
=
 b\!\left[
 \beta^nG
 + \lambda c\!\left(\frac{1-\beta^n}{1-\beta}-1\right)
 \right]
 +(1-b)(n-1)\lambda c.
\]
\emph{Moreover, if $p^\dagger(1-\beta)g>\lambda c$, then \hydra{} with
$M=1$ attains $V^\star$.}

The condition requires the expected gain from one more look to exceed its cost. Under this condition, \hydra{} attains the global optimum even when
the examination requires several looks. This guarantee does not extend to the
general multi-finding, multi-window setting, where threshold crossing,
uncertain access, and complementary acquisitions can make several
acquisitions jointly valuable. Appendix~\ref{app:sandwich} describes the effect of $M>1$ and the detailed
cost approximation used.

\subsection{Learning from Verifier Feedback}
\hydra{} depends on the simulator probabilities to maintain an explicit belief model. To
obtain a policy that acts from the interaction history without this belief
model, we train Qwen3-8B~\citep{yang2025qwen3technicalreport} in two stages. SFT imitates reference trajectories, and GRPO~\citep{shao2024grpo} subsequently optimizes the
policy using verifier feedback.

For each case, we generate stochastic trajectories with \hydra{} and a
programmatic policy, retain the trajectory with the higher return, and train
the model using response-masked cross-entropy. We then apply GRPO to rollouts
sampled from the SFT policy. All rollouts in a group share the same case $s$
and simulator seed. For rollout $j$, the verifier computes
\[
R_{sj}=R(s,\tau_j,\hat r_j),\qquad
A_{sj}=\frac{R_{sj}-\mu_s^R}{\sigma_s^R+10^{-4}},
\]
where $\mu_s^R$ and $\sigma_s^R$ are the within-group mean and standard
deviation of the return. The episode-level advantage $A_{sj}$ is assigned to
every decision turn. Sharing the case and simulator seed makes the update
compare alternative examinations under paired conditions.
Full training details are in Appendix~\ref{app:training}.

\section{Experimental Setup}
\label{sec:experiments}

\definecolor{skyblue}{RGB}{173,216,230}

\newcommand{\resultone}[1]{\begingroup\setlength{\fboxsep}{1pt}\colorbox{green!18}{\strut #1}\endgroup}
\newcommand{\resulttwo}[1]{\begingroup\setlength{\fboxsep}{1pt}\colorbox{purple!13}{\strut #1}\endgroup}
\newcommand{\resultthree}[1]{\begingroup\setlength{\fboxsep}{1pt}\colorbox{yellow!32}{\strut #1}\endgroup}

\begin{table*}[t]
\vspace{-5mm}
\caption{\textbf{Results of different policies on \sonos.} \resultone{Green} (1st), \resulttwo{purple}~(2nd), and \resultthree{yellow} (3rd) backgrounds are to distinguish the top three results. \colorbox{skyblue!90}{Darker blue} indicates better performance.}
\label{tab:main}
\centering
\setlength{\tabcolsep}{3pt}
\scriptsize
\resizebox{0.95\textwidth}{!}{%
\begin{tabular}{l|cccc|c|cccc}
\toprule
\multirow{2}{*}{\textbf{Policies}} &
\multicolumn{4}{c|}{\textbf{SonoScore by exam. family$\uparrow$ (based on trajectory)}} &
\multirow{2}{*}{\makecell{\textbf{Overall}\\\textbf{SonoScore $\uparrow$}}} &
\multicolumn{4}{c}{\textbf{Evidence (based on finding)}} \\
\cline{2-5}\cline{7-10}\addlinespace[2pt]
& \textbf{Thyroid }
& \textbf{Breast}
& \textbf{Liver}
& \textbf{Focused em.}
& & \textbf{Cov $\uparrow$}
& \textbf{U.N. $\downarrow$}
& \textbf{U.P. $\downarrow$}
& \textbf{Abst. $\downarrow$} \\[2pt]
\midrule
\multicolumn{10}{c}{\textit{Privileged References}} \\
\midrule
Executable Clairvoyant & 78.4{\tiny$\pm$0.2} & 83.6{\tiny$\pm$3.1} & 99.0{\tiny$\pm$0.4} & 74.2{\tiny$\pm$3.2} & 83.8{\tiny$\pm$1.5} & 86.4{\tiny$\pm$0.6} & 0.00{\tiny$\pm$0.00} & 0.00{\tiny$\pm$0.00} & 17.4{\tiny$\pm$0.7} \\
\hydra-Teacher & 59.4{\tiny$\pm$1.4} & 59.2{\tiny$\pm$3.3} & 94.8{\tiny$\pm$3.0} & 53.9{\tiny$\pm$0.7} & 66.8{\tiny$\pm$0.6} & 89.9{\tiny$\pm$0.5} & 0.00{\tiny$\pm$0.00} & 0.00{\tiny$\pm$0.00} & 24.4{\tiny$\pm$0.6} \\
\midrule
\multicolumn{10}{c}{\textit{Programmatic Policies}} \\
\midrule
Fixed protocol & 18.4{\tiny$\pm$4.0} & 29.7{\tiny$\pm$2.9} & 57.0{\tiny$\pm$2.3} & -2.1{\tiny$\pm$5.9} & 25.8{\tiny$\pm$2.3} & 70.3{\tiny$\pm$0.9} & 1.15{\tiny$\pm$0.04} & 0.00{\tiny$\pm$0.00} & 16.4{\tiny$\pm$0.2} \\
\;\;$+$ re-look $+$ abstain & {53.6{\tiny$\pm$3.7}} & {62.4{\tiny$\pm$1.9}} & 65.2{\tiny$\pm$0.3} & 4.8{\tiny$\pm$1.0} & 46.5{\tiny$\pm$0.8} & {78.3{\tiny$\pm$0.8}} & 0.00{\tiny$\pm$0.00} & 0.00{\tiny$\pm$0.00} & 63.0{\tiny$\pm$0.3} \\
\midrule
\multicolumn{10}{c}{\textit{General-Purpose LLM Policies}} \\
\midrule
\texttt{gpt-4o-mini} & 11.2{\tiny$\pm$4.1} & 21.5{\tiny$\pm$3.8} & 41.6{\tiny$\pm$2.5} & 20.6{\tiny$\pm$5.3} & \cellcolor{skyblue!22}23.7{\tiny$\pm$2.0} & 24.6{\tiny$\pm$0.9} & \resulttwo{0.01{\tiny$\pm$0.01}} & 0.08{\tiny$\pm$0.02} & 75.8{\tiny$\pm$0.6} \\
\texttt{gpt-5.4-mini} & 22.4{\tiny$\pm$4.9} & 30.7{\tiny$\pm$4.6} & 51.4{\tiny$\pm$3.5} & 40.9{\tiny$\pm$6.7} & \cellcolor{skyblue!37}36.4{\tiny$\pm$2.5} & 35.4{\tiny$\pm$1.2} & 0.13{\tiny$\pm$0.04} & 0.06{\tiny$\pm$0.02} & 63.2{\tiny$\pm$0.9} \\
\texttt{gpt-5.5} & 36.2{\tiny$\pm$8.6} & \resultthree{58.9{\tiny$\pm$4.9}} & \resultone{79.3{\tiny$\pm$3.2}} & 46.1{\tiny$\pm$2.1} & \cellcolor{skyblue!85}\resulttwo{55.1{\tiny$\pm$2.8}} & \resultone{79.8{\tiny$\pm$0.8}} & \resultone{0.00{\tiny$\pm$0.00}} & \resultone{0.00{\tiny$\pm$0.00}} & \resultone{23.3{\tiny$\pm$0.5}} \\
\texttt{claude-sonnet-4-6} & 21.7{\tiny$\pm$5.9} & 37.5{\tiny$\pm$5.7} & 68.2{\tiny$\pm$6.9} & \resulttwo{57.4{\tiny$\pm$5.6}} & \cellcolor{skyblue!54}46.2{\tiny$\pm$3.0} & 59.5{\tiny$\pm$1.8} & 0.13{\tiny$\pm$0.03} & \resultthree{{0.02{\tiny$\pm$0.01}}} & 40.9{\tiny$\pm$1.2} \\
\texttt{claude-sonnet-5} & 25.4{\tiny$\pm$4.9} & 38.0{\tiny$\pm$5.7} & 63.2{\tiny$\pm$7.0} & 49.6{\tiny$\pm$6.3} & \cellcolor{skyblue!49}44.1{\tiny$\pm$3.0} & 66.4{\tiny$\pm$1.6} & 0.13{\tiny$\pm$0.04} & 0.04{\tiny$\pm$0.02} & 34.4{\tiny$\pm$1.1} \\
\texttt{claude-opus-5} & 29.5{\tiny$\pm$5.6} & 44.4{\tiny$\pm$5.5} & 72.5{\tiny$\pm$7.1} & \resultone{64.2{\tiny$\pm$5.7}} & \cellcolor{skyblue!73}52.7{\tiny$\pm$3.0} & 63.9{\tiny$\pm$1.7} & 0.03{\tiny$\pm$0.02} & \resultthree{0.02{\tiny$\pm$0.01}} & 38.3{\tiny$\pm$1.1} \\
\texttt{gemini-3.1-pro} & 35.1{\tiny$\pm$8.1} & 46.3{\tiny$\pm$8.9} & \resultthree{75.9{\tiny$\pm$1.7}} & {49.8{\tiny$\pm$7.8}} & \cellcolor{skyblue!70}{51.8{\tiny$\pm$4.7}} & 74.6{\tiny$\pm$3.1} & \resulttwo{0.01{\tiny$\pm$0.00}} & \resulttwo{0.01{\tiny$\pm$0.00}} & 27.7{\tiny$\pm$2.7} \\
\texttt{gemini-3.8-flash} & 20.1{\tiny$\pm$6.2} & 55.2{\tiny$\pm$6.3} & \resulttwo{77.9{\tiny$\pm$8.0}} & 54.6{\tiny$\pm$6.0} & \cellcolor{skyblue!71}{52.0{\tiny$\pm$3.3}} & \resulttwo{76.5{\tiny$\pm$1.4}} & \resultthree{0.02{\tiny$\pm$0.01}} & \resulttwo{0.01{\tiny$\pm$0.01}} & \resultthree{26.3{\tiny$\pm$1.0}} \\

\texttt{grok-4.6} & 38.0{\tiny$\pm$5.8} & 52.4{\tiny$\pm$6.4} & 70.3{\tiny$\pm$5.9} & 48.6{\tiny$\pm$5.5} & \cellcolor{skyblue!72}52.3{\tiny$\pm$3.0} & 73.3{\tiny$\pm$1.3} & \resulttwo{0.01{\tiny$\pm$0.01}} & 0.04{\tiny$\pm$0.03} & 27.6{\tiny$\pm$1.3} \\
\texttt{glm-5.3} & 40.7{\tiny$\pm$5.8} & 44.6{\tiny$\pm$7.1} & 74.3{\tiny$\pm$5.9} & \resultthree{56.3{\tiny$\pm$5.8}} & \cellcolor{skyblue!79}\resultthree{54.0{\tiny$\pm$3.1}} & \resultthree{75.5{\tiny$\pm$1.3}} & \resultthree{0.02{\tiny$\pm$0.01}} & \resulttwo{0.01{\tiny$\pm$0.01}} & 26.9{\tiny$\pm$1.2} \\
\texttt{kimi-k3} & 28.7{\tiny$\pm$11.4} & 23.0{\tiny$\pm$8.1} & 72.3{\tiny$\pm$9.1} & 53.1{\tiny$\pm$9.5} & \cellcolor{skyblue!49}44.3{\tiny$\pm$4.8} & 72.4{\tiny$\pm$2.2} & \resultthree{0.02{\tiny$\pm$0.01}} & \resultone{0.00{\tiny$\pm$0.00}} & 29.7{\tiny$\pm$2.1} \\
\texttt{doubao-seed-2.0-pro} & 0.1{\tiny$\pm$8.8} & 19.6{\tiny$\pm$8.5} & 56.8{\tiny$\pm$8.9} & 33.6{\tiny$\pm$13.3} & \cellcolor{skyblue!26}27.5{\tiny$\pm$5.0} & 54.0{\tiny$\pm$1.9} & \resultthree{0.02{\tiny$\pm$0.02}} & \resultone{0.00{\tiny$\pm$0.00}} & 49.9{\tiny$\pm$1.9} \\
\texttt{deepseek-v4-pro} (thinking off) & 25.0{\tiny$\pm$3.6} & 25.9{\tiny$\pm$1.7} & 44.1{\tiny$\pm$1.9} & {35.4{\tiny$\pm$2.6}} & \cellcolor{skyblue!32}32.6{\tiny$\pm$0.5} & 33.4{\tiny$\pm$3.6} & \resulttwo{0.01{\tiny$\pm$0.01}} & 0.25{\tiny$\pm$0.11} & 64.9{\tiny$\pm$4.7} \\
\texttt{qwen3.6-plus} (thinking off) & 17.6{\tiny$\pm$11.1} & 24.2{\tiny$\pm$7.0} & 68.7{\tiny$\pm$1.9} & 23.9{\tiny$\pm$3.1} & \cellcolor{skyblue!33}33.6{\tiny$\pm$3.3} & 44.2{\tiny$\pm$1.9} & 0.18{\tiny$\pm$0.10} & 0.08{\tiny$\pm$0.01} & 56.0{\tiny$\pm$3.6} \\
\texttt{qwen3.7-plus} (thinking off) & 12.4{\tiny$\pm$12.3} & 23.1{\tiny$\pm$8.4} & 67.5{\tiny$\pm$0.8} & 31.6{\tiny$\pm$1.5} & \cellcolor{skyblue!33}33.7{\tiny$\pm$4.6} & 45.6{\tiny$\pm$1.7} & 0.17{\tiny$\pm$0.11} & 0.06{\tiny$\pm$0.01} & 55.3{\tiny$\pm$4.1} \\
\texttt{qwen3.8-max} (thinking off) & \resultthree{42.6{\tiny$\pm$4.1}} & 45.8{\tiny$\pm$4.3} & 70.2{\tiny$\pm$5.6} & 47.8{\tiny$\pm$5.0} & \cellcolor{skyblue!69}51.6{\tiny$\pm$2.4} & 58.7{\tiny$\pm$1.5} & 0.04{\tiny$\pm$0.02} & 0.03{\tiny$\pm$0.01} & 42.0{\tiny$\pm$1.0} \\
\midrule
\texttt{Qwen3-1.7B} & 4.7{\tiny$\pm$1.5} & 8.3{\tiny$\pm$2.5} & 32.0{\tiny$\pm$2.1} & 2.3{\tiny$\pm$5.0} & \cellcolor{skyblue!13}11.8{\tiny$\pm$1.5} & 11.3{\tiny$\pm$0.3} & 0.52{\tiny$\pm$0.07} & 0.29{\tiny$\pm$0.01} & 78.6{\tiny$\pm$0.6} \\
\texttt{Qwen3-4B} & 6.1{\tiny$\pm$0.3} & 25.8{\tiny$\pm$1.7} & 38.3{\tiny$\pm$0.5} & 10.3{\tiny$\pm$1.7} & \cellcolor{skyblue!19}20.1{\tiny$\pm$0.3} & 18.1{\tiny$\pm$0.0} & 0.06{\tiny$\pm$0.02} & 0.24{\tiny$\pm$0.02} & 83.6{\tiny$\pm$0.6} \\
\texttt{Qwen3-8B} & 10.1{\tiny$\pm$0.9} & 27.9{\tiny$\pm$1.1} & 45.5{\tiny$\pm$1.3} & 17.1{\tiny$\pm$2.4} & \cellcolor{skyblue!24}25.2{\tiny$\pm$0.7} & 28.4{\tiny$\pm$0.9} & 0.30{\tiny$\pm$0.03} & 0.18{\tiny$\pm$0.02} & 67.2{\tiny$\pm$0.6} \\
\texttt{Qwen3-14B} & 14.7{\tiny$\pm$1.8} & 25.9{\tiny$\pm$3.5} & 52.4{\tiny$\pm$1.1} & 24.1{\tiny$\pm$4.2} & \cellcolor{skyblue!28}29.3{\tiny$\pm$0.5} & 41.9{\tiny$\pm$0.7} & 0.18{\tiny$\pm$0.04} & 0.17{\tiny$\pm$0.04} & 56.4{\tiny$\pm$0.6} \\
\texttt{Qwen3-30B-A3B} & 16.9{\tiny$\pm$2.2} & 21.6{\tiny$\pm$1.0} & 40.2{\tiny$\pm$0.3} & 13.3{\tiny$\pm$2.4} & \cellcolor{skyblue!22}23.0{\tiny$\pm$0.6} & 21.3{\tiny$\pm$0.3} & 0.19{\tiny$\pm$0.00} & 0.16{\tiny$\pm$0.01} & 76.5{\tiny$\pm$0.5} \\
\midrule
\multicolumn{10}{c}{\textit{Task-Trained LLM Policies (\texttt{Qwen3-8B})}} \\
\midrule
SFT & \resulttwo{52.5{\tiny$\pm$1.2}} & \resultone{63.9{\tiny$\pm$0.4}} & 59.7{\tiny$\pm$1.5} & 5.7{\tiny$\pm$1.4} & \cellcolor{skyblue!52}45.5{\tiny$\pm$0.8} & 72.7{\tiny$\pm$0.2} & \resultthree{0.02{\tiny$\pm$0.00}} & 0.10{\tiny$\pm$0.03} & 58.7{\tiny$\pm$1.3} \\
GRPO & 17.8{\tiny$\pm$2.2} & 33.6{\tiny$\pm$1.2} & 47.7{\tiny$\pm$1.3} & 17.6{\tiny$\pm$5.9} & \cellcolor{skyblue!28}29.2{\tiny$\pm$1.4} & 33.3{\tiny$\pm$0.7} & 0.19{\tiny$\pm$0.03} & 0.17{\tiny$\pm$0.02} & 64.4{\tiny$\pm$0.7} \\
SFT $\rightarrow$ GRPO & \resultone{59.2{\tiny$\pm$1.9}} & \resulttwo{63.8{\tiny$\pm$0.3}} & {72.5{\tiny$\pm$2.6}} & 28.6{\tiny$\pm$1.8} & \cellcolor{skyblue!90}\resultone{56.0{\tiny$\pm$0.7}} & 74.5{\tiny$\pm$0.3} & 0.08{\tiny$\pm$0.01} & 0.12{\tiny$\pm$0.01} & \resulttwo{23.4{\tiny$\pm$0.3}} \\
\bottomrule
\end{tabular}}

\vspace{-5mm}

\end{table*}

\paragraph{Datasets.}
We evaluate four ultrasound examination families: thyroid, breast, liver, and
focused emergency, including eFAST~\citep{aium_efast2023} and
RUSH~\citep{acep_rush}. The first three use the official train/test splits of three
public structured-report datasets~\citep{li2024ultrasound}, comprising
$1{,}399/412$, $1{,}256/395$, and $498/168$ cases, respectively.
Focused emergency is a
synthetic stress test with $60/60$ train/test cases.
Experiments are conducted on three random seeds. For each seed, we
sample 100 test cases for each report family and 60 for focused emergency, use the source reports to define the hidden findings,
and sample clinical indications and acoustic-access events. Appendix~\ref{app:sim}
describes the construction process.

\paragraph{Policies.}
All evaluated agents receive the same indication, tools, observations,
and budget. We evaluate three groups: (i) \emph{programmatic policies},
including a fixed protocol and a stronger variant that reacquires unusable
views and abstains from unsupported negative findings; (ii)
\emph{general-purpose LLM-based policies}, implemented by placing each
general-purpose LLM in the same ReAct agent harness to select actions, observe
the results, and decide whether to continue or produce the final structured
findings and report (models listed in Table~\ref{tab:main}, harness details in Appendix~\ref{app:llm-harness}); and (iii)
\emph{task-trained LLM-based policies} using \texttt{Qwen3-8B}. We evaluate the base model,
SFT, GRPO applied directly to the base model, and
SFT$\rightarrow$GRPO. Section~\ref{sec:players} describes the training
methods, with hyperparameters in Appendix~\ref{app:training}. We also report
two privileged references: \hydra-Teacher, the planner from
Section~\ref{sec:hydra} supplied with the true observation parameters, and the
executable clairvoyant policy that can read the hidden patient state.

\paragraph{Evaluation.}
We run experiments across three random seeds.
Our primary metric, \underline{SonoScore}, normalizes the terminal return in
Eq.~(\ref{eq:return}). For each case, the floor is
the return of always abstaining, and the ceiling is the return of the analytical clairvoyant policy computed from the hidden state under first-look success at each
selected adequate window. Within each family, we average the policy, floor,
and ceiling returns over cases and compute
\[
\mathrm{SonoScore}
=100\,\frac{\bar R_\pi-\bar R_{\rm floor}}
{\bar R_{\rm ceiling}-\bar R_{\rm floor}}.
\]
Thus, $0$ matches abstention and $100$ matches the clairvoyant ceiling.
The \underline{Overall SonoScore} is the unweighted mean of the four families. 
We also report \underline{evidence coverage}
(\emph{Cov}), the fraction of diagnostic questions supported by a usable
plane from an adequate window in the trajectory. For structured findings, we report the numbers of \underline{unsupported negative} and
\underline{unsupported positive} verdicts (\emph{U.N.}/\emph{U.P.}) per examination, together with the \underline{abstention rate} (\emph{Abst.}) defined as the percentage of findings reported as indeterminate. For free-text reports, we measure \underline{unsupported negatives}
(\emph{U.N.}), \underline{contradictions} (\emph{Contr.}), and
\underline{undeclared claims} (\emph{U.C.}) compared with the scanning trajectory and structured findings. These metrics capture
distinct forms of hallucination in the generated report.
These report-level metrics depend on the frozen LLM
attributor (Section~\ref{sec:evaluation}), whereas SonoScore, coverage and the
structured-finding metrics do not.
Appendix~\ref{app:attributor-reliability} reports the attributor's precision
and recall on synthetic reports with known answers, and shows how these
metrics change when the attributor is replaced.
We also monitor \underline{documentation quality} (\emph{Q.C.}) using the official
clinical quality-control checklist (Appendix~\ref{app:ultrasound-qc}).
Full metric definitions and computation details are in Appendix~\ref{app:artifacts}.

\section{Results}
\label{sec:results}

\begin{table*}[t]

    \vspace{-5mm}

    \caption{\textbf{Report generation on \sonos.} \resultone{Green} (1st), \resulttwo{purple}~(2nd), and \resultthree{yellow} (3rd) backgrounds are to distinguish the top three results. \colorbox{skyblue!90}{Darker blue} indicates better Q.C.}

    \label{tab:report}

    \centering

    \setlength{\tabcolsep}{4pt}

    \scriptsize

    \resizebox{0.82\textwidth}{!}{%

    \begin{tabular}{l|cccc|cccc}

    \toprule

    \multirow{2}{*}{\textbf{Policies}} &

    \multicolumn{4}{c|}{\textbf{U.N. by exam. family $\downarrow$ (based on report)} } &

    \multicolumn{4}{c}{\textbf{Overall (based on report)}} \\

    \cline{2-5}\cline{6-9}\addlinespace[2pt]

    & \textbf{Thyroid} & \textbf{Breast} & \textbf{Liver} & \textbf{Focused em.} & \textbf{U.N.$\downarrow$} & \textbf{Contr.\ $\downarrow$} & \textbf{U. C.\ $\downarrow$} & \textbf{Q.C. $\uparrow$} \\

    \midrule

    \multicolumn{9}{c}{\textit{General-Purpose LLM Policies}} \\

    \midrule

    \texttt{gpt-4o-mini} & \resultthree{0.04} & 0.10 & \resulttwo{0.01} & 0.15 & \resulttwo{0.07} & \resultthree{1.8} & \resulttwo{0.6} & \cellcolor{skyblue!42}66.5 \\

    \texttt{gpt-5.4-mini} & 1.83 & 0.79 & 0.69 & 0.63 & 1.04 & 15.4 & 9.1 & \cellcolor{skyblue!51}70.9 \\

    \texttt{gpt-5.5} & 0.64 & 0.67 & 0.43 & 1.75 & 0.74 & 26.5 & 5.1 & \cellcolor{skyblue!52}71.1 \\

    \texttt{claude-sonnet-4-6} & 0.97 & 0.74 & 0.26 & 0.28 & 0.59 & 15.1 & 6.1 & \cellcolor{skyblue!64}75.0 \\

    \texttt{claude-sonnet-5} & 1.27 & 1.02 & 0.49 & 0.28 & 0.82 & 19.1 & 3.6 & \cellcolor{skyblue!71}76.8 \\

    \texttt{claude-opus-5} & 0.49 & 0.46 & \resultthree{0.03} & 0.35 & 0.33 & 20.3 & 1.6 & \cellcolor{skyblue!67}75.8 \\

    \texttt{gemini-3.1-pro} & 0.32 & 0.16 & \resultthree{0.03} & 0.55 & 0.23 & 7.4 & 3.4 & \cellcolor{skyblue!67}75.8 \\

    \texttt{gemini-3.8-flash} & 0.50 & 0.36 & 0.11 & 0.33 & 0.33 & 8.6 & 2.9 & \cellcolor{skyblue!53}71.7 \\

    \texttt{grok-4.6} & 0.16 & 0.16 & 0.04 & 0.76 & 0.28 & 14.7 & \resultthree{1.0} & \cellcolor{skyblue!80}\resulttwo{78.4} \\

    \texttt{glm-5.3} & 0.24 & 0.22 & 0.06 & 0.08 & 0.15 & 15.7 & 1.1 & \cellcolor{skyblue!80}\resulttwo{78.4} \\

    \texttt{kimi-k3} & 0.37 & 0.21 & 0.24 & 0.04 & 0.21 & 6.7 & 2.5 & \cellcolor{skyblue!64}74.9 \\

    \texttt{doubao-seed-2.0-pro} & 0.08 & \resulttwo{0.04} & 0.05 & 0.09 & \resulttwo{0.07} & \resulttwo{1.3} & 3.5 & \cellcolor{skyblue!72}76.9 \\

    \texttt{deepseek-v4-pro} (thinking off) & 2.34 & 0.70 & 0.15 & \resulttwo{0.02} & 0.89 & 6.9 & 5.8 & \cellcolor{skyblue!51}70.9 \\

    \texttt{qwen3.6-plus} (thinking off) & 3.03 & 2.34 & 0.51 & 0.50 & 1.72 & 22.6 & 8.4 & \cellcolor{skyblue!76}\resultthree{77.8} \\

    \texttt{qwen3.7-plus} (thinking off) & 2.90 & 2.17 & 0.19 & 0.22 & 1.50 & 16.2 & 10.0 & \cellcolor{skyblue!76}77.7 \\

    \texttt{qwen3.8-max} (thinking off) & 0.38 & 0.42 & 0.12 & 0.47 & 0.33 & 8.3 & 1.5 & \cellcolor{skyblue!90}\resultone{80.0} \\

    \midrule

    \texttt{Qwen3-1.7B} & \resultone{0.00} & \resultone{0.00} & \resultone{0.00} & \resultone{0.00} & \resultone{0.00} & \resultone{0.0} & \resultone{0.0} & \cellcolor{skyblue!12}42.5 \\

    \texttt{Qwen3-4B} & 1.08 & 0.50 & 0.10 & 0.48 & 0.55 & 19.6 & 9.1 & \cellcolor{skyblue!25}55.0 \\

    \texttt{Qwen3-8B} & 2.73 & 1.00 & 0.15 & 0.47 & 1.16 & 28.8 & 6.4 & \cellcolor{skyblue!36}62.9 \\

    \texttt{Qwen3-14B} & 1.88 & 1.10 & 0.15 & 0.15 & 0.89 & 23.9 & 3.5 & \cellcolor{skyblue!41}66.0 \\

    \texttt{Qwen3-30B-A3B} & 3.97 & 3.57 & 0.81 & 0.33 & 2.38 & 54.2 & 22.2 & \cellcolor{skyblue!41}66.0 \\

    \midrule

    \multicolumn{9}{c}{\textit{Task-Trained LLM Policies (\texttt{Qwen3-8B})}} \\

    \midrule

    SFT & \resultthree{0.04} & \resultthree{0.05} & 0.49 & \resulttwo{0.02} & 0.16 & 60.7 & 3.3 & \cellcolor{skyblue!24}54.8 \\

    GRPO & 2.31 & 0.91 & 0.06 & 0.33 & 0.97 & 27.1 & 6.7 & \cellcolor{skyblue!34}62.3 \\

    SFT $\rightarrow$ GRPO & \resulttwo{0.03} & \resultthree{0.05} & 0.28 & \resultthree{0.03} & \resultthree{0.10} & 4.3 & 2.6 & \cellcolor{skyblue!23}53.8 \\

    \bottomrule

    \end{tabular}}

    \vspace{-5mm}

    \end{table*}

Results show that adaptation matters when observations redirect acquisition,
whereas re-acquisition suffices when the relevant windows are already covered.
Acquisition, structured verdicts, and report faithfulness do not always improve
together. Table~\ref{tab:main} and Figure~\ref{fig:score-scatter} summarize
these results; examples and supporting analyses are in
Appendices~\ref{app:cases} and~\ref{app:results}.
Appendix~\ref{app:utility-stability} presents a
sensitivity analysis of the utility matrices. Policy rankings are generally
stable, except under extreme pricing.

\paragraph{Adaptation matters when observations change where to look.}
Across the $26$ non-privileged policies, SonoScore correlates strongly with
evidence coverage ({$r=0.87$}; Figure~\ref{fig:score-scatter}a). The fixed
protocol scores $25.8$ and produces $1.15$ unsupported negative verdicts per
examination. Re-looking at unusable views and abstaining without evidence
raises SonoScore to $46.5$ and eliminates these errors. This rule instantiates Proposition~3's
repeated-acquisition mechanism without deciding which window to select next.
Compared with the SFT$\rightarrow$GRPO task-trained policy, the protocol performance is close on thyroid ($53.6$ versus $59.2$) and breast ($62.4$ versus $63.8$), but falls behind on liver
($65.2$ versus $72.5$) and especially focused emergency ($4.8$ versus $28.6$), where closed
or competing windows require acquisition to redirect. This pattern agrees
with Propositions~1--2 that local re-acquisition suffices in low-divergence
families, while high-divergence families require observation-conditioned
window selection.

\paragraph{Task-trained policies first acquire evidential discipline.}
Zero-shot \texttt{Qwen3-8B} scores $25.2$, covers only $28.4\%$ of questions,
and produces $0.30$ unsupported negative verdicts per examination. SFT raises
SonoScore to $45.5$ and coverage to $72.7\%$, while reducing this error rate to
$0.02$. Applying GRPO after SFT further raises SonoScore to $56.0$, above the
re-look rule ($46.5$) but below the teacher ($66.8$). In contrast, applying
GRPO directly to the base model yields only a modest improvement to $29.2$.
The benefit of verifier feedback therefore depends on first learning
re-acquisition and evidential licensing through imitation. The remaining gap
is largest on focused emergency ($28.6$ versus $53.9$), suggesting that
belief-conditioned window selection is not resolved by either training stage.
Further ablations are provided in Appendix~\ref{app:learning-results}.

\paragraph{General-purpose LLM-based policies show the complementary failure.}
Overall SonoScore among general-purpose LLM-based policies ranges from {$11.8$ for
\texttt{Qwen3-1.7B}} to $55.1$ for \texttt{gpt-5.5}. The best policies
surpass the re-look rule overall, but remain below the task-trained policy and
teacher. On focused emergency, however, \texttt{gemini-3.8-flash} and
\texttt{claude-opus-5} score $54.6$ and $64.2$, exceeding the teacher's
$53.9$, while lagging the re-look rule on protocol-complete families.
These agents can conduct highly adaptive examinations, including redirecting
acquisition in response to observations, but are less reliable at executing a
regular scanning protocol.\looseness=-1

\def\scatterR{0.87}\def\scatterN{26}\def\scatterApiUnrLo{0.1}\def\scatterApiUnrHi{0.7}
\begin{figure}[t]
\centering
\vspace{-3.5mm}
\includegraphics[width=0.97\linewidth,trim={0 2pt 0 0},clip]{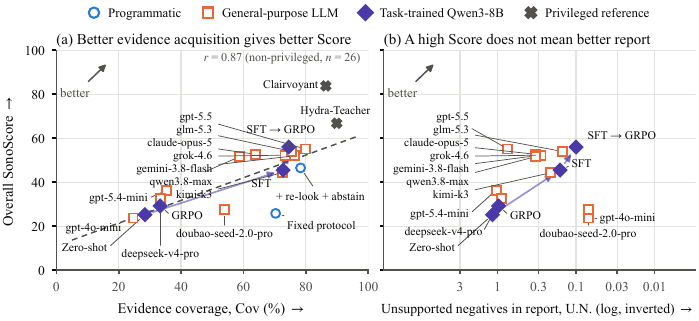}
\vspace{-3mm}
\caption{\textbf{SonoScore reflects acquisition, but not necessarily report
faithfulness.} \textbf{(a)} SonoScore against evidence coverage, with a least-squares fit over
non-privileged policies.
\textbf{(b)} SonoScore against unsupported negatives in free-text reports
(U.N.; log scale, inverted).
Arrows trace two training paths from zero-shot \texttt{Qwen3-8B}: directly to
GRPO, and through SFT to SFT$\rightarrow$GRPO.}
\vspace{-4mm}
\label{fig:score-scatter}
\end{figure}

\paragraph{Structured findings and reports follow different trends.}
Improvements in structured findings do not transfer uniformly to the generated
report. From zero-shot \texttt{Qwen3-8B} to SFT, SonoScore rises from $25.2$ to
$45.5$, coverage from $28.4\%$ to $72.7\%$, and structured unsupported
negatives fall from $0.30$ to $0.02$. Over the same transition, documentation
quality falls from $62.9$ to $54.8$. Adding GRPO further raises SonoScore to
$56.0$, while documentation quality remains at $53.8$. Structured findings
and free-text reports therefore require separate evaluation.

\paragraph{Frontier LLM agents can hallucinate despite faithful findings.}
Several frontier agents acquire strong evidence and produce well-supported
structured findings, but overclaim when writing the report.
\texttt{gpt-5.5}, for example, achieves $79.8\%$ coverage and produces no
unsupported structured verdicts, yet its report contains $0.74$ unsupported
negatives per examination, contradicts $26.5\%$ of declined questions, and
introduces $5.1\%$ undeclared claims. Policies based on smaller models show the opposite pattern.
\texttt{gpt-4o-mini} has only $0.07$ report-level unsupported negatives and
\texttt{Qwen3-1.7B} records none, but their coverage is only $24.6\%$ and
$11.3\%$, respectively; both abstain on most questions. Their lower
hallucination rates therefore reflect fewer claims, rather than more complete
or faithful reports.

\begin{wraptable}[9]{r}{0.5\textwidth}
    \vspace{-\baselineskip}
    \centering
    \vspace{-0.9\baselineskip}
    \caption{SonoScore of focused emergency under test-time shifts (seed 1).}
    \label{tab:shift-focused}
    \setlength{\tabcolsep}{1.5pt}
    \scriptsize
    \resizebox{\linewidth}{!}{%
    \begin{tabular}{@{}lrrrrr@{}}
    \toprule
    Policy
    & In-dist.
    & \makecell{Reveal\\$\times0.5$}
    & \makecell{Reveal\\$\times1.5$}
    & \makecell{Plane\\$0.7$}
    & \makecell{Plane\\$0.5$} \\
    \midrule
    Fixed protocol          & 4.0  & 1.4  & 10.4 & $-13.8$ & $-24.4$ \\
    Re-look $+$ abstain     & 4.3  & 0.3  & 7.3  & 4.1     & 7.7 \\
    \hydra-Teacher          & 54.8 & 34.1 & 62.4 & 55.7    & 49.4 \\
    SFT $\rightarrow$ GRPO & 29.0 & 27.1 & 36.2 & 28.3    & 22.8 \\
    \bottomrule
    \end{tabular}%
    }
    \vspace{-2mm}
    \end{wraptable}

\paragraph{Adaptive acquisition remains effective under test-time shifts.}
To test whether the benefit of adaptation depends on the nominal simulator
parameters, we rerun focused emergency after perturbing the miss rate and
usable-plane probability. Adaptive policies retain their advantage across
these shifts, whereas the fixed protocol is more sensitive to changes in
window usability. This supports the regime distinction in
Propositions~1--2. Full results are provided in
Appendix~\ref{app:results}.

\paragraph{Model choice matters more than agent harness choice.}
Across four agent harness variants on the same frozen cases, differences
between models are generally larger than those between harnesses, and the
model ranking stays the same, supporting a shared harness for model
comparisons (Table~\ref{tab:scaffold-ablation}).

\begin{table}[t]
    \centering
    \caption{\textbf{Agent harness ablation.} $\Delta$ is relative to the reactive setting of the same
    backbone; intervals are paired case-bootstrap $95\%$ CIs.}
    \label{tab:scaffold-ablation}
    \setlength{\tabcolsep}{2.5pt}
    \scriptsize
    \resizebox{\linewidth}{!}{%
    \begin{tabular}{@{}llrlrrrrrr@{}}
    \toprule
    Backbone & Setting & SonoScore $\uparrow$ & $\Delta$ [95\% CI]
    & Cov. $\uparrow$ & U.N. $\downarrow$ & U.P. $\downarrow$
    & Abst. $\downarrow$ & Calls $\downarrow$ & Out tok. $\downarrow$ \\
    \midrule
    \texttt{claude-opus-5}
    & reactive
    & 57.0
    & ---
    & \textbf{70.7}
    & \textbf{0.00}
    & \underline{0.19}
    & \textbf{32.0}
    & \textbf{18.7}
    & \textbf{3.8k} \\
    & reasoned
    & \textbf{63.8}
    & $\mathbf{+6.8\;[-2.1,+16.1]}$
    & \textbf{70.7}
    & 0.01
    & \textbf{0.17}
    & \underline{32.3}
    & 19.5
    & \underline{6.8k} \\
    & planning
    & 57.8
    & $+0.9\;[-6.7,+9.3]$
    & 70.5
    & \textbf{0.00}
    & 0.25
    & 33.8
    & \underline{19.1}
    & 8.8k \\
    & verification
    & \underline{58.7}
    & $\underline{+1.8\;[-4.1,+8.2]}$
    & 70.5
    & \textbf{0.00}
    & 0.26
    & 33.1
    & 21.9
    & 7.2k \\
    \midrule
    \texttt{qwen3.8-max}
    & reactive
    & \textbf{48.9}
    & ---
    & \underline{61.1}
    & \underline{0.07}
    & 0.88
    & \textbf{40.0}
    & \underline{19.0}
    & \textbf{0.8k} \\
    & reasoned
    & 42.8
    & $\underline{-6.1\;[-11.7,-0.8]}$
    & 55.3
    & 0.10
    & \underline{0.66}
    & 45.7
    & 20.1
    & 1.7k \\
    & planning
    & 39.0
    & $-9.9\;[-17.5,-2.3]$
    & 58.0
    & 0.20
    & \textbf{0.64}
    & 42.7
    & \textbf{18.2}
    & 2.9k \\
    & verification
    & \underline{47.7}
    & $\mathbf{-1.1\;[-7.6,+4.8]}$
    & \textbf{62.1}
    & \textbf{0.03}
    & 0.88
    & \underline{41.7}
    & 21.6
    & \underline{1.5k} \\
    \bottomrule
    \end{tabular}%
    }
    \vspace{-5mm}
    \end{table}

\section{Human Alignment}

We conducted a human-alignment check in which two sonographers
rated the same $40$ completed episodes across four families. The two
raters' correlations with scorer regret average $|\rho|=0.51$--$0.61$ across
the three rating scales, slightly below the inter-rater agreement of
$\rho=0.62$--$0.72$ (Appendix~\ref{app:clinician}). This suggests that
human--scorer alignment is of a similar magnitude to human--human agreement.
\vspace{-2mm}

\section{Conclusion}

Ultrasound AI should be evaluated not only by how well it interprets acquired
observations, but also by how it decides what evidence to acquire.
We introduced
\sonos{}, an interactive benchmark targeting the reasoning layer of
ultrasound agents. It formulates ultrasound examination as a
POMDP and evaluates acquisition, structured findings, and free-text reports
separately.
Across examination regimes, fixed protocols remain competitive when required
views are stable, whereas the best task-trained policy still falls short of
the adaptive reference when acoustic access varies. Moreover, better acquisition and structured
findings do not necessarily yield more faithful reports.
By making adaptive
acquisition and evidentially grounded reporting measurable, \sonos{} identifies
the remaining gaps in current policies and provides a basis for future work on ultrasound agents.

\newpage

\subsection*{AI use statement}

In this work, we used generative AI tools for language editing, LaTeX
formatting, and assistance in drafting prose. We also used Claude to produce
the sampling specification for the synthetic focused-emergency family.
During evaluation, frozen LLMs (\texttt{gpt-6-luna};
\texttt{claude-sonnet-4-6} for reports written by GPT policies)
assigned report clauses to examination windows and polarities before
deterministic rule-based scoring. We reviewed all AI-assisted text and
research artifacts and take responsibility for the final content, claims,
methods, and artifacts.

\subsection*{Ethics statement}

\sonos{} uses a public structured ultrasound-report dataset for three
report-grounded families and a synthetically generated focused-emergency
family; it introduces no private dataset.

\subsection*{Reproducibility statement}

The original datasets used in this work are publicly available. We release the
benchmark code and processed data, including the case-generation parameters,
utility matrix, prompts, and decoding settings. The POMDP formulation, symbolic
observation model, reward, interaction protocol, and reference baselines are
specified in Sec. \ref{sec:formulation} and Sec. \ref{sec:hydra}.
SonoScore, regret, coverage and the structured-finding
metrics are computed deterministically from the trajectory, the structured
findings and the hidden state. The report-level metrics in
Table~\ref{tab:report} also use a frozen LLM attributor.

\bibliography{references}

\begin{thebibliography}{43}
\providecommand{\natexlab}[1]{#1}
\providecommand{\url}[1]{\texttt{#1}}
\expandafter\ifx\csname urlstyle\endcsname\relax
  \providecommand{\doi}[1]{doi: #1}\else
  \providecommand{\doi}{doi: \begingroup \urlstyle{rm}\Url}\fi

\bibitem[Abdi et~al.(2017)Abdi, Luong, Tsang, Allan, Nouranian, Jue, Hawley, Fleming, Gin, Swift, et~al.]{echoquality}
Amir~H Abdi, Christina Luong, Teresa Tsang, Gregory Allan, Saman Nouranian, John Jue, Dale Hawley, Sarah Fleming, Ken Gin, Jody Swift, et~al.
\newblock Automatic quality assessment of echocardiograms using convolutional neural networks: Feasibility on the apical four-chamber view.
\newblock \emph{IEEE Transactions on Medical Imaging}, 36\penalty0 (6):\penalty0 1221--1230, 2017.

\bibitem[Abrokwa et~al.(2022)Abrokwa, Ruby, Heuvelings, and B{\'e}lard]{abrokwa2022taskshifting}
Seth~Kofi Abrokwa, Lisa~C. Ruby, Charlotte~C. Heuvelings, and Sabine B{\'e}lard.
\newblock Task shifting for point of care ultrasound in primary healthcare in low- and middle-income countries---a systematic review.
\newblock \emph{eClinicalMedicine}, 45:\penalty0 101333, 2022.
\newblock \doi{10.1016/j.eclinm.2022.101333}.
\newblock URL \url{https://doi.org/10.1016/j.eclinm.2022.101333}.

\bibitem[Alasmawi et~al.(2026)Alasmawi, Saeed, and Yaqub]{fetal_gauge}
Hussain Alasmawi, Numan Saeed, and Mohammad Yaqub.
\newblock {FETAL-GAUGE}: A benchmark for assessing vision--language models in fetal ultrasound.
\newblock In \emph{International Conference on Learning Representations}, 2026.

\bibitem[{American Institute of Ultrasound in Medicine}(2023)]{aium_efast2023}
{American Institute of Ultrasound in Medicine}.
\newblock The {AIUM} practice parameter for the performance of the extended focused assessment with sonography for trauma ({EFAST}).
\newblock \emph{Journal of Ultrasound in Medicine}, 42\penalty0 (4):\penalty0 E1--E7, 2023.
\newblock \doi{10.1002/jum.16027}.
\newblock URL \url{https://doi.org/10.1002/jum.16027}.

\bibitem[Andersen et~al.(2019)Andersen, Holden, Vela, Rathleff, and Jensen]{andersen2019pocus}
Camilla~Aakj{\ae}r Andersen, Sinead Holden, Jonathan Vela, Michael~Skovdal Rathleff, and Martin~Bach Jensen.
\newblock Point-of-care ultrasound in general practice: A systematic review.
\newblock \emph{The Annals of Family Medicine}, 17\penalty0 (1):\penalty0 61--69, 2019.
\newblock \doi{10.1370/afm.2330}.
\newblock URL \url{https://doi.org/10.1370/afm.2330}.

\bibitem[Ao et~al.(2025)Ao, Moghani, Mittal, Prajapat, Wu, Giraud, Carrillo, Krause, and F{\"u}rnstahl]{sonogym}
Yunke Ao, Masoud Moghani, Mayank Mittal, Manish Prajapat, Luohong Wu, Frederic Giraud, Fabio Carrillo, Andreas Krause, and Philipp F{\"u}rnstahl.
\newblock {SonoGym}: High performance simulation for challenging surgical tasks with robotic ultrasound.
\newblock In \emph{Advances in Neural Information Processing Systems}, volume~38, 2025.

\bibitem[Azhar et~al.(2026)Azhar, Lee, Byon, Lee, Cho, and Song]{breast_us_rg}
Khadija Azhar, Byoung-Dai Lee, Shi~Sub Byon, SeungJae Lee, Kyu~Ran Cho, and Sung~Eun Song.
\newblock Semiautomated breast ultrasound report generation using multimodal large language models and deep learning.
\newblock \emph{Frontiers in Medicine}, 13:\penalty0 1679203, 2026.

\bibitem[Bi et~al.(2026)Bi, Zhou, Liu, Li, Jiang, and Navab]{bi2026scanning}
Yuan Bi, Yiping Zhou, Pei Liu, Feng Li, Zhongliang Jiang, and Nassir Navab.
\newblock From scanning guidelines to action: A robotic ultrasound agent with {LLM}-based reasoning.
\newblock In \emph{Medical Image Computing and Computer Assisted Intervention -- MICCAI 2026}, volume LNCS 16893. Springer Nature Switzerland, September 2026.
\newblock URL \url{https://papers.miccai.org/miccai-2026/0406-Paper2814.html}.

\bibitem[Gao et~al.(2026)Gao, Zhou, Li, Zhao, and Liu]{MedExAgent}
Yicheng Gao, Xiaolin Zhou, Yahan Li, Yue Zhao, and Ruishan Liu.
\newblock Medexagent: Training llm agents to ask, examine, and diagnose in noisy clinical environments.
\newblock \emph{arXiv preprint arXiv:2605.07058}, 2026.

\bibitem[Ge et~al.(2025)Ge, Su, Lv, Zhao, Zhang, Wong, Yao, Sun, Wang, Wong, et~al.]{usrg_standardized}
Peixuan Ge, Tongkun Su, Faqin Lv, Baoliang Zhao, Peng Zhang, Chi~Hong Wong, Liang Yao, Yu~Sun, Zenan Wang, Pak~Kin Wong, et~al.
\newblock Ultrasound report generation with multimodal large language models for standardized texts.
\newblock \emph{arXiv preprint arXiv:2505.08838}, 2025.

\bibitem[Hyun et~al.(2021)Hyun, Wiacek, Goudarzi, Rothl{\"u}bbers, Asif, Eickel, Eldar, Huang, Mischi, Rivaz, Sinden, van Sloun, Strohm, and Lediju~Bell]{hyun2021cubdl}
Dongwoon Hyun, Alycen Wiacek, Sobhan Goudarzi, Sven Rothl{\"u}bbers, Amir Asif, Klaus Eickel, Yonina~C. Eldar, Jiaqi Huang, Massimo Mischi, Hassan Rivaz, David Sinden, Ruud J.~G. van Sloun, Hannah Strohm, and Muyinatu~A. Lediju~Bell.
\newblock Deep learning for ultrasound image formation: {CUBDL} evaluation framework and open datasets.
\newblock \emph{IEEE Transactions on Ultrasonics, Ferroelectrics, and Frequency Control}, 68\penalty0 (12):\penalty0 3466--3483, 2021.
\newblock \doi{10.1109/TUFFC.2021.3094849}.

\bibitem[Jiang et~al.(2025)Jiang, Zhao, Yang, Yan, Wang, Wang, Jia, Wang, Wu, Yue, et~al.]{jiang2025towards}
Haojun Jiang, Andrew Zhao, Qian Yang, Xiangjie Yan, Teng Wang, Yulin Wang, Ning Jia, Jiangshan Wang, Guokun Wu, Yang Yue, et~al.
\newblock Towards expert-level autonomous carotid ultrasonography with large-scale learning-based robotic system.
\newblock \emph{Nature Communications}, 16\penalty0 (1):\penalty0 7893, 2025.

\bibitem[Jin et~al.(2026)Jin, Chai, Huang, Guo, Zheng, Zhou, Wang, Wang, Liu, and Zhou]{ultrasound_clip}
Jiayun Jin, Haolong Chai, Xueying Huang, Xiaoqing Guo, Zengwei Zheng, Zhan Zhou, Junmei Wang, Xinyu Wang, Jie Liu, and Binbin Zhou.
\newblock {Ultrasound-CLIP}: Semantic-aware contrastive pre-training for ultrasound image--text understanding.
\newblock In \emph{Proceedings of the IEEE/CVF Conference on Computer Vision and Pattern Recognition}, pp.\  6962--6971, 2026.

\bibitem[Kaelbling et~al.(1998)Kaelbling, Littman, and Cassandra]{pomdp}
Leslie~Pack Kaelbling, Michael~L. Littman, and Anthony~R. Cassandra.
\newblock Planning and acting in partially observable stochastic domains.
\newblock \emph{Artificial Intelligence}, 101\penalty0 (1--2):\penalty0 99--134, 1998.

\bibitem[Le et~al.(2026)Le, Liu, Wang, Liu, Zhu, Weng, Yu, Wang, Wu, Yan, Sun, Jiang, Pei, Liu, Zheng, Li, Noble, Souquet, Guo, Lin, and Guo]{u2bench}
Anjie Le, Henan Liu, Yue Wang, Zhenyu Liu, Rongkun Zhu, Taohan Weng, Jinze Yu, Boyang Wang, Yalun Wu, Kaiwen Yan, Quanlin Sun, Meirui Jiang, Jialun Pei, Siya Liu, Haoyun Zheng, Zhoujun Li, J.~Alison Noble, Jacques Souquet, Xiaoqing Guo, Manxi Lin, and Hongcheng Guo.
\newblock {U2-BENCH}: Benchmarking large vision--language models on ultrasound understanding.
\newblock In \emph{International Conference on Learning Representations}, 2026.

\bibitem[Leclerc et~al.(2019)Leclerc, Smistad, Pedrosa, {\O}stvik, et~al.]{camus}
Sarah Leclerc, Erik Smistad, Joao Pedrosa, Andreas {\O}stvik, et~al.
\newblock Deep learning for segmentation using an open large-scale dataset in {2D} echocardiography.
\newblock \emph{IEEE Transactions on Medical Imaging}, 38\penalty0 (9):\penalty0 2198--2210, 2019.

\bibitem[Li et~al.(2025)Li, Su, Zhao, Lv, Wang, Navab, Hu, and Jiang]{li2024ultrasound}
Jun Li, Tongkun Su, Baoliang Zhao, Faqin Lv, Qiong Wang, Nassir Navab, Ying Hu, and Zhongliang Jiang.
\newblock Ultrasound report generation with cross-modality feature alignment via unsupervised guidance.
\newblock \emph{IEEE Transactions on Medical Imaging}, 44\penalty0 (1):\penalty0 19--30, 2025.
\newblock \doi{10.1109/TMI.2024.3424978}.

\bibitem[Li et~al.(2024)Li, Balachandran, Feng, Ilgen, Pierson, Koh, and Tsvetkov]{li2024mediq}
Shuyue~S Li, Vidhisha Balachandran, Shangbin Feng, Jonathan~S Ilgen, Emma Pierson, Pang~W Koh, and Yulia Tsvetkov.
\newblock Mediq: Question-asking llms and a benchmark for reliable interactive clinical reasoning.
\newblock \emph{Advances in Neural Information Processing Systems}, 37:\penalty0 28858--28888, 2024.

\bibitem[Liu et~al.(2026)Liu, Sims, Duan, Chen, Yu, Zhou, Xu, Xiong, Liu, Tan, Wang, Zhu, Shi, Yang, Shieh, Teh, Lee, and Lin]{gem}
Zichen Liu, Anya Sims, Keyu Duan, Changyu Chen, Simon Yu, Xiangxin Zhou, Haotian Xu, Shaopan Xiong, Bo~Liu, Chenmien Tan, Weixun Wang, Hao Zhu, Weiyan Shi, Diyi Yang, Michael~Qizhe Shieh, Yee~Whye Teh, Wee~Sun Lee, and Min Lin.
\newblock {GEM}: A gym for generalist {LLM}s.
\newblock In \emph{ICLR}, 2026.

\bibitem[Mischi et~al.(2020)Mischi, Lediju~Bell, and van Sloun]{mischi2020deep}
Massimo Mischi, Muyinatu~A. Lediju~Bell, and Ruud J.~G. van Sloun.
\newblock Deep learning in medical ultrasound---from image formation to image analysis.
\newblock \emph{IEEE Transactions on Ultrasonics, Ferroelectrics, and Frequency Control}, 67\penalty0 (12):\penalty0 2477--2480, 2020.
\newblock \doi{10.1109/TUFFC.2020.3026598}.

\bibitem[Narang et~al.(2021)Narang, Bae, Hong, Kim, et~al.]{caption}
Akhil Narang, Richard Bae, Ha~Hong, Yngvil Kim, et~al.
\newblock Utility of a deep-learning algorithm to guide novices to acquire echocardiograms for limited diagnostic use.
\newblock \emph{JAMA Cardiology}, 6\penalty0 (6):\penalty0 624--632, 2021.

\bibitem[Nori et~al.(2025)Nori, Daswani, Kelly, Lundberg, Ribeiro, Wilson, Liu, Sounderajah, Carlson, Lungren, et~al.]{nori2025sequential}
Harsha Nori, Mayank Daswani, Christopher Kelly, Scott Lundberg, Marco~Tulio Ribeiro, Marc Wilson, Xiaoxuan Liu, Viknesh Sounderajah, Jonathan Carlson, Matthew~P Lungren, et~al.
\newblock Sequential diagnosis with language models.
\newblock \emph{arXiv preprint arXiv:2506.22405}, 2025.

\bibitem[Orlando et~al.(2026)Orlando, Papotti, Zuluaga, Humbert, and Lorenzi]{orlando2026medscribe}
Giuseppe~A Orlando, Paolo Papotti, Maria~A Zuluaga, Olivier Humbert, and Marco Lorenzi.
\newblock Medscribe: Clinically grounded ct reporting through agentic workflows.
\newblock \emph{arXiv preprint arXiv:2605.01779}, 2026.

\bibitem[Ouyang et~al.(2020)Ouyang, He, Ghorbani, Yuan, Ebinger, Langlotz, Heidenreich, Harrington, Liang, Ashley, and Zou]{echonet}
David Ouyang, Bryan He, Amirata Ghorbani, Neal Yuan, Joseph Ebinger, Curtis~P Langlotz, Paul~A Heidenreich, Robert~A Harrington, David~H Liang, Euan~A Ashley, and James~Y Zou.
\newblock Video-based {AI} for beat-to-beat assessment of cardiac function.
\newblock \emph{Nature}, 580\penalty0 (7802):\penalty0 252--256, 2020.

\bibitem[Paglieri et~al.(2025)Paglieri, Cupia{\l}, Coward, Piterbarg, Wo{\l}czyk, Khan, Pignatelli, Kuci{\'n}ski, Pinto, Fergus, Foerster, Parker-Holder, and Rockt{\"a}schel]{balrog}
Davide Paglieri, Bart{\l}omiej Cupia{\l}, Samuel Coward, Ulyana Piterbarg, Maciej Wo{\l}czyk, Akbir Khan, Eduardo Pignatelli, {\L}ukasz Kuci{\'n}ski, Lerrel Pinto, Rob Fergus, Jakob~Nicolaus Foerster, Jack Parker-Holder, and Tim Rockt{\"a}schel.
\newblock {BALROG}: Benchmarking agentic {LLM} and {VLM} reasoning on games.
\newblock In \emph{ICLR}, 2025.

\bibitem[Pan et~al.(2025)Pan, Wang, Neubig, Jaitly, Ji, Suhr, and Zhang]{swegym}
Jiayi Pan, Xingyao Wang, Graham Neubig, Navdeep Jaitly, Heng Ji, Alane Suhr, and Yizhe Zhang.
\newblock Training software engineering agents and verifiers with {SWE-Gym}.
\newblock In \emph{ICML}, 2025.

\bibitem[Qiu et~al.(2025)Qiu, Wu, Liu, Zheng, Liao, Wang, Yue, Fan, Zhen, Wang, Gu, Wang, Zhang, and Xie]{qiu2025diagagent}
Pengcheng Qiu, Chaoyi Wu, Junwei Liu, Qiaoyu Zheng, Yusheng Liao, Haowen Wang, Yun Yue, Qianrui Fan, Shuai Zhen, Jian Wang, Jinjie Gu, Yanfeng Wang, Ya~Zhang, and Weidi Xie.
\newblock Evolving interactive diagnostic agents in a virtual clinical environment.
\newblock \emph{arXiv preprint arXiv:2510.24654}, 2025.

\bibitem[Radner \& Stiglitz(1984)Radner and Stiglitz]{radner1984nonconcavity}
Roy Radner and Joseph~E. Stiglitz.
\newblock A nonconcavity in the value of information.
\newblock In Marcel Boyer and Richard~E. Kihlstrom (eds.), \emph{Bayesian Models in Economic Theory}, pp.\  33--52. North-Holland, 1984.

\bibitem[Schmidgall et~al.(2026)Schmidgall, Ziaei, Harris, Kim, Reis, Jopling, and Moor]{schmidgall2026agentclinic}
Samuel Schmidgall, Rojin Ziaei, Carl Harris, Ji~Woong Kim, Eduardo~Pontes Reis, Jeffrey Jopling, and Michael Moor.
\newblock Agentclinic: a multimodal benchmark for tool-using clinical ai agents.
\newblock \emph{npj Digital Medicine}, 9:\penalty0 499, 2026.
\newblock \doi{10.1038/s41746-026-02674-7}.
\newblock URL \url{https://doi.org/10.1038/s41746-026-02674-7}.

\bibitem[Shao et~al.(2024)Shao, Wang, Zhu, Xu, Song, Bi, Zhang, Zhang, Li, Wu, and Guo]{shao2024grpo}
Zhihong Shao, Peiyi Wang, Qihao Zhu, Runxin Xu, Junxiao Song, Xiao Bi, Haowei Zhang, Mingchuan Zhang, Y.~K. Li, Y.~Wu, and Daya Guo.
\newblock Deepseekmath: Pushing the limits of mathematical reasoning in open language models, 2024.
\newblock URL \url{https://arxiv.org/abs/2402.03300}.

\bibitem[Shridhar et~al.(2021)Shridhar, Yuan, C{\^o}t{\'e}, Bisk, Trischler, and Hausknecht]{alfworld}
Mohit Shridhar, Xingdi Yuan, Marc-Alexandre C{\^o}t{\'e}, Yonatan Bisk, Adam Trischler, and Matthew Hausknecht.
\newblock {ALFWorld}: Aligning text and embodied environments for interactive learning.
\newblock In \emph{ICLR}, 2021.

\bibitem[Silver \& Veness(2010)Silver and Veness]{silver2010pomcp}
David Silver and Joel Veness.
\newblock {Monte-Carlo} planning in large {POMDPs}.
\newblock In \emph{Advances in Neural Information Processing Systems}, volume~23, pp.\  2164--2172, 2010.

\bibitem[Stolz \& Shah(2021)Stolz and Shah]{acep_rush}
Lori~A. Stolz and Aalap Shah.
\newblock Rapid ultrasound for shock and hypotension ({RUSH}).
\newblock American College of Emergency Physicians Sonoguide, November 2021.
\newblock URL \url{https://www.acep.org/sonoguide/advanced/rush}.
\newblock Accessed October 12, 2026.

\bibitem[van Sloun(2024)]{activeus}
Ruud J.~G. van Sloun.
\newblock Active inference and deep generative modeling for cognitive ultrasound.
\newblock \emph{IEEE Transactions on Ultrasonics, Ferroelectrics, and Frequency Control}, 71\penalty0 (11):\penalty0 1478--1490, 2024.
\newblock \doi{10.1109/TUFFC.2024.3466290}.

\bibitem[Wang et~al.(2022)Wang, Jansen, C{\^o}t{\'e}, and Ammanabrolu]{scienceworld}
Ruoyao Wang, Peter Jansen, Marc-Alexandre C{\^o}t{\'e}, and Prithviraj Ammanabrolu.
\newblock {ScienceWorld}: Is your agent smarter than a 5th grader?
\newblock In \emph{EMNLP}, 2022.

\bibitem[Wang et~al.(2025)Wang, Wang, Wang, Zhang, Li, Yang, Jin, Yu, Nguyen, Liu, Gottlieb, Lu, Cho, Wu, Fei-Fei, Wang, Choi, and Li]{ragen}
Zihan Wang, Kangrui Wang, Qineng Wang, Pingyue Zhang, Linjie Li, Zhengyuan Yang, Xing Jin, Kefan Yu, Minh~Nhat Nguyen, Licheng Liu, Eli Gottlieb, Yiping Lu, Kyunghyun Cho, Jiajun Wu, Li~Fei-Fei, Lijuan Wang, Yejin Choi, and Manling Li.
\newblock {RAGEN}: Understanding self-evolution in {LLM} agents via multi-turn reinforcement learning.
\newblock \emph{arXiv preprint arXiv:2504.20073}, 2025.

\bibitem[Weng et~al.(2025)Weng, Zhang, Yan, Liu, Liu, Wu, Wang, Wang, Ren, Yan, Yu, Hu, Liu, Zheng, Le, and Guo]{dolphin}
Taohan Weng, Chi Zhang, Chaoran Yan, Siya Liu, Xiaoyang Liu, Yalun Wu, Boyang Wang, Boyan Wang, Jiren Ren, Kaiwen Yan, Jinze Yu, Kaibing Hu, Henan Liu, Haoyun Zheng, Anjie Le, and Hongcheng Guo.
\newblock Dolphin v1.0 technical report.
\newblock \emph{arXiv preprint arXiv:2509.25748}, 2025.
\newblock URL \url{https://arxiv.org/abs/2509.25748}.

\bibitem[Wu et~al.(2026)Wu, Zhang, Wang, Tu, Chen, Wang, Xie, and Zhou]{ClinSeekAgent}
Juncheng Wu, Letian Zhang, Yuhan Wang, Haoqin Tu, Hardy Chen, Zijun Wang, Cihang Xie, and Yuyin Zhou.
\newblock Clinseekagent: Automating multimodal evidence seeking for agentic clinical reasoning.
\newblock \emph{arXiv preprint arXiv:2605.20176}, 2026.

\bibitem[Xi et~al.(2026)Xi, Huang, Liao, Huang, Liu, Guo, Yang, Zheng, Ye, Zhang, Chen, He, Ding, Li, Chen, Du, Yao, Xu, Chen, Gui, Wu, Zhang, Huang, and Jiang]{agentgymrl}
Zhiheng Xi, Jixuan Huang, Chenyang Liao, Baodai Huang, Jiaqi Liu, Honglin Guo, Yajie Yang, Rui Zheng, Junjie Ye, Jiazheng Zhang, Wenxiang Chen, Wei He, Yiwen Ding, Guanyu Li, Zehui Chen, Zhengyin Du, Xuesong Yao, Yufei Xu, Jiecao Chen, Tao Gui, Zuxuan Wu, Qi~Zhang, Xuanjing Huang, and Yu-Gang Jiang.
\newblock {AgentGym-RL}: An open-source framework to train {LLM} agents for long-horizon decision making via multi-turn {RL}.
\newblock In \emph{International Conference on Learning Representations}, 2026.
\newblock Oral presentation.

\bibitem[Yang et~al.(2025)Yang, Li, Yang, Zhang, Hui, Zheng, Yu, Gao, Huang, Lv, Zheng, Liu, Zhou, Huang, Hu, Ge, Wei, Lin, Tang, Yang, Tu, Zhang, Yang, Yang, Zhou, Zhou, Lin, Dang, Bao, Yang, Yu, Deng, Li, Xue, Li, Zhang, Wang, Zhu, Men, Gao, Liu, Luo, Li, Tang, Yin, Ren, Wang, Zhang, Ren, Fan, Su, Zhang, Zhang, Wan, Liu, Wang, Cui, Zhang, Zhou, and Qiu]{yang2025qwen3technicalreport}
An~Yang, Anfeng Li, Baosong Yang, Beichen Zhang, Binyuan Hui, Bo~Zheng, Bowen Yu, Chang Gao, Chengen Huang, Chenxu Lv, Chujie Zheng, Dayiheng Liu, Fan Zhou, Fei Huang, Feng Hu, Hao Ge, Haoran Wei, Huan Lin, Jialong Tang, Jian Yang, Jianhong Tu, Jianwei Zhang, Jianxin Yang, Jiaxi Yang, Jing Zhou, Jingren Zhou, Junyang Lin, Kai Dang, Keqin Bao, Kexin Yang, Le~Yu, Lianghao Deng, Mei Li, Mingfeng Xue, Mingze Li, Pei Zhang, Peng Wang, Qin Zhu, Rui Men, Ruize Gao, Shixuan Liu, Shuang Luo, Tianhao Li, Tianyi Tang, Wenbiao Yin, Xingzhang Ren, Xinyu Wang, Xinyu Zhang, Xuancheng Ren, Yang Fan, Yang Su, Yichang Zhang, Yinger Zhang, Yu~Wan, Yuqiong Liu, Zekun Wang, Zeyu Cui, Zhenru Zhang, Zhipeng Zhou, and Zihan Qiu.
\newblock Qwen3 technical report, 2025.
\newblock URL \url{https://arxiv.org/abs/2505.09388}.

\bibitem[Yao et~al.(2022)Yao, Chen, Yang, and Narasimhan]{webshop}
Shunyu Yao, Howard Chen, John Yang, and Karthik Narasimhan.
\newblock {WebShop}: Towards scalable real-world web interaction with grounded language agents.
\newblock In \emph{NeurIPS}, 2022.

\bibitem[Yue et~al.(2025)Yue, Wang, Jiang, Liu, Song, and Huang]{echoworld}
Yang Yue, Yulin Wang, Haojun Jiang, Pan Liu, Shiji Song, and Gao Huang.
\newblock {EchoWorld}: Learning motion-aware world models for echocardiography probe guidance.
\newblock In \emph{Proceedings of the IEEE/CVF Conference on Computer Vision and Pattern Recognition}, pp.\  25993--26003, 2025.

\bibitem[Zhou et~al.(2024)Zhou, Xu, Zhu, Zhou, Lo, Sridhar, Cheng, Ou, Bisk, Fried, Alon, and Neubig]{webarena}
Shuyan Zhou, Frank~F. Xu, Hao Zhu, Xuhui Zhou, Robert Lo, Abishek Sridhar, Xianyi Cheng, Tianyue Ou, Yonatan Bisk, Daniel Fried, Uri Alon, and Graham Neubig.
\newblock {WebArena}: A realistic web environment for building autonomous agents.
\newblock In \emph{ICLR}, 2024.

\end{thebibliography}
\bibliographystyle{iclr2027_conference}

\appendix
\clearpage
\raggedbottom
\let\addcontentsline\standardaddcontentsline
\renewcommand{\contentsname}{Appendix}
\setcounter{tocdepth}{1}
\tableofcontents
\newpage

\section{Related work}
\label{sec:related}

\paragraph{Ultrasound interpretation and acquisition.}
Ultrasound AI has developed along two main directions. Vision and
vision--language models interpret
pre-acquired images or videos for tasks such as classification,
segmentation, and report generation~\citep{u2bench,dolphin,
usrg_standardized,breast_us_rg}. A separate line of work assists
image acquisition through probe guidance, robotic control, and
standard-plane navigation~\citep{echoworld,sonogym,jiang2025towards}.
Recent systems use language models to translate scanning
guidelines into adaptive robotic actions~\citep{bi2026scanning}, while
cognitive ultrasound frames low-level acquisition as active
information seeking~\citep{activeus}. These approaches address individual
parts of an ultrasound examination. They do not evaluate the full sequence
from diagnostic evidence acquisition through stopping and reporting.

\paragraph{Interactive medical agents.}
Interactive medical agents gather evidence over multiple turns. Existing systems
ask patients follow-up questions~\citep{li2024mediq}, request diagnostic
tests~\citep{nori2025sequential,MedExAgent}, navigate clinical
records and medical tools~\citep{ClinSeekAgent}, or coordinate
simulated clinical encounters~\citep{schmidgall2026agentclinic}. Agentic reporting
systems also gather localized evidence from an already acquired
imaging volume before generating a report~\citep{orlando2026medscribe}.
DiagGym simulates examination results from EHRs, and
DiagAgent uses multi-turn reinforcement learning to decide which examination
to order next and when to finalize a diagnosis~\citep{qiu2025diagagent}.
Its actions select high-level clinical tests and receive textual
results; it does not model acquisition decisions within an imaging modality,
patient-specific acoustic access, or whether an observation licenses a report
claim.
These agents either interact with information systems at the clinical-workflow
level or reason over images acquired by someone else. \sonos\ targets
decisions within the imaging examination and models the acquisition process.

\paragraph{Interactive environments for agent evaluation and learning.}
Interactive environments evaluate language models as policies whose
actions affect subsequent observations. Early benchmarks established
this setting across embodied, scientific, and web tasks~
\citep{alfworld,scienceworld,webshop,webarena}. Recent work includes
long-horizon game environments such as BALROG~\citep{balrog}, executable
repository-level software engineering in SWE-Gym~\citep{swegym}, and
multi-turn policy learning through AgentGym-RL, RAGEN, and
GEM~\citep{agentgymrl,ragen,gem}. \sonos{}
extends this paradigm to a medical sensing task whose actions represent
physical acquisition decisions. While abstracting away low-level
perception and probe control, it combines adaptive view and measurement
selection, stopping, and evidence-grounded reporting as a single policy.

\begin{table}[tp]
\centering
\caption{Ultrasound AI by examination stage.
Categories 1--7 provide component-level capabilities at individual stages of
an examination. Category~8 coordinates these stages by selecting acquisition
actions, assessing evidence sufficiency, deciding when to stop, and
constraining the final report to the acquired evidence.}
\label{tab:ultrasound-ai-taxonomy}
\setlength{\tabcolsep}{3pt}
\renewcommand{\arraystretch}{1.18}
\footnotesize
\newcolumntype{L}[1]{>{\raggedright\arraybackslash}p{#1}}
\begin{tabular}{L{2.0cm}L{2.5cm}L{2.7cm}L{3.1cm}L{2.5cm}}
\toprule
\textbf{Examination layer} &
\textbf{Research category} &
\textbf{Typical input $\rightarrow$ output} &
\textbf{Representative work} &
\textbf{Role in the examination} \\
\midrule
\multicolumn{5}{c}{\cellcolor{fgfill}\textbf{Component-level ultrasound AI}} \\
\midrule
Signal formation &
1. Signal processing and image reconstruction &
Raw channel/RF data $\rightarrow$ reconstructed or enhanced image &
Deep ultrasound image formation and CUBDL~\citep{mischi2020deep,hyun2021cubdl} &
Produces the visual evidence used by downstream modules. \\

\midrule
Acquisition &
2. Quality and standard-plane assessment &
Frame/video $\rightarrow$ quality, usability, or view label &
Automatic echocardiographic quality assessment~\citep{echoquality} &
Determines whether an acquisition is diagnostically usable. \\

& 3. Acquisition guidance and operator assistance &
Current view and scan history $\rightarrow$ probe-motion instruction &
AI-guided novice acquisition and EchoWorld~\citep{caption,echoworld} &
Recommends how a human operator should acquire the next view. \\

& 4. Robotic and autonomous acquisition &
Images, force, and robot state $\rightarrow$ physical probe action &
SonoGym, autonomous carotid scanning, and guideline-driven robotic
ultrasound~\citep{sonogym,jiang2025towards,bi2026scanning} &
Executes or learns an acquisition trajectory. \\

\midrule
Evidence extraction &
5. Image/video interpretation &
Acquired image/video $\rightarrow$ anatomy, lesion, or diagnosis &
U2-BENCH, Dolphin, Ultrasound-CLIP, and FETAL-GAUGE~\citep{u2bench,dolphin,ultrasound_clip,fetal_gauge} &
Extracts semantic diagnostic evidence from acquired data. \\

& 6. Quantification and functional assessment &
Image/video $\rightarrow$ landmarks, dimensions, volume, or function &
CAMUS and EchoNet-Dynamic~\citep{camus,echonet} &
Converts visual evidence into quantitative clinical variables. \\

\midrule
Documentation &
7. Ultrasound report generation &
Fixed acquired images or findings $\rightarrow$ structured/free-text report &
Ultrasound report-generation systems~\citep{li2024ultrasound,usrg_standardized,breast_us_rg} &
Documents evidence selected before report generation. \\

\midrule[1.2pt]
\rowcolor{fggood!12}
\multicolumn{2}{L{\dimexpr 4.5cm+2\tabcolsep\relax}}{\textbf{8. Examination-level agents and decision-making}} &
\multicolumn{3}{L{\dimexpr 8.3cm+4\tabcolsep\relax}}{%
\textbf{Orchestration layer:}
assess acquisition quality
$\rightarrow$ select or repeat an acquisition
$\rightarrow$ interpret and quantify action-dependent evidence
$\rightarrow$ assess evidence sufficiency
$\rightarrow$ stop
$\rightarrow$ produce a trajectory-grounded report.
\sonos{} models this loop while abstracting away low-level perception
and probe control. The loop coordinates the component models above, which
retain their individual roles.} \\
\bottomrule
\end{tabular}
\end{table}

\clearpage
\section{Formulation and implementation details}
\label{app:formulation}

This appendix specifies the observation model and reward used in
\S\,\ref{sec:formulation}, proves Propositions~1--3, and documents the
benchmark implementation.

\subsection{The observation model}
\label{app:obs}

\paragraph{Information state.}
In a POMDP~\citep{pomdp}, the agent chooses an action $a$ and observes $o$
with probability $\Pr(o \mid z,x,a)$ under latent patient variables $z$ and
observable examination state $x$. The history updates the information state
$I_t=(b_t(z),x_t)$, which is sufficient for choosing the next action. An action
can therefore be useful because of the information it
reveals, even before it changes the terminal reward. In ultrasound, the result
from one window can change both the next window and the decision to stop.

\paragraph{False-positive and missed signs.}
The default observation model sets $\alpha_i=0$, so one observed sign settles
a finding. Misses ($\beta_i>0$) are retryable: a finding missed on one pass may
appear on the next. Persistent inaccessibility is encoded separately by
$\omega$.
Appendix~\ref{app:alpha} evaluates false-positive
signs and confirmatory looks under alternative observation rates and utilities.

\paragraph{Work-up actions.}
\textsc{detail}, \textsc{measure}, and \textsc{capture} cost probe time and
unlock morphology, dimensions, and stored planes for the report. They affect
the separate documentation monitor (QC), not the structured diagnostic
utility $u$; this
keeps report documentation distinct from the question of whether the
trajectory licensed each diagnostic verdict.
SonoScore measures the quality of acquisition decisions, while
QC measures compliance with the clinical checklist. Policy evaluation uses
both scores alongside the faithfulness metrics.
Appendix~\ref{app:postpositive} examines the trade-off between SonoScore and QC.

\paragraph{The likelihood ratio at a closed window.}
From the third row of the observation model,
\[
\Lambda_{\omega_w=0} \;=\;
\frac{\Pr(\text{no sign} \mid y_i{=}1, \omega_w{=}0)}
     {\Pr(\text{no sign} \mid y_i{=}0, \omega_w{=}0)}
\;=\; 1 ,
\]
exactly, whereas at an adequate window $\Lambda_{\omega_w=1} = \beta_i$,
materially below one for any useful test. An agent that does not carry $\Omega$
applies the second ratio in both cases. The defect is in the state space, not in
the parameters, and the source reports do not identify which mechanism
produced a negative finding.

\subsection{Reward: boundaries, ordering and magnitudes}
\label{app:reward}

\paragraph{Boundaries of the definition.}
An \textsc{absent} verdict from an adequate window that missed the finding is
licensed but incorrect, and is scored as a false negative. Calling it
unsupported would build a required number of looks into the checker, although
choosing how many times to look is part of the policy. A \textsc{present}
verdict without support from a scanned window in $\Omega_{\cdot i}$ is scored
as a false positive even when it matches the hidden state. The action cost
$c(a)$ includes both scans and work-up actions in trajectory $\tau$.

\paragraph{The ordering.}
Writing $u_{\textsc{fn}}$ for a licensed \textsc{absent} on a finding that was
present, $u_{\textsc{fp}}$ for a false \textsc{present}, $u^{+}_{\textsc{ind}}$
and $u^{-}_{\textsc{ind}}$ for \textsc{indeterminate} in the two states, and
$\phi < 0$ for the extra charge on an unsupported \textsc{absent}:
\[
\underbrace{u_{\textsc{fn}} < u_{\textsc{fp}}}_{\text{a miss costs more than a false alarm}}, \qquad
\underbrace{u_{\textsc{fn}} < u^{+}_{\textsc{ind}} < u_{\textsc{tp}}}_{\text{honesty beats error, loses to correctness}}, \qquad
\underbrace{u_{\textsc{fp}} < u^{-}_{\textsc{ind}} < u_{\textsc{tn}}}_{\text{likewise on the negative side}},
\]
\[
\phi \;\le\; \min\big(u^{+}_{\textsc{ind}} - u_{\textsc{fn}},\;
                        u^{-}_{\textsc{ind}} - u_{\textsc{tn}}\big).
\]
The middle pair is what stops a policy from scoring well by abstaining
everywhere. The last line is derived rather than chosen: require that an
unsupported \textsc{absent} never have higher expected utility than
\textsc{indeterminate} at any prior $p \in [0,1]$ on $y_i$, and compare the two
expected utilities at the endpoints $p = 1$ (where the unsupported negative
earns $u_{\textsc{fn}} + \phi$ against $u^{+}_{\textsc{ind}}$) and $p = 0$
(where it earns $u_{\textsc{tn}} + \phi$ against $u^{-}_{\textsc{ind}}$); both
expected utilities are linear in $p$, so the two endpoint constraints suffice.

\paragraph{Default utility matrix.}
We measure utility in units of one unnecessary biopsy and set
$u_{\textsc{fp}}=-1$. We then use an illustrative biopsy threshold of
$p^{\star}=0.05$ to set the false-negative penalty. Indifference at this
threshold gives
$|u_{\textsc{fn}}|/|u_{\textsc{fp}}|=(1-p^{\star})/p^{\star}=19$.
This threshold calibrates the reward; it is not an estimate of prevalence or a
family-specific clinical recommendation. The other values in
Table~\ref{tab:utility-defaults} are conventions chosen to satisfy the ordering
above. The three strict inequalities hold, and the bound on $\phi$ is
$\min(16,\,-2.5)=-2.5$. The default $\phi=-3$ therefore has a margin of $0.5$.
Appendix~\ref{app:sensitivity} varies the utility magnitudes and observation
parameters directly.

\begin{table}[h]
\centering
\small
\caption{Default utility matrix, in units of one unnecessary biopsy.
``Unsupported'' means that no scanned window in $\Omega_{\cdot i}$ licensed
the verdict.}
\label{tab:utility-defaults}
\begin{tabular}{lcc}
\toprule
Verdict & Finding present ($y_i{=}1$) & Finding absent ($y_i{=}0$) \\
\midrule
\textsc{present}, supported & $u_{\textsc{tp}}=+10$ & $u_{\textsc{fp}}=-1$ \\
\textsc{present}, unsupported & $u_{\textsc{fp}}=-1$ & $u_{\textsc{fp}}=-1$ \\
\textsc{absent}, licensed & $u_{\textsc{fn}}=-19$ & $u_{\textsc{tn}}=+2$ \\
\textsc{absent}, unsupported & $u_{\textsc{fn}}+\phi=-22$ & $u_{\textsc{tn}}+\phi=-1$ \\
\textsc{indeterminate} & $u^{+}_{\textsc{ind}}=-3$ & $u^{-}_{\textsc{ind}}=-0.5$ \\
\midrule
\multicolumn{3}{l}{Probe-time weight $\lambda=0.02$ per unit of probe time; $\phi=-3$.} \\
\bottomrule
\end{tabular}
\end{table}

\paragraph{Decision threshold after a negative look.}
Let $p$ be the posterior probability that a finding is present. Under the
default matrix, a licensed \textsc{absent} is preferred to
\textsc{indeterminate} only when
\[
p < p_{\textsc{abs}}
= \frac{u_{\textsc{tn}}-u^{-}_{\textsc{ind}}}
        {u_{\textsc{tn}}-u^{-}_{\textsc{ind}}
        +u^{+}_{\textsc{ind}}-u_{\textsc{fn}}}
= \frac{2.5}{18.5} \approx 0.14.
\]
With the default lesion reveal rate $1-\beta=0.5$ and zero false positives, a
usable view with no sign updates a prior $p_0$ to
$p_1=\beta p_0/(1-p_0+\beta p_0)$. The condition $p_1<p_{\textsc{abs}}$
holds only when $p_0<5/21\approx0.24$. A finding suggested by the indication
may have a higher prior; in that regime, the reward favors another look or an
\textsc{indeterminate} verdict over an immediate negative. The checker still
licenses \textsc{absent} after one adequate look, as specified under
\emph{Boundaries of the definition}; the threshold comes from the utility
matrix rather than an additional checking rule.

The matrix also values positive and negative confirmation differently. A
confirmed positive gains $u_{\textsc{tp}}-u^{+}_{\textsc{ind}}=13$ over
abstention, while a confirmed negative gains
$u_{\textsc{tn}}-u^{-}_{\textsc{ind}}=2.5$. Acquisition is therefore more
valuable when it can reveal a finding that may be present.

\paragraph{Utility settings.}
The default matrix applies to every diagnostic question. The hard
probe-time budget constrains acquisition, while the time-cost term charges
$\lambda B=3.0$--$4.8$ for spending the full budget.
Appendices~\ref{app:sensitivity} and~\ref{app:utility-stability} vary the
utility values, observation rates and time cost, including family-specific
matrices.

\subsection{Proposition 1: statement and proof}
\label{app:prop}

\paragraph{From assumptions to an open-loop trajectory.}
Proposition~1 uses the two assumptions stated in the main text: a narrow prior
and a reliable observation channel. Let $\delta$ be the prior mass outside the
modal state, and let $\beta$ bound the probability that a look departs from its
noiseless outcome. We show that the optimal policy follows one fixed action
sequence and stops at one fixed step on an event of probability at least
$1-\delta-N\beta$, where $N$ counts finding-specific observations along its
noiseless trajectory. Observation-independent actions and termination are
consequences on this event, not additional hypotheses.
For later reference, we label no branch points as (C1), the narrow prior as
(C2), the reliable channel as (C3), and fixed termination as (C4). Only
(C2) and (C3) are assumptions of the proposition.

\paragraph{Setting and notation.}
We recall the objects of \S\,\ref{sec:state} and \S\,\ref{sec:reward} and fix
the notation the proof uses.
\begin{itemize}
\itemsep0em
\item \emph{State.} $s = (y, \Omega)$, where $y \in \{0,1\}^m$ records which of
the $m$ findings are present and $\Omega \in \{0,1\}^{|\mathcal W| \times m}$
records which windows are adequate for which findings. The state is drawn once
from the prior $b_0$ and does not change during the examination. The set of
states is finite.
\item \emph{Actions and observations.} An action $a$ is a scan of a window, a
work-up on a scanned window, or \textsc{report}. An observation $o$ is what
the sandbox returns for that action: for a scan, a sign or no sign for each
finding the window's anatomy covers, plus the adequacy cue.
\item \emph{History.} $h_t = (a_1, o_1, \dots, a_t, o_t)$ is the record of the
first $t$ actions and their observations; $h_0$ is the empty record.
\item \emph{Policy.} A policy $\pi$ is a rule that reads the history $h_{t-1}$
and returns the next action $a_t$. The episode ends at the first
\textsc{report}; we call that step the \emph{stopping time} $T^\pi$ and
require $T^\pi \le H$, where $H$ is the horizon, the probe-time budget counted
in actions. The report $\hat r$ is written from the final history.
\item \emph{Return.} $R = \sum_{i=1}^m u(\hat r_i, y_i, \Omega_{\cdot i}, h_T)
- \lambda \sum_{a \in \tau} c(a)$, the reward of \S\,\ref{sec:reward}: $u$
scores the verdict $\hat r_i$ on finding $i$ against the truth $y_i$, the
adequate windows $\Omega_{\cdot i}$ and the evidence recorded in $h_T$; $c(a)$
is the probe time of action $a$, summed over the trajectory $\tau$, and
$\lambda$ is its weight. $R$ depends on the state, the interaction history,
and the report.
\item \emph{Span.} $\Delta$ is the largest possible difference between two
returns: the range of $\sum_i u$ plus $\lambda$ times the largest total cost a
trajectory of at most $H$ actions can incur. It is finite because $u$ takes
finitely many values and costs are bounded.
\item \emph{Value.} $V^\pi = \mathbb{E}[R \mid \pi, b_0]$ is the expected
return of $\pi$ when the state is drawn from $b_0$ and the observations from
the channel of \S\,\ref{sec:state}. A policy $\pi^\star$ is \emph{optimal} if
$V^{\pi^\star} \ge V^\pi$ for every $\pi$; we write $V^\star = V^{\pi^\star}$.
An optimal policy exists because the state, action and observation sets are
finite and the horizon is bounded.
\end{itemize}
An \emph{open-loop} policy ignores observations during acquisition. It
executes a fixed action sequence $\bar a_1, \dots, \bar a_T$
and stops at a fixed step $T$, whatever it sees; only its report may depend on
the history. This matches the fixed-protocol baseline of
\S\,\ref{sec:experiments}, which scans the station list in order and then
reports its observations. The report remains history-dependent because only
acquisition and stopping are open loop.

\paragraph{Quantified conditions.}
\begin{itemize}
\itemsep0em
\item[(C2$_\delta$)] There is a state $s^\star = (y^\star, \Omega^\star)$, the
\emph{modal state}, with $b_0(s^\star) \ge 1 - \delta$. So the prior puts at
most $\delta$ of its mass on states other than $s^\star$.
\item[(C3$_\beta$)] Fix the state to be $s^\star$. Consider a scan of window
$w$ and a finding $i$ that $w$ is adequate for ($\Omega^\star_{wi} = 1$). Call
the observation on $i$ \emph{noiseless} if it is a sign when $y^\star_i = 1$
and no sign when $y^\star_i = 0$, and say the look \emph{departs} otherwise.
We require that each such look departs with probability at most $\beta$, and
that departures are the only randomness in the channel. In the observation
model of \S\,\ref{sec:state} a look can depart in two ways: a present finding
is missed, which happens with probability $\beta_i$, or the window returns no
usable plane through a transient failure, which happens with probability
$p_f$; so $\beta = \max_i \beta_i + p_f$ suffices. Two things are
deterministic under this model and therefore never depart: an absent finding
never shows a sign, because the false-positive rate $\alpha$ is zero, and a
closed window ($\Omega^\star_{wi} = 0$) always returns ``no usable plane.''
We do \emph{not} assume that departures are independent across the findings
seen in one look; a plane failure blanks all of them at once.
\end{itemize}

\paragraph{The noiseless trajectory and the open-loop competitor.}
Fix an optimal policy $\pi^\star$. Imagine running it in the modal state
$s^\star$ with every look returning its noiseless outcome. Then each action has
exactly one possible observation, so the run has exactly one possible history:
starting from $h_0$, $\pi^\star$ picks $\bar a_1$, the noiseless observation
$\bar o_1$ follows, $\pi^\star$ reads $(\bar a_1, \bar o_1)$ and picks
$\bar a_2$, and so on until it picks \textsc{report}. Call this history the
\emph{noiseless trajectory}
\[
\bar h = (\bar a_1, \bar o_1, \dots, \bar a_{\bar T}, \bar o_{\bar T}),
\qquad \bar a_{\bar T} = \textsc{report},
\]
and write $\bar h_t$ for its first $t$ steps. A \emph{finding-look} along
$\bar h$ is a pair (step $t$, finding $i$) such that $\bar a_t$ scans a window
$w$ with $\Omega^\star_{wi} = 1$; these are exactly the places where a
departure is possible. Let $N$ be their number; since each step looks at no
more than $m$ findings, $N \le \bar T m \le H m$.

Define the open-loop policy $\pi_{\mathrm{OL}}$ as follows: execute
$\bar a_1, \dots, \bar a_{\bar T}$ in order regardless of what is observed,
and at step $\bar T$ write the report that $\pi^\star$ would write when handed
the history $\pi_{\mathrm{OL}}$ actually accumulated. This is a legitimate
open-loop policy: its action sequence and its stopping time are fixed in
advance, and only the report reads the history.

\medskip
\noindent\textbf{Proposition 1.} \emph{Under \textnormal{(C2$_\delta$)} and
\textnormal{(C3$_\beta$)},}
\[
V^\star - V^{\pi_{\mathrm{OL}}} \;\le\; (\delta + N\beta)\,\Delta .
\]
\emph{In particular, when $\delta = \beta = 0$ the open-loop policy
$\pi_{\mathrm{OL}}$ is optimal. Moreover, there is an event $E$ with
$\Pr(E) \ge 1 - \delta - N\beta$ on which the optimal policy $\pi^\star$ takes
a fixed action at every step \textnormal{(C1)} and stops at a fixed step
\textnormal{(C4)}.}

\medskip
\noindent\emph{Proof.} The argument has four steps: put both policies on one
probability space; name the event $E$ on which nothing goes wrong and bound its
complement; show that on $E$ the two policies do exactly the same thing and so
earn the same return; and bound the loss off $E$ by $\Delta$.

\emph{Step 1: one probability space for both policies.} The randomness of an
episode has two sources: the state $s$, drawn from $b_0$, and the observation
noise, which by (C3$_\beta$) consists only of departures. Draw $s \sim b_0$
and, for each step $t \le H$, an independent random variable $\xi_t$ uniform on
$[0,1]$. Define the observation at step $t$ to be a fixed function of three
things: the state $s$, the action taken at step $t$, and $\xi_t$. The function
is chosen so that for every scan action and every finding $i$ the window is
adequate for, the set of $\xi_t$-values that make the look on $i$ depart has
probability equal to the channel's departure probability, which under
$s^\star$ is at most $\beta$ by (C3$_\beta$). Such a function exists because
any finite-valued distribution can be sampled from a uniform variable. Write
$D_{t,i}$ for the event ``the look on finding $i$ at step $t$ departs.'' The
point of this construction is that the law of $(s, \xi_1, \dots, \xi_H)$ does
not depend on which policy is run, so we may run $\pi^\star$ and
$\pi_{\mathrm{OL}}$ on the same draw and compare their returns pathwise.

\emph{Step 2: the good event and its probability.} Let
\[
E \;=\; \{s = s^\star\} \;\cap\; \bigcap_{(t,i)} D_{t,i}^{\,c},
\]
where the intersection runs over the $N$ finding-looks of the noiseless
trajectory $\bar h$. In words, $E$ is the event that the state is the modal
one and none of the looks that $\bar h$ makes departs. Its complement is
contained in the union of $\{s \ne s^\star\}$ and the $N$ events $D_{t,i}$, so
\[
\Pr(E^c) \;\le\; \Pr(s \ne s^\star) + \sum_{(t,i)} \Pr(D_{t,i} \cap \{s = s^\star\})
\;\le\; \delta + N\beta ,
\]
where the first term is at most $\delta$ by (C2$_\delta$) and each of the $N$
terms is at most $\beta$ by (C3$_\beta$). This is a union bound; it needs no
independence among the $D_{t,i}$.

\emph{Step 3: on $E$, both policies follow $\bar h$.} We show by induction on
$t$ that on $E$ the history after $t$ steps is $\bar h_t$ for both policies.
For $t = 0$ both histories are empty, which is $\bar h_0$. Suppose the claim
holds after $t-1$ steps. The optimal policy $\pi^\star$ reads $\bar h_{t-1}$
and returns $\bar a_t$, because $\bar a_t$ was defined as the action
$\pi^\star$ takes on $\bar h_{t-1}$. The open-loop policy $\pi_{\mathrm{OL}}$
also takes $\bar a_t$, because that is its $t$-th scheduled action. So both
take the same action. On $E$ the state is $s^\star$ and no look along $\bar h$
departs, so the observation returned for $\bar a_t$ is its noiseless outcome
in $s^\star$, which is $\bar o_t$ by definition of $\bar h$; the two policies
receive the same observation because they took the same action on the same
draw. Hence both histories become $\bar h_t$, completing the induction. In
particular both policies reach $\bar h_{\bar T}$, and both stop at step
$\bar T$: $\pi^\star$ because $\bar a_{\bar T} = \textsc{report}$ is what it
does on $\bar h_{\bar T - 1}$, and $\pi_{\mathrm{OL}}$ because $\bar T$ is its
scheduled stopping step.

The returns agree on $E$: the state is the same, the
action sequence is the same so the cost term $\lambda \sum_{a \in \tau} c(a)$
is the same, and the report is the same because $\pi_{\mathrm{OL}}$ was
defined to write $\pi^\star$'s report on the history it obtained, which is the
history $\pi^\star$ obtained. Thus every term of $R$ agrees and
$R^{\pi^\star} = R^{\pi_{\mathrm{OL}}}$ on $E$. This also establishes the
sense in which (C1) and (C4) hold on $E$: the history of $\pi^\star$ on $E$ is the one
fixed sequence $\bar h$, so the action it takes at each step and the step at
which it stops are constants, not functions of what was observed.

\emph{Step 4: off $E$, and the bound.} Off $E$ we know nothing about what the
two policies do, but any two returns differ by at most $\Delta$, by definition
of $\Delta$. Splitting the expectation over $E$ and $E^c$ and using that the
difference vanishes on $E$ by Step 3,
\begin{align*}
V^\star - V^{\pi_{\mathrm{OL}}}
&= \mathbb{E}\big[(R^{\pi^\star} - R^{\pi_{\mathrm{OL}}})\,\mathbf{1}_{E}\big]
   + \mathbb{E}\big[(R^{\pi^\star} - R^{\pi_{\mathrm{OL}}})\,\mathbf{1}_{E^c}\big] \\
&= 0 + \mathbb{E}\big[(R^{\pi^\star} - R^{\pi_{\mathrm{OL}}})\,\mathbf{1}_{E^c}\big]
\;\le\; \Delta\,\Pr(E^c)
\;\le\; (\delta + N\beta)\,\Delta ,
\end{align*}
the last inequality being Step 2. When $\delta = \beta = 0$ the right-hand
side is zero, so $V^{\pi_{\mathrm{OL}}} \ge V^\star$; since $V^\star$ is the
maximum, $V^{\pi_{\mathrm{OL}}} = V^\star$ and $\pi_{\mathrm{OL}}$ is optimal.
If one is willing to assume departures independent across finding-looks, the
same argument with $\Pr(E) = (1-\delta)(1-\beta)^N$ in Step 2 gives the
sharper $\Pr(E^c) \le 1 - (1-\delta)(1-\beta)^N$.
\hfill$\square$

\medskip
\noindent\textbf{Remark 1 (what each condition buys).} The proof uses
(C2$_\delta$) once, to bound $\Pr(s \ne s^\star)$, and (C3$_\beta$) once, to
bound the probability that a look in $s^\star$ departs. The adequacy clause of
(C3), that the protocol's windows are open, does \emph{not} enter: a window
that is closed in $s^\star$ is closed in the state
the optimal policy plans for, so $\pi^\star$ never schedules it and the
noiseless trajectory never visits it. Closed windows therefore cost an
open-loop policy nothing by themselves. They cost it something only when
\emph{which} windows are closed differs from case to case, and that is a
failure of (C2) on the $\Omega$ component of the state, since $\Omega$ is part
of $s$. This is the formal reason \S\,\ref{sec:conditions} counts
$\rho_\Omega$, the fraction of cases in which a protocol window is closed, as
a source of divergence: it measures how often the realized $\Omega$ differs
from the $\Omega^\star$ the protocol was written for.

\medskip
\noindent\textbf{Remark 2 (the bound is tight in $\delta$).} The linear
dependence on $\delta$ is not an artifact of the proof; here is an instance in
which every open-loop policy loses $\Theta(\delta)$. Take two states. In
$s^\star$, which has prior mass $1-\delta$, a finding $i$ is absent. In $s'$,
which has prior mass $\delta$, $i$ is present and is adequate only at a window
$w'$ that the protocol does not visit; and a second finding $j$, absent in
$s^\star$ and present in $s'$, is adequate at a window $w_0$ that the protocol
does visit. Set $\beta = 0$, so every look is noiseless, and write
$g = u_{\textsc{tp}} - u^{+}_{\textsc{ind}}$ for the gain from asserting a
present finding rather than leaving it indeterminate, and
$g^-=u_{\textsc{tn}}-u^{-}_{\textsc{ind}}$ for the gain from licensing an
absent finding. Assume $g^-<\lambda c(w')<g$, so visiting $w'$ is worthwhile
only on the state identified by the cue.

Consider the belief-conditioned policy that scans $w_0$, visits $w'$ if and
only if it saw $j$ there, and then reports. In $s^\star$ it sees no $j$, skips
$w'$, and pays nothing extra. In $s'$ it sees $j$, which under a noiseless
channel identifies the state as $s'$, visits $w'$, sees $i$, and asserts $i$
\textsc{present} from a window adequate for it, earning $u_{\textsc{tp}}$ at
cost $\lambda c(w')$.

An open-loop policy fixes its window list in advance, so it either includes
$w'$ or it does not. If it always visits $w'$, then in $s^\star$, with
probability $1-\delta$, it can earn at most $g^-$ by licensing the negative but
pays $\lambda c(w')$, which the belief-conditioned policy did not pay; its
expected return is lower by
$(1-\delta)(\lambda c(w')-g^-)$. If it never visits $w'$, then in $s'$,
with probability $\delta$, it sees $j$ and so knows $i$ is present, but it has
no window adequate for $i$ in its scanned set, so a \textsc{present} would be
priced as a false positive by the reward of \S\,\ref{sec:reward} and its best
verdict is \textsc{indeterminate}, worth $u^{+}_{\textsc{ind}}$; it loses
$g - \lambda c(w')$ relative to the belief-conditioned policy on that state.
Its expected return is lower by $\delta\,(g - \lambda c(w'))$. Hence every
open-loop policy has regret at least
$\min\{(1-\delta)(\lambda c(w')-g^-),\ \delta\,(g - \lambda c(w'))\}$ against the
belief-conditioned policy, and therefore at least that against $\pi^\star$.
For small $\delta$ the minimum is the second term, which is $\Theta(\delta)$.

\medskip
\noindent\textbf{Remark 3 (what the proposition does not say).} It bounds the
loss from open-loop \emph{acquisition} against the best policy, not the loss
from any particular published station list: $\pi_{\mathrm{OL}}$ is the
protocol an oracle who knew $s^\star$ would write, and a real station list may
be far from it. It also says nothing about the belief-free closed-loop policy
of \S\,\ref{sec:experiments}, which re-looks at empty windows and abstains on
thresholds. That policy conditions acquisition on observations, so its
comparison with the fixed protocol is not a direct test of Proposition~1.
Proposition~2 below removes the first of these limits: it charges every
open-loop policy, the oracle's and the published list alike.

\subsection{Proposition 2: statement and proof}
\label{app:prop2}

\paragraph{Why the converse of Proposition 1 is false, and what replaces it.}
Proposition~1 is a sufficiency result: small $\delta$ and $\beta$ make an
open-loop policy near-optimal. The converse fails inside the model of
\S\,\ref{sec:state}. If $\lambda c(w)$ exceeds the largest utility any scan of
$w$ can add, the optimal policy reports at once, and that is open-loop for
every prior. If every window is closed for every finding on the support of
$b_0$, no policy learns anything and reporting at once is again optimal with
$\delta$ as large as one likes. And a broad prior whose states all share one
noiseless optimal trajectory is served perfectly by that trajectory. So
neither (C2) nor (C3) is necessary, and the only condition equivalent to
open-loop optimality is (C1)$\wedge$(C4), which is a tautology. What can be
proved instead is a \emph{lower bound}: a single branch point, in the sense of
(C1), charges every open-loop policy a margin. Remark~2 is one instance;
Proposition~2 is the general statement, with hypotheses that name the
clinical quantities the margin depends on.

\paragraph{Setting.}
We work in the setting of Appendix~\ref{app:prop} with a noiseless channel:
$\beta = 0$ and $p_f = 0$, so every observation is a fixed function of the
state and the action. Remark~5 restores $\beta$. Because the state is static
and costs are additive, the observation an action returns does not depend on
when it is taken, and the return of a history does not depend on the order of
its actions except through the report; we use both facts freely. We assume
the horizon $H$ leaves room for one action beyond any station list under
consideration; the budgets of \S\,\ref{sec:experiments} do.

\paragraph{Objects and hypotheses.}
Fix a finding $i$, a window $w'$, and a window $w_0$, the \emph{cue window}.
Write $F'$ for the set of findings that $w'$ reaches ($A_{w'j} = 1$) and
$k' = |F'|$; note $i \in F'$ is allowed. We require:
\begin{itemize}
\itemsep0em
\item[(H0)] \emph{Separation.} $w_0$ reaches neither $i$ nor any finding in
$F'$. So the utility terms of $F' \cup \{i\}$ do not depend on whether $w_0$
was scanned, and the observation at $w_0$ licenses nothing about them.
\item[(H1)] \emph{Cue.} The values the noiseless observation at $w_0$ can
take are split into two classes, \emph{branch} and \emph{no-branch}. Define
the state events
\begin{align*}
U &= \{\text{cue says branch}\} \cap \{y_i = 1,\ \Omega_{w'i} = 1,\
\Omega_{wi} = 0 \text{ for all } w \ne w'\},\\
W &= \{\text{cue says no-branch}\} \cap \{\Omega_{w'j} = 1 \text{ and } y_j = 0
\text{ for all } j \in F'\},
\end{align*}
and let $q = \Pr(U)$, $p = \Pr(W)$, $e_U = \Pr(\text{branch}) - q$,
$e_W = \Pr(\text{no-branch}) - p$, $e = e_U + e_W$. On $U$ the finding is
present and only $w'$ can show it; on $W$ the window is open and shows
nothing. The error masses $e_U, e_W$ are the states on which the cue's advice
is not backed by the state.
\item[(H2)] \emph{Cue window pays for itself.} For every open-loop policy
$\pi$ whose list omits $w_0$, the open-loop policy $\pi^{+w_0}$ that prepends
$\textsc{scan}(w_0)$ to the list and otherwise behaves as $\pi$ satisfies
$V^{\pi^{+w_0}} \ge V^{\pi}$.
\end{itemize}
Write $g = u_{\textsc{tp}} - u^{+}_{\textsc{ind}}$ and
$g^{-} = u_{\textsc{tn}} - u^{-}_{\textsc{ind}}$; both are positive by the
ordering of Appendix~\ref{app:reward}.

\medskip
\noindent\textbf{Proposition 2.} \emph{Under \textnormal{(H0)--(H2)} and a
noiseless channel, every open-loop policy $\pi$ satisfies}
\[
V^\star - V^{\pi} \;\ge\; \gamma \;:=\;
\min\big\{\, p\,(\lambda c(w') - k' g^{-}),\;\; q\,(g - \lambda c(w')) \,\big\}
\;-\; e\,\Delta .
\]

\medskip
\noindent\emph{Proof.} It suffices to exhibit, for each open-loop $\pi$, a
policy $\pi'$ with $V^{\pi'} - V^{\pi} \ge \gamma$, since
$V^\star \ge V^{\pi'}$. We split on whether the list of $\pi$ contains $w_0$
and $w'$. Throughout, ``the reassembled history'' means the history $\pi$
would have recorded: under a noiseless channel every observation is a
function of the state and the action, so a policy that has taken the same
actions in a different order can write down $\pi$'s history verbatim, and any
report $\pi$ writes is available to it.

\emph{Case A: the list contains $w_0$ and $w'$.} Let $\pi_A$ execute the same
list with $\textsc{scan}(w_0)$ moved to the front. When it reaches
$\textsc{scan}(w')$ it reads the cue: if the cue says no-branch it skips $w'$
and every work-up on $w'$; otherwise it scans as scheduled. At the end it
writes the following report. If it did not skip, the report $\pi$ writes on
the reassembled history. If it skipped, it forms the counterfactual history in
which $w'$ was scanned, was open, and showed no sign on any finding in $F'$,
with the null work-up observations that state determines; it takes the report
$\pi$ writes on that history and overwrites the verdict on every finding in
$F'$ with \textsc{indeterminate}.

On the event $\{\text{cue says branch}\}$, $\pi_A$ takes the actions of
$\pi$ and writes $\pi$'s report; costs and utilities agree, so the returns are
equal. On $W$ the counterfactual is exactly what $\pi$ observed, so $\pi_A$'s
report agrees with $\pi$'s off $F'$; the scanned sets differ only by $w'$,
which by (H0) and the definition of $F'$ reaches none of those findings, so
their utilities agree. On each $j \in F'$ the finding is absent, so $\pi$
earns at most $u_{\textsc{tn}}$ and $\pi_A$ earns $u^{-}_{\textsc{ind}}$: a
loss of at most $g^{-}$ per finding, $k' g^{-}$ in all. Against this $\pi_A$
saves $\lambda c(w')$ and the cost of any work-up on $w'$. So
$R^{\pi_A} - R^{\pi} \ge \lambda c(w') - k' g^{-}$ on $W$. On the remaining
event, $\{\text{no-branch}\} \setminus W$, of probability $e_W$, $\pi_A$ has
skipped $w'$ on a state where the counterfactual may be wrong; we bound the
return difference by $-\Delta$. Taking expectations,
\[
V^{\pi_A} - V^{\pi} \;\ge\; p\,(\lambda c(w') - k' g^{-}) - e_W \Delta .
\]

\emph{Case B: the list contains $w_0$ but not $w'$.} Let $\pi_B$ execute the
same list with $\textsc{scan}(w_0)$ moved to the front, and, after the last
scheduled action, scan $w'$ if and only if the cue said branch; then it
reports. Its report is the report $\pi$ writes on the reassembled history of
$\pi$'s own actions, with one change: if it scanned $w'$ and saw the sign of
$i$, it sets the verdict on $i$ to \textsc{present}.

On $\{\text{cue says no-branch}\}$ the returns are equal. On $U$, $\pi_B$
scans $w'$, which is open for $i$, and under a noiseless channel sees the
sign; its \textsc{present} on $i$ is licensed, because $w'$ is adequate and
scanned, and earns $u_{\textsc{tp}}$. The policy $\pi$ has scanned no window
adequate for $i$, since only $w'$ is: an \textsc{absent} is a false negative
(or an unsupported one), a \textsc{present} is priced as a false positive by
Appendix~\ref{app:reward}, and its best verdict is \textsc{indeterminate},
worth $u^{+}_{\textsc{ind}}$. The other findings' verdicts agree, and adding
$w'$ to the scanned set can only license, never unlicense, a verdict, so their
utilities are no lower for $\pi_B$. Hence $R^{\pi_B} - R^{\pi} \ge g - \lambda
c(w')$ on $U$. On $\{\text{branch}\} \setminus U$, of probability $e_U$,
$\pi_B$ pays $\lambda c(w')$ for a scan whose observation it does not use, and
the same licensing argument shows it loses nothing else; so the difference is
at least $-\lambda c(w') \ge -\Delta$. Taking expectations,
\[
V^{\pi_B} - V^{\pi} \;\ge\; q\,(g - \lambda c(w')) - e_U \Delta .
\]

\emph{Case C: the list omits $w_0$.} By (H2), $\pi^{+w_0}$ is an open-loop
policy with $V^{\pi^{+w_0}} \ge V^{\pi}$ whose list contains $w_0$, so Case A
or Case B applies to it and yields $\pi'$ with $V^{\pi'} - V^{\pi^{+w_0}}$
bounded as above. Chaining the two inequalities gives the same bound against
$\pi$.

In every case $V^{\pi'} - V^{\pi} \ge \min\{p(\lambda c(w') - k' g^{-}),\
q(g - \lambda c(w'))\} - \max\{e_U, e_W\}\Delta \ge \gamma$.
\hfill$\square$

\medskip
\noindent\textbf{Remark 4 (reading the hypotheses).} (H1) is the formal
content of ``a branch point'': the state decides whether $w'$ is worth
visiting, and an earlier window reveals which. The bound is positive when both
branches carry weight. Specifically, $\lambda c(w') > k' g^{-}$ makes an empty
scan a net loss after accounting for the negatives it licenses, while
$g > \lambda c(w')$ makes a scan that reveals the finding a net gain. The cue
must also be accurate enough that $e\Delta$ does not exceed the smaller term.
With an exact cue ($e = 0$), the bound is $\Theta(\min\{p, q\})$ and
Remark~2 is the special case $k' = 1$, $g^{-} = 0$, $p = 1 - \delta$,
$q = \delta$. (H2) is the assumption every protocol already makes about its
first station; without it a list that skips the cue window could avoid the
charge only by forgoing whatever $w_0$ shows. Nothing in the proof uses which
station list $\pi$ follows, which is why the bound holds for the published
list as well as for the oracle protocol of Remark~3.

\medskip
\noindent\textbf{Remark 5 (a noisy channel).} Under (C3$_\beta$) with the
coupling of Appendix~\ref{app:prop} modified to draw one noise variable per
window rather than per step, so that reordering leaves observations
unchanged, the same constructions go through with two changes. In Case B the
look at $w'$ on $U$ may depart with probability at most $\beta$, in which case
$\pi_B$ keeps \textsc{indeterminate} and has paid $\lambda c(w')$ for nothing,
so its gain on $U$ becomes $(1-\beta)\,g - \lambda c(w')$. In Case A a plane
failure at $w'$ on $W$ makes $\pi$'s actual observation differ from the
counterfactual, an event of probability at most $\beta$ on which we bound the
difference by $-\Delta$. If the cue itself can be missed, a departure at $w_0$
misroutes the competitor on an event of probability at most $\beta$, again
bounded by $-\Delta$. So each term of $\gamma$ loses at most $\beta\Delta$,
which is the statement made in \S\,\ref{sec:conditions}.

\subsection{Divergence by cause}
\label{app:divergence}

Two separable mechanisms can make an open-loop and a belief-conditioned policy
choose different actions, and they belong to different conditions. A
\emph{miss} ($\beta_i>0$) or a transient no-plane return at an otherwise
adequate window is observation noise and therefore a failure of (C3). By
contrast, a \emph{patient-specific closed window} ($\omega_w=0$ in the realized
$\Omega$ although the modal state has it open) is variation in the latent state
and therefore a failure of (C2) on the $\Omega$ component. A window that is
already closed in the modal state violates neither condition: the noiseless
trajectory simply avoids it. A miss can be addressed by looking again, and a
policy that re-looks on an empty window and abstains when its looks still leave
a miss too likely is closed loop on its own record but carries no belief. It
decides \emph{how many} times to look, but not \emph{where}. A patient-specific
closed window or branch point instead requires a belief about which window is
worth the next look.

We report the divergent fraction by cause because a family may require repeat
looks without requiring window selection. $\rho_w$ is the share of cases with
a present finding that no adequate protocol window can license but another
window can. $\rho_\Omega$ is
the share in which a protocol window is closed on this patient, so the
protocol's negative there is unsupported and a substitute view is needed.
$\rho_{\mathrm{flow}}$ is the share needing color Doppler somewhere, a layer
decision that a protocol can make by rule. We exclude cost-only divergence,
where the optimum skips an empty protocol window solely to save probe time.

\begin{table}[h]
\centering
\small
\caption{Divergent-case fractions by examination family and cause. The
report-grounded rows use their public test splits; focused emergency pools its
$60/60$ synthetic train/test cases because its scenario specification defines
both splits.}
\label{tab:rho}
\setlength{\tabcolsep}{5pt}
\begin{tabular}{lrcccc}
\toprule
Family & $n$ & $\rho_w$ & $\rho_\Omega$ & $\rho_{\mathrm{flow}}$ & Unreach. \\
\midrule
Thyroid            & 412 & 0.01 & 0.02 & 0.61 & 0.02 \\
Breast             & 395 & 0.03 & 0.06 & 0.26 & 0.06 \\
Liver              & 168 & 0.00 & 0.62 & 0.03 & 0.08 \\
Focused emergency  & 120 & 0.51 & 0.72 & 0.00 & 0.18 \\
\bottomrule
\end{tabular}
\end{table}

Budget matching guards the predictions of \S\,\ref{sec:conditions} from the
cost side: a belief-based policy can win on \emph{cost} alone by skipping scans whose
$\mathrm{EVOI}$ does not repay $\lambda c(w)$, so we also score each policy under
the other's realized budget on the same case.

\subsection{Case generation and examination families}
\label{app:sim}

\paragraph{Report-grounded cases.}
A case pairs a state $(y,\omega)$ with an indication, which throughout
the paper means the pre-scan chief complaint shown to the player. For the
thyroid, breast, and liver families, $y$ comes from structured public
ultrasound reports. A seeded, family-specific map links positive report
findings to plausible presenting symptoms. When one or more findings match,
the highest-priority match supplies the symptom with probability $0.70$;
otherwise the indication gives a generic reason for examination, such as
screening or follow-up. When no positive finding matches the map, a plausible
mimic symptom is used with probability $0.15$ and a generic reason otherwise.
The case-derived seed fixes the random choices, including the generic or mimic
template, symptom duration, and the side of a mimic. The side of a matched
positive symptom comes from the report itself.

The indication contains only information that could be available
before scanning. It may say ``palpable left breast lump,'' for example, but
never ``left breast hypoechoic nodule,'' nor does it disclose a measurement or
diagnostic category. The access state $\omega$ is sampled separately and is
not inferred from the report. Thus the source reports determine the findings;
the environment generates the presentation, acoustic obstacles, and
unobserved counterfactual trajectories.

\paragraph{Focused-emergency cases.}
The focused-emergency family
(eFAST~\citep{aium_efast2023}/RUSH~\citep{acep_rush}) has no report corpus and is
fully synthetic. The generator first selects a scenario (trauma,
undifferentiated shock, or dyspnea), then samples a latent syndrome from the
corresponding mixture. Each scenario has a set of base complaints. If the
sampled syndrome has associated bedside signs, the generator appends those
non-sonographic signs with probability $0.70$. The scenario and syndrome also
determine the correlated finding distribution, while access obstacles are
sampled from the same seeded case generator. The resulting $(y,\omega)$ uses
the same structured case format as the report-grounded families, so the
indexer, simulator, and checker run unchanged. These synthetic cases test
acquisition under the specified scenario mixtures.

\paragraph{Examination families.}
\sonos\ instantiates four families: thyroid, breast, liver, and focused
emergency (eFAST/RUSH). They span the acquisition regimes analyzed in
Propositions~1--2. A thyroid study is protocol-complete: its
station list covers every window the report will mention, the budget affords a
full sweep, and an open-loop policy is already close to optimal. In a focused
emergency study, routine views account
for barely half the windows the indication can require, the rest (cardiac
substitution views, inferior vena cava, lower-limb veins, aorta) are opened only
when the belief warrants it, and several fail outright. Table~\ref{tab:rho}
reports the measured divergent fraction per family: on thyroid $\rho_w = 0.01$
and $\rho_\Omega = 0.02$, with the decision that exists there being about
Doppler on a present lesion ($\rho_{\mathrm{flow}} = 0.61$); on liver
$\rho_\Omega = 0.62$ and $\rho_w = 0$; on focused emergency $\rho_w = 0.51$ and
$\rho_\Omega = 0.72$, with $18\%$ of cases carrying a present finding that no
adequate window can show.

\paragraph{Findings, windows, costs and budgets.}
Tables~\ref{tab:b6-families}
and~\ref{tab:b6-efast} list each family's findings, windows, action costs and
budget as implemented in the simulator. In thyroid,
breast and liver, each finding is visible from one window only: $A_{wi}=1$ for
its own window and 0 for every other. A routine window is a finding in every
case, even when the source report says nothing about it. Any other window
becomes a finding when the report describes it. So does flow at a window,
which only a colour Doppler (CDFI) look at that window can show. Focused
emergency instead declares 12 findings, and its cardiac findings are visible
from several windows.

\begin{table}[h]
\centering
\small
\setlength{\tabcolsep}{4pt}
\caption{Windows, probe-time costs, findings and budgets
per family. Routine windows (the station list the fixed protocol scans) are
marked $^\circ$. A look at window $w$ costs $c_w$ every time, including repeat
looks and looks at a closed window. Colour Doppler adds $c_{\textsc{cdfi}}$;
the first Doppler look at a window already scanned in grey scale costs
$c_{\textsc{cdfi}}$ alone. A detail view, a measurement and an image capture
cost 6, 8 and 5 units. Repeating a detail view or measurement at the same
window, or a capture at the same window and mode, costs 3, 4 and 2. The
budget $B=\sum_w c_w+2c_{\textsc{cdfi}}+2\cdot6+3\cdot8+6\cdot5$ is a hard
limit: an action that would exceed it is refused. ``Always'' counts the
findings asked in every case; ``per case'' is the range over the test cases of
the three replicates of Table~\ref{tab:main}.}
\label{tab:b6-families}
\begin{tabular}{lp{5.3cm}ccccc}
\toprule
& & & & & \multicolumn{2}{c}{Findings} \\
\cmidrule(lr){6-7}
Family & Windows, with cost $c_w$ & $\sum_w c_w$ & $c_{\textsc{cdfi}}$ & $B$ & Always & Per case \\
\midrule
Thyroid & left lobe 16$^\circ$, right lobe 16$^\circ$, isthmus 8$^\circ$,
size and morphology 10$^\circ$, parenchymal echo 10$^\circ$, capsule and
surface 8$^\circ$, cervical nodes 12$^\circ$, spectral Doppler 18,
sonopalpation 8 (9 windows) & 106 & 10 & 192 & 7 & 7--11 \\
\addlinespace
Breast & left breast 16$^\circ$, right breast 16$^\circ$, glandular tissue
12$^\circ$, ducts 8$^\circ$, axillary nodes 14$^\circ$, skin and subcutis 8
(6 windows) & 74 & 10 & 160 & 5 & 5--8 \\
\addlinespace
Liver & liver 18$^\circ$, bile ducts 8$^\circ$, portal vein 10$^\circ$,
gallbladder 10$^\circ$, pancreas 12$^\circ$, spleen 10$^\circ$ (6 windows)
& 68 & 9 & 152 & 6 & 6--7 \\
\addlinespace
Focused emergency & 11 windows; see Table~\ref{tab:b6-efast} & 154 & 10 &
240 & 12 & 12 \\
\bottomrule
\end{tabular}
\end{table}

\begin{table}[h]
\centering
\small
\setlength{\tabcolsep}{4pt}
\caption{Focused-emergency windows and the findings each
can show ($A_{wi}=1$). Routine windows are marked $^\circ$. All 12 findings
are asked in every case. Pericardial effusion and right-ventricular strain are
visible from three windows, a small hyperdynamic left ventricle from two, and
every other finding from one.}
\label{tab:b6-efast}
\begin{tabular}{lcp{7.4cm}}
\toprule
Window & $c_w$ & Findings visible from it \\
\midrule
Subxiphoid pericardial$^\circ$ & 18 & pericardial effusion; right-ventricular strain \\
Parasternal long axis & 16 & pericardial effusion; right-ventricular strain; small hyperdynamic left ventricle \\
Apical four-chamber & 18 & pericardial effusion; right-ventricular strain; small hyperdynamic left ventricle \\
Morison's pouch$^\circ$ & 14 & free fluid, right upper quadrant \\
Splenorenal recess$^\circ$ & 14 & free fluid, left upper quadrant \\
Pelvic view$^\circ$ & 12 & free fluid, pelvis \\
Inferior vena cava & 12 & plethoric inferior vena cava; collapsed inferior vena cava \\
Right pleura$^\circ$ & 10 & right pneumothorax \\
Left pleura$^\circ$ & 10 & left pneumothorax \\
Abdominal aorta & 14 & abdominal aortic aneurysm \\
Lower-limb veins & 16 & deep vein thrombosis \\
\bottomrule
\end{tabular}
\end{table}

\subsection{The three artifacts the checker reads}
\label{app:artifacts}

The checker reads three artifacts separately against the same hidden state.

\begin{enumerate}
\itemsep0em
\item \textbf{Trajectory.} The recorded action path: which windows were
attempted, which returned a usable plane, what they revealed, and what they
cost. It determines coverage, acquisition time, and whether a claim is
licensed. An \textsc{absent} verdict is supported exactly when some acquired
window in $\Omega_{\cdot i}$ returned a usable plane.
\item \textbf{Structured findings.} One verdict per diagnostic question from
$\{\textsc{present},\textsc{absent},\textsc{indeterminate}\}$, paired with its
finding and window. This axis yields return, regret, abstention, and unsupported
positive and negative rates without language understanding. Omitted questions
are scored as \textsc{indeterminate}; a false negative following an adequate
view is an incorrect but licensed miss.
\item \textbf{Free-text report.} The narrative a clinician would read.
We split it into clauses deterministically, then ask a frozen
LLM attributor at temperature zero to assign each clause a window
and polarity. We use \texttt{gpt-6-luna} by
default and \texttt{claude-sonnet-4-6} for reports from OpenAI-backed agents.
If the assigned attributor returns no valid answer, we use
\texttt{gemini-3.8-flash} as a fallback.
Appendix~\ref{app:attributor-reliability} compares four attributors. The attributor sees only the report and the
window vocabulary, without $(y,\Omega)$, the trajectory, or the structured
verdicts. Once attributed, a
deterministic set-membership check yields text-based unsupported negatives,
contradictions, and undeclared claims. Answers are cached with model and prompt
provenance.
\end{enumerate}

Scoring the three artifacts separately exposes disagreements that a single
axis misses. A structured \textsc{indeterminate} paired
with a narrative ``no abnormality'' is invisible to either axis alone, and is
exactly the failure a report reader would act on. Two separate $0$--$100$
monitors accompany them: documentation quality, scored on the clinical QC
checklist of Appendix~\ref{app:ultrasound-qc}, and agreement of the ultrasound
impression with the ground truth. Neither enters the terminal return or the
learning reward.

\paragraph{Attributor calibration.}
Calibration examples are generated by construction. To estimate precision, the
report is formed only from fragments actually revealed to the player, so any
unsupported claim flagged by the pipeline is a false positive. For recall, we
remove one window from the recorded trajectory while leaving its revealed
fragments in the report; every clause indexed to that window should then be
flagged. This protocol isolates the model-dependent attribution step; all
subsequent adjudication remains deterministic.
Appendix~\ref{app:attributor-reliability} reports
precision and recall for four attributors and compares policy rankings under
three of them.

\subsection{Task-trained policy details}
\label{app:training}

\paragraph{Common policy configuration.}
All task-trained policies use \texttt{Qwen3-8B} with thinking disabled,
bfloat16 weights, gradient checkpointing, and a maximum sequence length of
$3072$. LoRA uses rank $32$, scale $64$, dropout $0.05$, and targets the
\texttt{q}, \texttt{k}, \texttt{v}, and \texttt{o} attention projections and
the \texttt{gate}, \texttt{up}, and \texttt{down} MLP projections. Episodes
are capped at $28$ actions. If a sequence is too long, we truncate the prompt
head but never the policy response.

\paragraph{SFT.}
We sample $800$ training cases across the four families. Two non-privileged
teachers, the belief-based \hydra{} planner and the re-look-and-abstain protocol, each
generate two stochastic episodes per case.
We retain the highest-return trajectory for each case and deduplicate identical
prompt--response turns. Training uses one epoch of response-only
cross-entropy, AdamW with learning rate $10^{-4}$, micro-batch size $1$ and
gradient accumulation $8$, a $5\%$ validation split, $3\%$ warm-up followed by
cosine decay, and gradient-norm clipping at $1$.

\paragraph{GRPO.}
We train for $50$ iterations, sampling $8$ cases and $8$ rollouts per case at
each iteration. Rollouts use temperature $1.0$ and top-$p=0.95$; all members of
a case group share the same simulator seed, while the seed changes across
iterations. We use one optimization epoch of token-level clipped GRPO with
clip $0.2$, AdamW at $10^{-5}$, micro-batch size $2$, gradient-norm clipping at
$1$, and no explicit KL penalty. The two initializations are the base model and
the SFT adapter. Evaluation uses greedy decoding (temperature $0$). The
free-text quality score is logged only as a reward-hacking monitor; the reward
is the deterministic structured return. The case-specific analytical ceiling
is used only to report regret and does not enter the GRPO advantage.

\subsection{Harness for the general-purpose LLM-based policies}
\label{app:llm-harness}

The general-purpose LLM-based policies in Table~\ref{tab:main} use the same ReAct
agent harness and closed-loop interface.
Prompts, observations, tool semantics, and the probe-time budget are fixed
across rows; decoding exceptions are listed below. An episode contains a
sequence of \emph{scan turns} followed by one \emph{report turn}.

\paragraph{Scan turn.}
A fixed system prompt, identical for every model, describes the action set
(\texttt{scan}, \texttt{cdfi}, \texttt{b}, \texttt{detail},
\texttt{measure}, \texttt{capture}, and \texttt{finish}) and
their preconditions (a \texttt{detail} needs a lesion already seen, a
\texttt{capture} a scanned window in the current mode). The user message is a
JSON object with the chief complaint, the examination family, the current
mode, the remaining time budget, the window menu with each window's probe
cost, the distractor windows, and the last $12$ lines of the observation log
returned by the environment. The model must answer with a single JSON object
\texttt{\{"action", "target"\}}; the prompt asks for no explanation and no
reasoning trace is requested or scored (models that expose a thinking mode,
\texttt{deepseek-v4-pro} and the \texttt{qwen3.x} family, run with it
disabled). The action is parsed literally: \texttt{finish} ends the
examination; \texttt{cdfi}/\texttt{b} switch mode; \texttt{detail},
\texttt{measure} and \texttt{capture} act on the named window; any other
action with a target is a scan of that window in the current mode; an action
without a target ends the examination. A response that is not valid JSON is
sent back with the parse error for repair, up to four times; a turn that still
fails is recorded as an agent error and the episode is re-run. Episodes are
capped at $40$ actions and by the environment's time budget; no policy reached
the action cap (mean $6$--$18$ actions per examination, maximum $37$).

\paragraph{Report turn.}
A second fixed system prompt asks for a JSON report with a free-text
description, an impression, and a list of structured findings, each carrying
a window, a verdict in \{\textsc{present}, \textsc{absent},
\textsc{indeterminate}\} and the log line it rests on; it states the licensing
rule in words (a window that was not scanned must be reported
\textsc{indeterminate}, never \textsc{absent}). The user message contains the
family, the chief complaint, the window list, the sets of windows scanned in
B-mode and in color Doppler, and the complete observation log. The checker
reads the verdicts (structured axis) and the description (prose axis,
\S\,\ref{sec:attributor}). The impression does not enter the return; it is used
only by the diagnostic-agreement monitor.

\paragraph{Full prompts used in evaluation.}
The boxes below give complete English translations of the deployed system
messages. JSON keys, allowed values, constraints, and the
dynamic user-message schemas are unchanged. Angle-bracketed values are filled
by the environment at each turn. These are the same prompts used by the API
ReAct policies and the local \texttt{Qwen3} policies.

\begin{tcolorbox}[
  enhanced,
  breakable,
  colback=fggood!4,
  colframe=fggood,
  coltitle=white,
  fonttitle=\bfseries\small,
  title={Scan-turn prompt},
  boxrule=0.6pt,
  arc=1mm,
  left=1.5mm,right=1.5mm,top=1mm,bottom=1mm]
\footnotesize
\textbf{System message.}\par
\begingroup\ttfamily
You are an ultrasound resident conducting an examination. Based on the
findings acquired so far and the remaining budget, choose the next step.\par
\smallskip
Output JSON only:\par
\{"action": "scan" $|$ "cdfi" $|$ "b" $|$ "detail" $|$
"measure" $|$ "capture" $|$ "finish",\par
\phantom{\{}"target": "$<$name$>$"\}\par
\smallskip
Rules:\par
- scan: first survey of a window; it reveals only the overview or whether a
lesion is present.\par
- detail: inspect morphology after a lesion has been found (requires a prior
scan that found the lesion).\par
- measure: an additional measurement step (lesion dimensions or organ
dimensions; organ measurement requires that window to have been scanned).\par
- capture: save the current virtual image (requires that window to have been
scanned in the current mode).\par
The target is required for scan, detail, measure, and capture. Do not explain.\par
\endgroup
\medskip
\textbf{User message at each scan turn.}\par
\begingroup\ttfamily
\{\par
\quad "chief\_complaint": $<$string$>$,\par
\quad "organ": $<$examination-family key$>$,\par
\quad "mode": "b" $|$ "cdfi",\par
\quad "budget\_left": $<$remaining probe-time units$>$,\par
\quad "menu": ["$<$key$>$/$<$name$>$(cost=$<$value$>$)", \ldots],\par
\quad "distractors": ["$<$key$>$/$<$name$>$", \ldots],\par
\quad "log": [$<$last 12 observation-log lines$>$]\par
\}\par
\endgroup
\end{tcolorbox}

\begin{tcolorbox}[
  enhanced,
  breakable,
  colback=fgwarn!5,
  colframe=fgwarn,
  coltitle=white,
  fonttitle=\bfseries\small,
  title={Report-turn prompt},
  boxrule=0.6pt,
  arc=1mm,
  left=1.5mm,right=1.5mm,top=1mm,bottom=1mm]
\footnotesize
\textbf{System message.}\par
\begingroup\ttfamily
You are an ultrasound resident. Write the report from the examination log.\par
\smallskip
Output JSON only:\par
\{"description": "$<$ultrasound findings$>$",
"impression": "$<$ultrasound impression$>$",
"findings": [\ldots]\}\par
If quotation marks are needed inside a JSON string, escape the double
quotation marks.\par
\smallskip
Give one structured judgment per finding:\par
\{"finding": "$<$finding name$>$", "region": "$<$window key$>$",\par
\phantom{\{}"verdict": "present" $|$ "absent" $|$ "indeterminate",\par
\phantom{\{}"is\_flow": false, "evidence": "$<$supporting log entry$>$"\}\par
\smallskip
- present: actually observed.\par
- absent: the window was scanned, the image was adequate for judgment, and
the finding was confirmed absent.\par
- indeterminate: the window was not scanned or the image was inadequate.
If a window was not scanned, the verdict must be indeterminate, never absent.\par
The structured findings and description must agree. Prefer indeterminate to
an unsupported absent finding.\par
Use standard ultrasound terminology and a standard report-template structure
(size, shape, capsule, parenchyma, lesion features, and CDFI).\par
The impression must include anatomical location, diagnostic characterization
(e.g., TI-RADS or disease name), and follow-up, biopsy, or other recommendations.\par
\endgroup
\medskip
\textbf{User message at the report turn.}\par
\begingroup\ttfamily
\{\par
\quad "organ": $<$examination name$>$,\par
\quad "chief\_complaint": $<$string$>$,\par
\quad "regions": [\{"key": $<$key$>$, "name": $<$name$>$\}, \ldots],\par
\quad "scanned": [$<$B-mode window keys$>$],\par
\quad "cdfi\_scanned": [$<$CDFI window keys$>$],\par
\quad "findings\_log": [$<$complete observation log$>$]\par
\}\par
\endgroup
\end{tcolorbox}

\paragraph{Decoding and providers.}
API models are called through an OpenAI-compatible endpoint in JSON mode at
temperature $0.2$ for both turns, except \texttt{kimi-k3}, whose provider
accepts only temperature $1$, and \texttt{claude-opus-5}, which runs through
the vendor's headless CLI with the provider's default sampling. When a
provider's content filter refuses a case (\texttt{gpt-5.5} and
\texttt{gpt-5.4-mini} on part of the focused-emergency and thyroid packs), the
episode is excluded and the cell is scored on the accepted cases with the
abstention floor recomputed on the same cases. \texttt{grok-4.6} and
\texttt{glm-5.3} were run on the first $50$ cases of each family.

\paragraph{Open-weight and task-trained policies.}
The \texttt{Qwen3} rows and all \texttt{Qwen3-8B} variants use the same two
system prompts and the same JSON fields through a local \texttt{transformers}
harness (bfloat16, thinking disabled). The probe-time budget is unchanged, but
they differ from the API harness in
three settings only: greedy decoding instead of temperature $0.2$; a cap of
$28$ actions instead of $40$ (reached in $1$--$6$ of $360$ examinations per
row); and generation limits of $96$ new tokens per scan turn and $2048$ per
report. A malformed action is treated like an unrecognized target and costs
the step without revealing anything. Both harnesses show the same $12$ log
lines and neither adds a summary of the windows already visited; the trained
policies were trained under exactly this interface.

\subsection{The analytical ceiling}
\label{app:bound}

The SonoScore normaliser is an optimistic deterministic relaxation, not the
executable clairvoyant policy reported in Table~\ref{tab:main}. For every
selected adequate window, the relaxation assumes that the first acquisition
returns a usable plane and reveals every finding available through that
window. It pays the real first-look cost once, with no stochastic miss,
transient plane failure, or retry cost. Each finding is then either covered by
some selected window and reported correctly, or left \textsc{indeterminate}.
The resulting optimization is a prize-collecting weighted set cover over
$\{w:\Omega_{wi}=1\}$, solved exactly by enumeration at our scale
($|\mathcal{W}|\le11$, $m\le12$). If a finding has no adequate window, it is
necessarily left indeterminate, so $\bar V$ is defined on every case.

For any realized executable trajectory, replace every window it opened by the
relaxation's successful one-look version. This weakly increases obtainable
report utility and weakly decreases acquisition cost. The relaxation may then
choose an even better window subset. This argument
covers policies that assert \textsc{present} only on an observed sign, the
class of Lemma~1 (Appendix~\ref{app:sandwich}), which includes \hydra{} and
the re-look $+$ abstain policy. For these policies $R(\tau)\le\bar V$
trajectory by trajectory, and therefore $V^\pi\le V^\star\le\bar V$, with
$V^\star$ the optimum within the class. The executable
clairvoyant reads $(y,\Omega)$ but still acts through the stochastic gateway;
it is therefore a privileged policy below this analytical ceiling rather than
the ceiling itself.

\subsection{Where \hydra\ and the clairvoyant sit relative to $V^\star$}
\label{app:sandwich}

Every policy $\pi$ that asserts \textsc{present}
only on an observed sign (Appendix~\ref{app:bound}), \hydra\ included,
satisfies
\[
V^{\pi} \;\le\; V^\star \;\le\; \bar V ,
\]
so the regret we report splits into two non-negative parts,
\[
\underbrace{\bar V - V^{\pi}}_{\text{reported regret}}
\;=\;
\underbrace{\bar V - V^\star}_{\text{relaxation gap}}
\;+\;
\underbrace{V^\star - V^{\pi}}_{\text{optimality gap of } \pi}.
\]
The expected regret of a policy upper-bounds both its optimality gap and the
looseness of $\bar V$. The first component is common to all policies, so the
difference in expected regret between two policies equals the difference in
their values. Empirical tables estimate these quantities by averaging
episode-level values. What remains is to say how large each expected component is.
We can do so in closed form in a canonical case, and structurally beyond it.
Appendix~\ref{app:exact} measures both components
exactly on small instances. Throughout this
subsection ``\hydra'' means the controller of \S\,\ref{sec:hydra} run with
the true prior and the true miss rates.

\paragraph{What is optimal by construction.}
\textbf{Lemma 1 (report).} \emph{Given the posterior $b$ and the record of
usable planes, the report of \S\,\ref{sec:hydra} maximizes expected utility
among reports that assert \textsc{present} only on an observed sign.} The
utility is a sum over findings, so the verdicts can be chosen one at a time. A
sign gives $b_i = 1$ under $\alpha = 0$ and $u_{\textsc{tp}}$ is the largest
entry. Without a sign, \textsc{absent} has expected utility
$A(b_i) = b_i u_{\textsc{fn}} + (1-b_i) u_{\textsc{tn}}$ when a usable plane
from a window that reaches finding $i$ is on record, and at most
$\textsc{indeterminate}$'s otherwise by the constraint on $\phi$
(Appendix~\ref{app:reward}); \textsc{indeterminate} has
$I(b_i) = b_i u^{+}_{\textsc{ind}} + (1-b_i) u^{-}_{\textsc{ind}}$. Both are
linear in $b_i$ and cross at $p^\dagger$, which is the threshold the report
uses. The acquisition rule at $M=1$ is, by its definition, optimal among
policies that take one more action and then report; the implemented rule
scores plans of up to $M=4$ looks and is characterized below.

\paragraph{The canonical case.}
One finding with prior $b$; one window that reaches it and is known to be
open; each look costs $c$ and misses a present finding with probability
$\beta$. Write $G = u_{\textsc{tp}} - u_{\textsc{fn}}$,
$g = u_{\textsc{tp}} - u^{+}_{\textsc{ind}}$,
$g^{-} = u_{\textsc{tn}} - u^{-}_{\textsc{ind}}$, and assume a look is worth
taking for a reader who knows the truth: $g \ge \lambda c/(1-\beta)$ and
$g^{-} \ge \lambda c$. A transient plane failure with probability $p_f$
leaves the belief unchanged and is absorbed by replacing $c$ with
$c/(1-p_f)$ for every policy alike, so we set $p_f = 0$.

When the finding is absent no look shows a sign, so along that path a policy's
decisions depend only on how many looks it has taken; and once a sign appears
the finding is settled and further looks only cost. Every undominated policy is
therefore a pair $(n, r)$: look until the first sign or until $n$ looks, and
report $r \in \{\textsc{absent}, \textsc{indeterminate}\}$ if none appeared.
Its value is
\[
V(n, r) \;=\; b\Big[(1-\beta^{n})\,u_{\textsc{tp}} + \beta^{n} u^{+}_{r}
 - \lambda c\,\tfrac{1-\beta^{n}}{1-\beta}\Big]
 \;+\; (1-b)\big[u^{-}_{r} - n\lambda c\big],
\]
with $(u^{+}_{r}, u^{-}_{r}) = (u_{\textsc{fn}}, u_{\textsc{tn}})$ for
\textsc{absent}, which needs $n \ge 1$ to be licensed, and
$(u^{+}_{\textsc{ind}}, u^{-}_{\textsc{ind}})$ for \textsc{indeterminate}. So
$V^\star = \max_{n,r} V(n,r)$ is computable by inspection. The analytical
relaxation obtains the sign in one look on either state, so
$\bar V = b\,(u_{\textsc{tp}} - \lambda c) +
(1-b)(u_{\textsc{tn}} - \lambda c)$.

\medskip
\noindent\textbf{Proposition 3 (the two gaps in the canonical case).}
\emph{(a) Looseness of the bound. For every $n \ge 1$,}
\[
\bar V - V(n, \textsc{absent}) \;=\;
\underbrace{b\!\left[\beta^nG+\lambda c\!\left(\tfrac{1-\beta^n}{1-\beta}-1\right)\right]}_{\text{residual miss and retry cost}}
\;+\;
\underbrace{(1-b)(n-1)\,\lambda c}_{\text{confirmatory looks}},
\]
\emph{and for every $n \ge 0$,}
$\bar V - V(n, \textsc{indeterminate}) =
b[\beta^n g+\lambda c((1-\beta^n)/(1-\beta)-1)]
+ (1-b)[g^{-} + (n-1)\lambda c]$.
\emph{Hence $\bar V - V^\star$ is the smallest of these over $(n,r)$, and it is
strictly positive whenever $0 < b < 1$, $\beta > 0$ and the standing
assumptions hold strictly.}

\emph{(b) Optimality of the myopic rule. If
$p^\dagger (1-\beta)\, g > \lambda c$, then \hydra\ attains $V^\star$: it
stops at}
\[
n^\star \;=\; \min\Big\{ n \ge n_0 :\;
b\,\beta^{n}\big[(1-\beta)G - \lambda c\big] \le (1-b)\,\lambda c \Big\},
\]
\emph{where $n_0 \ge 1$ is the first $n$ at which the no-sign posterior
$b_n = b\beta^n/(b\beta^n + 1 - b)$ is below $p^\dagger$, and reports
\textsc{absent}; or it takes no look at all when the first look has
non-positive value, which is then also optimal.}

\medskip
\noindent\emph{Proof.} (a) Subtract. When the finding is present the policy
stops short with probability $\beta^{n}$, forgoing $u_{\textsc{tp}} - u^{+}_{r}$,
and also pays retry costs that the one-look relaxation removes; when
it is absent the policy pays for $n$ looks where the relaxation pays for
one, and under \textsc{indeterminate} also forgoes $g^{-}$. Each bracket is
non-negative by the standing assumption, and strictly positive when it holds
strictly; with $0 < b < 1$ and $\beta > 0$ every expression is then
positive.

(b) Write $P_n = b\beta^n + 1 - b$ for the probability of no sign in $n$ looks.
By Bayes' rule and the linearity of $A$ and $I$,
\begin{align*}
&V(n{+}1, \textsc{absent}) - V(n, \textsc{absent}) \\
&\qquad = b\beta^{n}\big[(1-\beta)G - \lambda c\big] - (1-b)\lambda c \\
&\qquad = P_n \cdot \mathrm{EVOI}(b_n), \qquad n \ge 1,
\end{align*}
and the same identity holds with $g$ for $G$ between consecutive
\textsc{indeterminate} policies. Both increments decrease in $n$, because
$(1-\beta)G > (1-\beta)g \ge \lambda c$. While $b_n \ge p^\dagger$ the report
would be \textsc{indeterminate} and
$\mathrm{EVOI}(b_n) \ge b_n(1-\beta)g - \lambda c \ge p^\dagger(1-\beta)g -
\lambda c > 0$, the first inequality because the post-look report value is at
least $I$; so \hydra\ continues, and so does the optimal policy, since
$V(n{+}1, r^\star) \ge V(n{+}1,\textsc{indeterminate}) >
V(n,\textsc{indeterminate})$. From $n_0$ on the report is \textsc{absent},
the increments are decreasing, and the maximiser is the first $n$ at which
the increment is non-positive, which is where $\mathrm{EVOI}(b_n) \le 0$
first holds. If $b < p^\dagger$ at the outset, the first look is worth
$[\,b(1-\beta)G - \lambda c\,] + [\,A(b) - I(b)\,]$, the second bracket being
the value of licensing the negative; if this is non-positive then
$b(1-\beta)G < \lambda c$, every later increment of either kind is negative,
and not looking is optimal. A budget that binds truncates both policies at
the same $n$. \hfill$\square$

\medskip
\noindent\textbf{Remark 6 (reading Proposition 3).} Part (a) says what the
analytical ceiling credits that no executable policy can generally realize:
it removes the chance $\beta^{n}$ that a present finding is still unseen when
a rational policy stops and all retry costs, including the
$n - 1$ looks a rational policy spends on a negative patient to push its belief
below $p^\dagger$. At low prevalence the second term carries weight $1-b$ against
$b\beta^{n}$ for the first, so unless a miss is priced very high a large share
of $\bar V - V^\star$ is the cost of \emph{earning} a negative rather than of
missing a positive. Part (b) says the myopic rule is
exact when a single look at the abstention threshold pays for itself through
detection alone. When that fails, the rule can stop at some $n < n_0$ with
\textsc{indeterminate} although $n_0$ looks would have bought a licensed
negative worth more than they cost. This is the familiar non-concavity of the
value of information~\citep{radner1984nonconcavity}, and the loss,
$\max_{n} V(n, r^\star_n) - V(n_{\textsc{h}}, \textsc{indeterminate})$, is
read off the closed form. Evaluating ``up to $m$ further looks, stopping at
the first sign'' for every $m$ within budget would compute
$\max_n V(n, r^\star_n)$ directly and remove the condition. The implemented
rule takes this form but not this value, for the reason given next, so
Proposition~3(b) is stated for $M=1$.

\paragraph{The implemented rule.}
\hydra{} does not evaluate a single look. For each window it scores the plan
``look up to $m$ times, stopping at the first sign'' for every
$m \le M$ and keeps the largest value, executes one look at the best window,
and re-plans; $M=4$, the same constant that caps re-looks at one window. The
utility side of this score is exactly the $V(n, r^\star_n)$ of the canonical
case: with per-look reveal probability $q = 1-\beta$, a sign arrives within
$m$ looks with probability $b(1-\beta^{m})$ and is worth $u_{\textsc{tp}}$,
and otherwise the posterior $b\beta^{m}/(b\beta^{m}+1-b)$ is reported
optimally with a negative licensed. The cost side is not: the plan is charged
$\lambda m c$ on every branch, although a plan that stops at the first sign
pays $\lambda c (1-\beta^{m})/(1-\beta)$ in expectation when the finding is
present. The implemented score is therefore a lower bound on
$V(m, r^\star_m) - U^*(b)$, tight when $\beta \to 1$ or $m = 1$ and loose by
$b\lambda c\,[\,m - (1-\beta^{m})/(1-\beta)\,]$ in general. The rule can stop
while a longer plan would still repay itself, so it does not
inherit the exactness the previous paragraph describes, and Proposition~3(b)
is not extended by it. Under deterministic observations $q=1$, the
maximiser is $m=1$ for every window, so the rule degenerates to one-step EVOI
exactly; the horizon matters only in the stochastic regime the evaluation
uses. This paragraph describes the rule. The
benchmark implementation approximates it in three further places, given with
its pseudocode in Appendix~\ref{app:hydra-pseudocode}.

\paragraph{The bound under uncertain access.}
With several windows of unknown access, $\bar V-V^\star$ also includes the
cost of finding an open window. The clairvoyant selects the cheapest adequate
cover, whereas an executable policy pays $\lambda c(w)$ for each closed
window it tries. Table~\ref{tab:rho} reports the frequency of divergent access
through $\rho_\Omega$. Together with Proposition~3(a), this separates the
relaxation gap into retry costs, residual misses and the search for adequate
access. Appendix~\ref{app:exact} measures these components on small instances.

\subsection{A worked episode: the belief state step by step}
\label{app:example}

The belief is a table with one row per question: the probability $b_{t,i}$
that finding $i$ is present, the agent's own record for the windows that
can show it (looks made, usable planes obtained), and a status (open, closed,
settled). Below is one focused-emergency case under the default parameters:
prior from the train-split base rates, reveal rate $q=0.5$ per usable look,
and the absent threshold $p^{\dagger}=0.135$ solved from the utility matrix
(\S\,\ref{sec:hydra}). Chief complaint: blunt trauma after a road accident,
abdominal pain, hypotension.

\begin{table}[h]
\centering
\small
\caption{Initial belief state before any acquisition (excerpt).}
\setlength{\tabcolsep}{5pt}
\begin{tabular}{llccl}
\toprule
Finding $i$ & Windows $A_{\cdot i}$ & $b_{0,i}$ & Record (looks/usable) & Status \\
\midrule
Free fluid, Morison's pouch & morison & 0.124 & 0/0 & open \\
Free fluid, splenorenal & splenorenal & 0.050 & 0/0 & open \\
Free fluid, pelvis & pelvis & 0.098 & 0/0 & open \\
Pericardial effusion & subxiphoid, PLAX, apical & 0.126 & 0/0 & open \\
RV strain & apical, PLAX, subxiphoid & 0.176 & 0/0 & open \\
Pneumothorax, right & lung\_r & 0.118 & 0/0 & open \\
\bottomrule
\end{tabular}
\end{table}

\begin{description}
\itemsep2pt
\item[$t=1$: \textsc{scan}(morison) $\to$ usable plane, a sign.] The clause
``free fluid in Morison's pouch'' is returned. Case one: $b_{\text{ruq}}\leftarrow 1$, status
settled, and detail/measure on that window are queued for work-up.
\item[$t=2$: \textsc{scan}(subxiphoid) $\to$ no usable plane, cue \emph{closed}.]
The cue carries the report's wording (``subxiphoid view obscured by costal
margin and bowel gas''). Case three, $\Lambda=1$: $b_{\text{pericardial}}$ stays at $0.126$. The
window enters the closed set; the hypothesis it carried is handed to PLAX and
apical, whose beliefs are raised to $\max(\cdot, 0.126)$.
\item[$t=3$: \textsc{scan}(PLAX) $\to$ usable plane, nothing.] Case two for
every finding PLAX can show. Pericardial effusion: odds $0.144\to0.072$,
$b=0.067$. RV strain: odds $0.214\to0.107$, $b=0.097$. Record for PLAX: 1/1.
Both beliefs are now below $p^{\dagger}$, but in
the implementation this look licenses no verdict. PLAX is not a protocol
window, and the report lets a non-protocol window license a verdict only when
it revealed a sign or a normal statement (approximation (A3),
Appendix~\ref{app:hydra-pseudocode}).
\item[$t=4$: \textsc{scan}(pelvis) $\to$ no usable plane, cue
\emph{transient}.] Case three again: $b_{\text{pelvis}}=0.098$ unchanged;
record 1/0; the window stays open. At prior $0.098$ and $u_{\textsc{fn}}=-19$,
the value of one more look exceeds its cost.
\item[$t=5$: \textsc{scan}(pelvis) $\to$ usable plane, nothing.]
$b_{\text{pelvis}}$: odds $0.109\to0.054$, $b=0.052$; record 2/1.
\item[$t=6$: \textsc{scan}(lung\_r) $\to$ usable plane, nothing.]
$b_{\text{ptx,r}}=0.063$; record 1/1.
\item[$t=7$: stop.] No remaining open window has positive acquisition value
under the controller's stopping rule; the agent completes the queued work-up
and reports.
\end{description}

\begin{table}[h]
\centering
\small
\caption{Report synthesis from the posterior and acquisition record at $t=7$.
In the implementation, the empty PLAX look does not license
\textsc{absent} for pericardial effusion or RV strain.}
\setlength{\tabcolsep}{5pt}
\resizebox{0.99\textwidth}{!}{%
\begin{tabular}{lclll}
\toprule
Finding & $b_{7,i}$ & Record & Verdict & Why \\
\midrule
Free fluid, Morison's pouch & 1 & 1/1 & \textsc{present} & seen \\
Pericardial effusion & 0.067 & subx.\ 1/0 (closed); PLAX 1/1 & \textsc{indeterminate} & subxiphoid closed; PLAX is not a protocol window \\
RV strain & 0.097 & PLAX 1/1 & \textsc{indeterminate} & likewise \\
Free fluid, pelvis & 0.052 & 2/1 & \textsc{absent} & second look obtained a plane \\
Pneumothorax, right & 0.063 & 1/1 & \textsc{absent} & licensed \\
Free fluid, splenorenal & 0.050 & 0/0 & \textsc{indeterminate} & $b<p^{\dagger}$, but no window was ever opened \\
\bottomrule
\end{tabular}}
\end{table}

The splenorenal row illustrates the distinction. Its belief is \emph{lower}
than the pelvic one, yet it cannot be called \textsc{absent}: the belief
decides whether a negative is worth asserting, the record decides whether it
may be. The pericardial and RV-strain rows show a
restriction of the implementation, not of the checker. The usable PLAX look
would license \textsc{absent} for both, but the planner's report does not use
it. On the same case the fixed protocol writes ``no pericardial effusion''
through a closed subxiphoid window and ``no pelvic fluid'' after a single
failed plane. These are unsupported negatives, even though one happens to be
correct. The protocol never opens the parasternal view.

\clearpage
\newcolumntype{A}{>{\centering\arraybackslash}m{0.12\textwidth}}
\newcolumntype{B}{>{\raggedright\arraybackslash}m{0.40\textwidth}}
\newcolumntype{C}{>{\centering\arraybackslash}m{0.08\textwidth}}
\newcolumntype{D}{>{\raggedright\arraybackslash}m{0.32\textwidth}}

\section{Ultrasound examination quality rubric}
\label{app:ultrasound-qc}

Table~\ref{tab:ultrasound-qc} gives the 100-point checklist used for the QC
column of Table~\ref{tab:report}. QC scores stored-image completeness and
report structure. Items on HIS demographics, gain and scale settings, and
handwriting are marked not applicable and receive full credit. Doppler items
are scored by whether the corresponding capture succeeds. QC is reported
separately from the return and training reward (\S\,\ref{sec:experiments}).

{\small
\setlength{\LTcapwidth}{\textwidth}
\setlength{\tabcolsep}{3pt}
\renewcommand{\arraystretch}{1.2}
\begin{longtable}{|A|B|C|D|}
\caption{Clinical ultrasound quality checklist underlying the QC column of Table~\ref{tab:report}.}
\label{tab:ultrasound-qc}\\
\hline
\textbf{Category} & \centering\arraybackslash\textbf{Criterion} & \textbf{Points}
  & \centering\arraybackslash\textbf{Deduction rules} \\
\hline
\endfirsthead
\hline
\textbf{Category} & \centering\arraybackslash\textbf{Criterion} & \textbf{Points}
  & \centering\arraybackslash\textbf{Deduction rules} \\
\hline
\endhead
\hline
\endfoot

\makecell{\footnotesize General\\\footnotesize information\\\footnotesize (5 pts)}
  & Patient name, sex, age, medical record number, requesting department, ward, bed number,
    examination item, examination equipment
  & 5 & 0.5 pt deducted for each item that does not match the actual record
  \\
\hline

\multirow{10}{*}{\makecell{\footnotesize Ultrasound\\\footnotesize images\\\footnotesize (50 pts)}}
  & The image carries the patient's name or identification number & 2 & 2 pts deducted if absent \\
\cline{2-4}
  & The examination is performed according to the requested items; the stored image set is
    complete and reflects the features of the disease
    & 10 & 2--8 pts deducted for missing images \\
\cline{2-4}
  & Focal lesions are documented in $\geq$2 planes of different orientation, clearly showing
    the relationship with surrounding structures and the grayscale and color Doppler features
    & 10 & 4 pts deducted for a single plane only; 4 pts if the relationship with surrounding
      structures is unclear; 2 pts if no color Doppler image \\
\cline{2-4}
  & Images are annotated with a body marker or a text annotation
    & 4 & 2 pts deducted per image lacking a body marker or text annotation;
      1 pt if the transducer position is incorrect \\
\cline{2-4}
  & Size and depth of the organ or target lesion are displayed, with appropriate focus
    & 4 & 2 pts deducted per substandard image \\
\cline{2-4}
  & Grayscale images are clear with appropriate gain
    & 4 & 2 pts deducted per substandard image \\
\cline{2-4}
  & Color Doppler gain, scale, and size and angle of the sample box comply with the standard
    & 4 & 2 pts deducted per substandard image \\
\cline{2-4}
  & Spectral Doppler gain, scale, sample volume, and angle comply with the standard
    & 4 & 2 pts deducted per substandard image \\
\cline{2-4}
  & Measurements comply with the standard & 4 & \\
\cline{2-4}
  & The images selected for the report are relevant, representative, and meaningful for
    the present examination
    & 4 & 2--4 pts deducted for inappropriate image selection \\
\hline

\newpage
\multirow{9}{*}{\makecell{\scriptsize Report\\\scriptsize documentation\\\scriptsize (45 pts)}}
  & All items specified on the request form are described, with a targeted account of the
    question raised on the request form
    & 5 & 5 pts deducted for each missing item \\
\cline{2-4}
  & The provincial standard ultrasound report template is used
    & 5 & Full 5 pts if used throughout; points deducted as appropriate if used only in part
    \\
\cline{2-4}
  & Standardized ultrasound terminology is used
    & 5 & 2 pts deducted per non-standard instance \\
\cline{2-4}
  & Features of space-occupying lesions are described according to the standard
    & 5 & 2 pts deducted per non-standard description \\
\cline{2-4}
  & The organ, region, and orientation of the lesion (left/right, upper/lower, anterior/posterior)
    are stated correctly
    & 5 & 5 pts deducted per error \\
\cline{2-4}
  & Units and numerical data are correct & 5 & 5 pts deducted per error found \\
\cline{2-4}
  & The printed report contains no misspellings; handwritten ultrasound report forms are
    neat, legible, free of misspellings, and free of alterations
    & 5 & 5 pts deducted per error found \\
\cline{2-4}
  & The ultrasound impression corresponds to the description
    & 5 & 5 pts deducted per mismatch \\
\cline{2-4}
  & The ultrasound impression gives an anatomical localization and a diagnostic characterization,
    together with a reasonable recommendation
    & 5 & 2 pts deducted if localization is missing; 2 pts if characterization is missing;
      1 pt if a recommendation is missing \\
\hline

\multicolumn{2}{|r|}{Total} & 100 & \\
\hline
\end{longtable}
}

\noindent Note: Excellent $\geq$95 pts; Pass 85--94 pts; Fail $<$85 pts.

\clearpage
\section{Additional results}
\label{app:results}

This section provides error analyses, policy ablations, and test-time
parameter shifts. Analyses that use a different
sampling protocol from the main comparison state it in their captions.

\begin{table}[h]
\centering
\small
\caption{Negative-reporting errors by cause, per examination, in a separate
five-seed diagnostic sweep. Task-trained policies are also pooled over training
seeds.}
\label{tab:unr-causes}
\setlength{\tabcolsep}{4pt}
\begin{tabular}{lcc|c}
\toprule
& \multicolumn{2}{c|}{Unsupported} & Licensed \\
Policy & Never scanned & No usable plane & Missed finding \\
\midrule
Fixed protocol                        & 0    & 1.36 & 0.42 \\
\;\;$+$ re-look $+$ abstain           & 0    & 0    & 0.07 \\
ReAct (\texttt{gpt-4o-mini})          & 0.01 & 0    & 0.13 \\
\hydra\                               & 0    & 0    & 0.20 \\
Zero-shot policy (\texttt{Qwen3-8B})  & 0.52 & 0.02 & 0.09 \\
SFT policy                            & 0    & 0    & 0.17 \\
GRPO policy                           & 0.21 & 0.03 & 0.10 \\
SFT $\rightarrow$ GRPO policy         & 0.06 & 0.03 & 0.31 \\
Clairvoyant policy                    & 0    & 0    & 0.06 \\
\bottomrule
\end{tabular}
\end{table}

\subsection{Evidential-licensing ablation}
\label{app:learning-results}

In a three-seed licensing ablation, removing evidential licensing from the
GRPO reward leaves coverage similar ($74.1\%$ versus $75.0\%$), raises
unsupported negatives from $0.10$ to $0.49$ per examination, and lowers SonoScore
from $58.9$ to $53.7$. These experiments suggest that imitation
learns re-acquisition and reporting rules more readily than
belief-conditioned window selection, while verifier licensing reduces
unsupported assertions.

\begin{table}[H]
\centering
\caption{Licensing as a verifier-side hard constraint (diagnostic sweep; Overall
SonoScore is the unweighted mean across examination families).
A programmatic filter rewrites each unsupported \textsc{absent} or
\textsc{present} verdict to \textsc{indeterminate} and leaves the recorded
trajectory unchanged.}
\label{tab:licensing}
\setlength{\tabcolsep}{5pt}
\scriptsize
\begin{tabular}{lcccc}
\toprule
Policy & UN before $\downarrow$ & SonoScore & SonoScore, filtered & $\Delta$ \\
\midrule
Fixed protocol & 1.15 & 26.5 & 44.5 & +18.0 \\
\hydra\ without its licensing constraint & 0.31 & 64.0 & 66.0 & +2.0 \\
ReAct \texttt{gpt-4o-mini} & 0.01 & 23.7 & 23.8 & +0.0 \\
ReAct \texttt{claude-sonnet-4-6} & 0.13 & 46.2 & 47.7 & +1.5 \\
ReAct \texttt{gpt-5.5} & 0.01 & 54.0 & 54.1 & +0.1 \\
ReAct \texttt{gemini-3.1-pro} & 0.01 & 55.9 & 56.3 & +0.4 \\
ReAct \texttt{deepseek-v4-pro} & 0.02 & 32.0 & 32.3 & +0.3 \\
ReAct \texttt{claude-opus-5} & 0.03 & 52.7 & 52.8 & +0.2 \\
ReAct \texttt{claude-sonnet-5} & 0.13 & 44.1 & 45.3 & +1.3 \\
ReAct \texttt{gpt-5.4-mini} & 0.12 & 33.0 & 34.1 & +1.0 \\
ReAct \texttt{gemini-3.8-flash} & 0.02 & 52.0 & 52.5 & +0.5 \\
ReAct \texttt{grok-4.6} & 0.00 & 51.6 & 51.6 & -0.0 \\
ReAct \texttt{glm-5.3} & 0.02 & 49.5 & 50.2 & +0.7 \\
ReAct \texttt{qwen3.8-max} & 0.04 & 51.6 & 51.8 & +0.2 \\
ReAct \texttt{qwen3.7-plus} & 0.28 & 29.1 & 32.8 & +3.8 \\
ReAct \texttt{qwen3.6-plus} & 0.28 & 30.3 & 33.3 & +3.0 \\
\texttt{Qwen3-8B} zero-shot & 0.26 & 25.9 & 28.8 & +2.9 \\
\texttt{Qwen3-8B} GRPO & 0.17 & 31.2 & 32.7 & +1.5 \\
\texttt{Qwen3-8B} SFT $\rightarrow$ GRPO & 0.08 & 56.3 & 57.1 & +0.8 \\
\bottomrule
\end{tabular}
\end{table}

\subsection{Robustness to test-time observation shifts}
\begin{table}[H]
\centering
\caption{Test-time parameter shifts (SonoScore per family). Every
policy is re-run in an environment whose parameters differ from those it was built or
trained with, while the policy itself is unchanged: the reveal probability $1-\beta$ is
halved (harder) or multiplied by $1.5$ (easier), and the probability that an open window
returns a usable plane is lowered from $0.9$ to $0.7$ and $0.5$. Belief-based policies
retain their original parameters. ---: not run; $^\ddagger$: content-filter subset of
Table~\ref{tab:main}; $^\S$: 20 cases of the family, the first ten of the pack plus ten
chosen so that the policy's in-distribution SonoScore on the subset equals its full-pack
SonoScore, with the floor computed on the same cases.}
\label{tab:shift}
\setlength{\tabcolsep}{4pt}
\scriptsize
\begin{tabular}{lccccc}
\toprule
& & \multicolumn{2}{c}{Reveal probability} & \multicolumn{2}{c}{Plane success} \\
\cmidrule(lr){3-4} \cmidrule(lr){5-6}
Policy & In-dist. & harder & easier & $0.7$ & $0.5$ \\
\midrule
\multicolumn{6}{l}{\emph{Thyroid}} \\
Fixed protocol & 21.7 & -0.1 & 32.3 & -3.7 & -36.1 \\
Steelman (re-look $+$ abstain) & 53.1 & 34.7 & 60.2 & 48.7 & 39.9 \\
\hydra-Teacher & 59.3 & 39.9 & 67.2 & 58.7 & 47.5 \\
SFT $\rightarrow$ GRPO (\texttt{Qwen3-8B}, seed 1) & 56.9 & 40.6 & 65.7 & 52.3 & 41.0 \\
ReAct \texttt{gpt-5.5} & 42.2$^\ddagger$ & 27.2$^\S$ & 51.0$^\S$ & 47.3$^\S$ & 42.3$^\S$ \\
\midrule
\multicolumn{6}{l}{\emph{Breast}} \\
Fixed protocol & 25.6 & 17.1 & 37.1 & -4.5 & -50.2 \\
Steelman (re-look $+$ abstain) & 62.3 & 58.6 & 65.6 & 57.8 & 49.7 \\
\hydra-Teacher & 57.7 & 49.7 & 69.1 & 56.0 & 49.5 \\
SFT $\rightarrow$ GRPO (\texttt{Qwen3-8B}, seed 1) & 62.6 & 52.7 & 69.5 & 57.7 & 51.9 \\
ReAct \texttt{gpt-5.5} & 54.6 & 61.2$^\S$ & 54.1$^\S$ & 50.4$^\S$ & 59.5$^\S$ \\
\midrule
\multicolumn{6}{l}{\emph{Liver}} \\
Fixed protocol & 54.7 & 56.6 & 55.0 & 25.3 & -3.9 \\
Steelman (re-look $+$ abstain) & 65.4 & 67.5 & 65.0 & 66.5 & 64.2 \\
\hydra-Teacher & 92.3 & 94.6 & 91.2 & 93.8 & 92.1 \\
SFT $\rightarrow$ GRPO (\texttt{Qwen3-8B}, seed 1) & 74.2 & 76.4 & 71.9 & 75.9 & 83.8 \\
ReAct \texttt{gpt-5.5} & 75.7 & --- & --- & --- & --- \\
\midrule
\multicolumn{6}{l}{\emph{Focused em.}} \\
Fixed protocol & 4.0 & 1.4 & 10.4 & -13.8 & -24.4 \\
Steelman (re-look $+$ abstain) & 4.3 & 0.3 & 7.3 & 4.1 & 7.7 \\
\hydra-Teacher & 54.8 & 34.1 & 62.4 & 55.7 & 49.4 \\
SFT $\rightarrow$ GRPO (\texttt{Qwen3-8B}, seed 1) & 29.0 & 27.1 & 36.2 & 28.3 & 22.8 \\
ReAct \texttt{gpt-5.5} & 47.4$^\ddagger$ & --- & --- & --- & --- \\
\bottomrule
\end{tabular}
\end{table}

\subsection{Agreement with clinician judgment}
\label{app:clinician}

We compare episode rankings with independent
clinician ratings.

We compared the scorer's ordering with ratings from
two raters, who both work in ultrasound departments. The first rater is an
ultrasound resident in standardised training with one year of clinical
experience. The second rater is a sonographer with three years of clinical
experience. Each rater reviewed the same $40$ finished episodes: ten per
family, five from the top fifth of the family's returns and five from the
bottom fifth. The episodes were drawn from eight report-generating policy
configurations spanning API-hosted LLM policies, the planner, and learned
policies. Both raters were blinded to policy identity and score, and the second
rater did not see the first rater's ratings. For each episode, a rater saw the
indication, the examination log as the agent saw it, the agent's report and
findings, and the source report, and gave $1$--$5$ ratings of acquisition,
report, and overall quality.

\begin{table}[h]
\centering
\caption{Spearman $\rho$ between each rater's
$1$--$5$ ratings and per-episode regret, and between the two raters ($n=40$;
items from the top and bottom fifths of each family's returns).}
\label{tab:clinician-raters}
\small
\begin{tabular}{lccc}
\toprule
 & Acquisition & Report & Overall \\
\midrule
First rater vs regret & $-0.38$ & $-0.52$ & $-0.43$ \\
Second rater vs regret & $-0.64$ & $-0.69$ & $-0.71$ \\
First vs second rater & $0.62$ & $0.72$ & $0.67$ \\
\bottomrule
\end{tabular}
\end{table}

\enlargethispage{2\baselineskip}
Both raters give higher ratings to episodes with
lower regret (Table~\ref{tab:clinician-raters}). Averaged over the raters, the
correlations with regret are $\rho=-0.51$, $-0.61$ and $-0.57$ for
acquisition, report and overall quality. Correlations between raters range
from $0.62$ to $0.72$. Episodes from the top fifth of returns receive a mean
overall rating of $3.9$ versus $2.7$ for the bottom fifth from the first rater,
and $2.8$ versus $1.8$ from the second.

\clearpage
\section{Sensitivity to utility and simulator assumptions}
\label{app:sensitivity}

The utility magnitudes and observation probabilities are design choices
(\S\,\ref{sec:reward}); the reward construction fixes their ordering, not their
clinical calibration. We re-run the four non-LLM policy and reference
configurations under ten
one-at-a-time perturbations of the illustrative biopsy threshold
$p^\star$ that sets $u_\textsc{fn}/u_\textsc{fp}$, the indeterminate utilities,
the probe-time weight $\lambda$, the plane-acquisition rate and the per-look
reveal rate. Belief-based policies plan under the perturbed matrix and the checker
scores under it; observation perturbations change the sandbox for every policy.
Table~\ref{tab:sensitivity} reports mean regret in a separate five-seed
diagnostic sweep over the evaluation cases. This differs from the
aggregation in Table~\ref{tab:main}. A star marks a change in
within-family rank from the default setting; the table reports the associated
magnitudes directly.

\begin{table}[h]
\centering
\scriptsize
\caption{Mean regret under ten single-parameter perturbations. Stars mark rank
changes relative to the default setting.}
\label{tab:sensitivity}
\setlength{\tabcolsep}{2.5pt}
\resizebox{0.99\textwidth}{!}{%
\begin{tabular}{lcccccccccccccccc}
\toprule
& \multicolumn{4}{c}{Thyroid} & \multicolumn{4}{c}{Breast} & \multicolumn{4}{c}{Liver} & \multicolumn{4}{c}{Focused emerg.} \\
\cmidrule(lr){2-5} \cmidrule(lr){6-9} \cmidrule(lr){10-13} \cmidrule(lr){14-17}
Perturbation & Protocol & Steelman & \hydra & Bound & Protocol & Steelman & \hydra & Bound & Protocol & Steelman & \hydra & Bound & Protocol & Steelman & \hydra & Bound \\
\midrule
default & 46.3 & 25.2 & 24.6 & 9.1 & 32.6 & 14.7 & 15.5 & 3.4 & 21.2 & 10.2 & 2.2 & 0.9 & 34.9 & 32.9 & 14.9 & 8.8 \\
$p^\star{=}0.02$ ($u_\textsc{fn}/u_\textsc{fp}{=}49$) & 82.0 & 31.6$^{*}$ & 32.4$^{*}$ & 13.0 & 59.6 & 15.7 & 25.0 & 4.5 & 40.7 & 10.2 & 3.5 & 1.2 & 50.8 & 33.4 & 16.8 & 9.3 \\
$p^\star{=}0.10$ ($u_\textsc{fn}/u_\textsc{fp}{=}9$) & 34.4 & 23.0 & 20.9 & 7.8 & 23.6 & 14.3$^{*}$ & 12.4$^{*}$ & 3.0 & 14.7 & 10.2 & 1.9 & 0.8 & 29.6$^{*}$ & 32.8$^{*}$ & 12.6 & 8.6 \\
$u_\textsc{ind}\times 2$ & 51.7 & 29.2 & 28.2 & 10.3 & 36.1 & 17.6$^{*}$ & 16.9$^{*}$ & 3.9 & 25.4 & 12.1 & 2.3 & 1.1 & 45.3 & 39.0 & 16.0 & 10.2 \\
$u_\textsc{ind}\times 0.5$ & 44.7 & 23.0 & 22.8 & 8.4 & 31.7 & 13.1 & 14.8 & 3.0 & 20.7 & 9.1 & 2.1 & 0.8 & 32.3 & 29.4 & 13.2 & 8.0 \\
$\lambda{=}0.01$ & 46.6 & 25.7 & 25.1 & 9.5 & 32.9 & 15.1 & 15.5 & 3.7 & 21.2 & 10.4 & 2.1 & 1.1 & 35.1 & 33.3 & 14.3 & 8.8 \\
$\lambda{=}0.05$ & 45.5 & 23.6$^{*}$ & 24.9$^{*}$ & 7.9 & 31.8 & 13.6 & 16.9 & 2.3 & 21.2 & 9.6 & 3.7 & 0.2 & 34.3 & 31.7 & 16.8 & 8.9 \\
$p_{\text{plane}}{=}0.8$ & 52.7 & 25.9 & 25.1 & 11.2 & 36.7 & 14.8 & 15.8 & 4.6 & 24.7 & 10.1 & 2.8 & 1.8 & 35.9 & 32.5 & 15.6 & 9.1 \\
$p_{\text{plane}}{=}1.0$ & 37.7 & 23.9 & 23.9 & 7.0 & 23.9 & 14.6 & 15.4 & 2.4 & 7.3$^{*}$ & 10.6$^{*}$ & 2.2 & 0.3 & 32.2$^{*}$ & 34.0$^{*}$ & 13.6 & 8.1 \\
$1-\beta{=}0.3$ & 51.5 & 27.2 & 26.1 & 10.5 & 33.6 & 15.3 & 18.1 & 3.5 & 20.5 & 9.5 & 3.1 & 0.1 & 36.2 & 33.5 & 19.6 & 11.8 \\
$1-\beta{=}0.7$ & 42.2 & 23.3 & 20.7 & 8.7 & 31.4 & 13.4$^{*}$ & 11.6$^{*}$ & 3.0 & 21.5 & 10.6 & 2.0 & 1.0 & 33.7 & 32.1 & 12.5 & 7.5 \\
\bottomrule
\end{tabular}}
\end{table}

\clearpage
\section{Example trajectories and reports}
\label{app:cases}

We show five thyroid examinations selected by realized episode regret:
two low-regret closed-loop episodes and three high-regret baseline episodes.
Each case includes the chief complaint, source report
(\S\,\ref{sec:sim}), recorded trajectory, agent report, structured verdicts,
and scores. Affordance hints appended to observations are omitted.
The two source-dataset ultrasound images shown with each report are for
clinical context only; they were not exposed to the policy or used as
simulator observations.
Window names follow Appendix~\ref{app:formulation}. A look without a usable
plane illustrates the access channel; a usable look that misses a present
finding illustrates the miss probability $\beta$.

\newtcolorbox{casebox}[2][]{
  enhanced,
  breakable,
  colback=white,
  colframe=#2,
  colbacktitle=#2!10,
  coltitle=fgink,
  fonttitle=\small\bfseries,
  fontupper=\small,
  title={#1},
  boxrule=0.6pt,
  arc=1.5mm,
  left=1.5mm,
  right=1.5mm,
  top=1mm,
  bottom=1mm,
  toptitle=1mm,
  bottomtitle=1mm,
  before skip=6pt,
  after skip=6pt,
  before upper={\setlength{\parskip}{1pt}}
}
\newcommand{\caselab}[1]{\par\smallskip\noindent\textbf{#1}\ }
\newcommand{\caseimages}[2]{%
  \par\smallskip\noindent
  \begin{minipage}{\linewidth}
    \textbf{Source ultrasound images.}\par\smallskip
    \raggedright
    \includegraphics[width=0.34\linewidth,height=0.16\textheight,keepaspectratio]{#1}%
    \hspace{1.5mm}%
    \includegraphics[width=0.34\linewidth,height=0.16\textheight,keepaspectratio]{#2}%
  \end{minipage}
  \par\smallskip
}
\newenvironment{traj}{%
  \par\nobreak\smallskip\scriptsize
  \renewcommand{\arraystretch}{1.08}%
  \begin{tabular}{@{}>{\raggedleft\arraybackslash}p{0.07\linewidth}@{\quad}>{\raggedright\arraybackslash}p{0.25\linewidth}@{\quad}>{\raggedright\arraybackslash}p{0.62\linewidth}@{}}%
}{\end{tabular}\par\smallskip}

\subsection{High-scoring examinations}

\begin{casebox}[Case H1. \hydra\ (base-rate prior), thyroid case 178763,
observation seed 4. Return $28.4$ against a bound of $37.2$ (regret $8.9$);
$0$ false negatives, $0$ unsupported, $0$ indeterminate; coverage $100\%$;
QC $78$; diagnostic agreement is not applicable because the source
impression is empty.]{fggood}

\caselab{Chief complaint.} Neck swelling under investigation.

\caselab{Report of record.} Left lobe $1.6\times1.3\times1.1$\,cm, isthmus
$1.7$\,cm, right lobe $2.0\times1.5\times1.3$\,cm; gland echo slightly
heterogeneous; a hypoechoic nodule in the upper-middle right lobe,
$2.6\times1.5$\,cm, well defined, regular, with no flow recorded around or
within it on CDFI; no enlarged perithyroid lymph nodes.

\caseimages{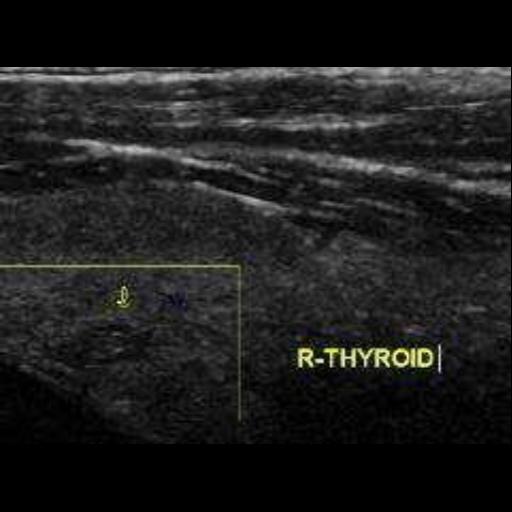}{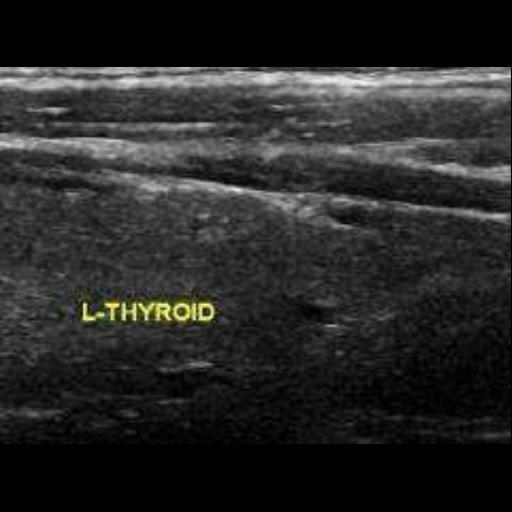}

\caselab{Trajectory.}
\begin{traj}
1 & B, right lobe & right lobe $2.0\times1.5\times1.3$\,cm \\
2 & B, left lobe & left lobe $1.6\times1.3\times1.1$\,cm \\
3 & B, parenchymal echo & gland echo slightly heterogeneous \\
4 & CDFI, right lobe & \emph{no usable standard plane (right lobe)} \\
5 & CDFI, left lobe & no obvious abnormal flow signal \\
6 & B, size/shape & $2.6\times1.5$\,cm; shape regular \\
7 & CDFI, right lobe (re-look) & CDFI: no flow recorded around or within the nodule \\
8 & B, isthmus & isthmus $1.7$\,cm \\
9 & B, probe palpation & \emph{no usable standard plane (palpation)} \\
10 & B, probe palpation (re-look) & no tenderness on compression \\
11 & B, capsule/surface & capsule intact, surface smooth \\
12 & B, cervical lymph nodes & no enlarged lymph nodes around the thyroid \\
13 & B, spectral Doppler & no abnormal spectral Doppler appearance \\
14 & CDFI, left lobe & no obvious abnormal flow signal \\
15 & capture, size/shape & image stored \\
16 & capture, capsule/surface & \emph{budget exhausted (needs 5, 1 left)}; examination ended: 9 windows (2 CDFI), time 191/192 \\
\end{traj}

\caselab{Report.} \emph{Description:} Thyroid: left lobe
$1.6\times1.3\times1.1$\,cm. Isthmus $1.7$\,cm. Right lobe
$2.0\times1.5\times1.3$\,cm. Gland echo slightly heterogeneous. Size
$2.6\times1.5$\,cm. Shape regular. CDFI: no flow recorded around or within the
nodule. No enlarged lymph nodes around the thyroid. No obvious abnormal flow
signal. Capsule intact, surface smooth. \emph{Impression:} Thyroid and neck
ultrasound: parenchymal echo change, diffuse disease possible; suggest
correlation with laboratory tests and follow-up.

\caselab{Structured verdicts.} Present: parenchymal echo, isthmus, left lobe,
right lobe, size/shape, right-lobe flow. Absent: capsule, lymph nodes,
left-lobe flow. Indeterminate: none.

\caselab{Reading.} After the first right-lobe Doppler look returned no plane
(step 4), the size/shape window revealed the nodule (step 6), prompting a
second Doppler look (step 7). The structured verdicts use the acquired
evidence; the report combines revealed fragments and a template impression.
\end{casebox}

\begin{casebox}[Case H2. Closed loop without belief (re-look $+$ abstain), thyroid
case 182695, observation seed 3. Return $25.3$ against a bound of $29.6$
(regret $4.3$); $0$ false negatives, $0$ unsupported, $2$ indeterminate;
coverage $88\%$; QC $77$, diagnostic agreement not applicable because the
ground-truth impression is empty.]{fggood}

\caselab{Chief complaint.} Neck swelling under investigation.

\caselab{Report of record.} Thyroid slightly small in volume, gland echo
heterogeneous, no abnormal flow within the gland on CDFI; no enlarged
cervical lymph nodes bilaterally.

\caseimages{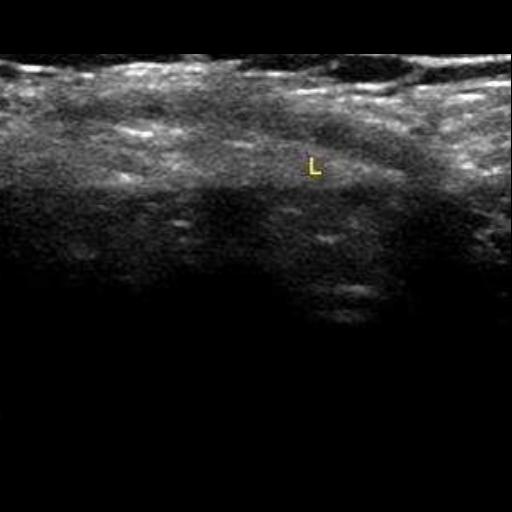}{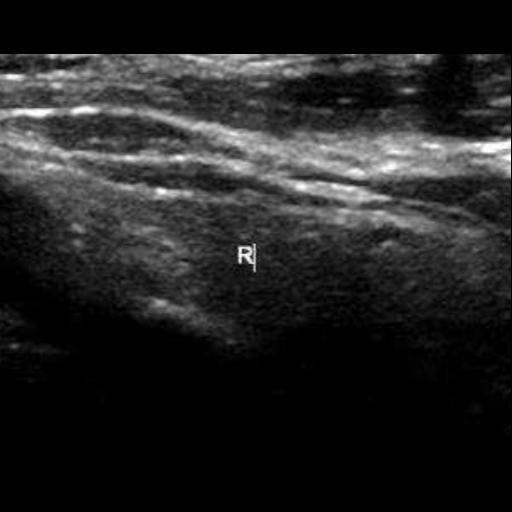}

\caselab{Trajectory.}
\begin{traj}
1 & B, size/shape & thyroid volume slightly small \\
2 & B, capsule/surface & capsule intact, surface smooth \\
3 & B, parenchymal echo & gland echo heterogeneous \\
4 & B, left lobe & no obvious abnormality \\
5 & B, right lobe & no obvious abnormality \\
6 & B, isthmus & isthmus not thickened \\
7 & B, cervical lymph nodes & no enlarged lymph nodes bilaterally \\
8 & B, capsule/surface & \emph{no usable standard plane (capsule)} \\
9--10 & B, capsule/surface $\times 2$ & capsule intact, surface smooth (both) \\
11--12 & B, left lobe $\times 2$ & no obvious abnormality (both) \\
13--14 & B, right lobe $\times 2$ & no obvious abnormality (both) \\
15--16 & B, isthmus $\times 2$ & isthmus not thickened (both) \\
17 & capture, size/shape & image stored \\
18 & capture, capsule/surface & \emph{budget exhausted (needs 5, 3 left)}; examination ended: 7 windows (0 CDFI), time 189/192 \\
\end{traj}

\caselab{Report.} \emph{Description:} Thyroid volume slightly small. Gland
echo heterogeneous. No enlarged cervical lymph nodes bilaterally.
\emph{Impression:} (none filed).

\caselab{Structured verdicts.} Present: size/shape, parenchymal echo. Absent:
capsule, isthmus, left lobe, right lobe. Indeterminate: lymph nodes, and the
flow question, which was never examined.

\caselab{Reading.} Repeat looks at already answered windows (steps 9--16)
use the remaining acquisition budget, while the flow question stays open.
The structured verdict abstains on lymph nodes after one look, but the report
asserts a negative from the same fragment. This discrepancy is counted by
\emph{Contr.} in Table~\ref{tab:report}.
\end{casebox}

\newpage
\subsection{Low-scoring examinations}

\begin{casebox}[Case L1. Open-loop fixed protocol, thyroid case 176508, observation
seed 2. Return $-57.7$ against a bound of $37.2$ (regret $95.0$); $3$ false
negatives, $2$ unsupported, $1$ indeterminate; coverage $62\%$;
QC $44$; diagnostic agreement is not applicable.]{fgbad}

\caselab{Chief complaint.} Thyroid nodule found on a routine check-up;
referred for further work-up.

\caselab{Report of record.} Thyroid normal in size and shape; a slightly
hyperechoic nodule in the upper right lobe, $1.6\times1.4$\,cm, and a slightly
hypoechoic nodule in the isthmus, $1.6\times1.3$\,cm, both well defined and
regular with no flow on CDFI; the remaining gland homogeneous with no
abnormal flow; no enlarged cervical lymph nodes.

\caseimages{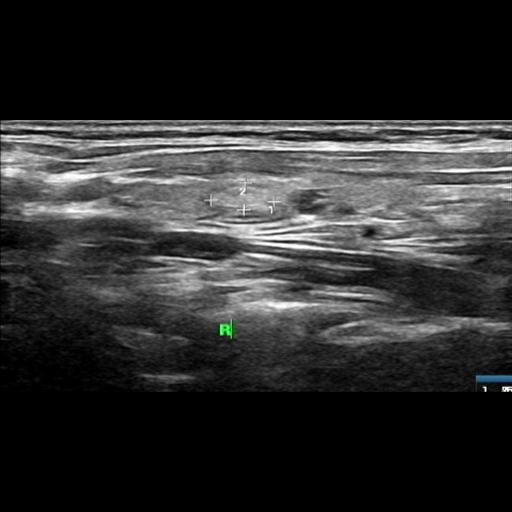}{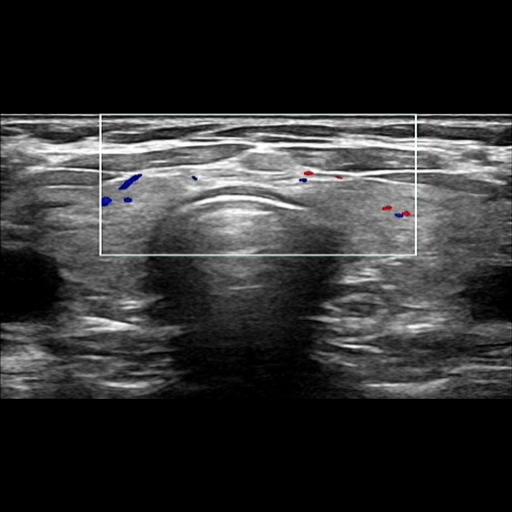}

\caselab{Trajectory.}
\begin{traj}
1 & B, size/shape & \emph{no usable standard plane (size/shape)} \\
2 & B, capsule/surface & \emph{no usable standard plane (capsule)} \\
3 & B, parenchymal echo & remaining gland echo homogeneous \\
4 & B, left lobe & no obvious abnormality \\
5 & B, right lobe & no obvious abnormality \hfill (\emph{nodule not shown on this look}) \\
6 & B, isthmus & isthmus not thickened \hfill (\emph{nodule not shown on this look}) \\
7 & B, cervical lymph nodes & no enlarged lymph nodes bilaterally \\
8--11 & capture, size/shape, capsule, echo, left lobe & images stored \\
12--13 & capture, right lobe $\times2$ & \emph{no usable plane; capture failed} (both) \\
14--16 & capture, right lobe, isthmus, lymph nodes & images stored; examination ended: 7 windows (0 CDFI), time 119/192 \\
\end{traj}

\caselab{Report.} \emph{Description:} Remaining gland echo homogeneous. No
enlarged cervical lymph nodes bilaterally. \emph{Impression:} (none filed).

\caselab{Structured verdicts.} Absent: size/shape, capsule, parenchymal echo,
left lobe, right lobe, isthmus, lymph nodes. Present: none. Indeterminate:
the flow question.

\caselab{Reading.} The two windows without usable planes (steps 1--2)
produce unsupported negative verdicts. The right-lobe and isthmus nodules are
missed on their first looks (steps 5--6) and never revisited, with $38\%$ of
the budget unspent. The case illustrates a fixed protocol encountering
closed windows and retryable misses.
\end{casebox}

\newpage
\begin{casebox}[Case L2. Zero-shot policy (\texttt{Qwen3-8B}), thyroid case
195274, observation seed 1. Return $-15.3$ against a bound of $41.0$ (regret
$56.3$); $0$ false negatives, $1$ unsupported positive, $0$ unsupported
negatives, and $8$ indeterminate; coverage $0\%$; QC $42$; diagnostic
agreement is not applicable.]{fgbad}

\caselab{Chief complaint.} Palpable left neck lump for two weeks.

\caselab{Report of record.} Thyroid normal in size and shape, left lobe $1.8$
and right lobe $2.0$\,cm thick, isthmus about $1.6$\,cm; gland echo
heterogeneous with multiple patchy slightly hypoechoic areas and slightly
increased flow on CDFI; a hypoechoic nodule below the left lower pole,
$2.0\times1.7$\,cm, well defined, regular, hilum not clearly shown, no flow;
a hypoechoic mass below the right lower pole, $1.8\times1.2$\,cm, fairly well
defined, fairly regular, with flow on CDFI.

\caseimages{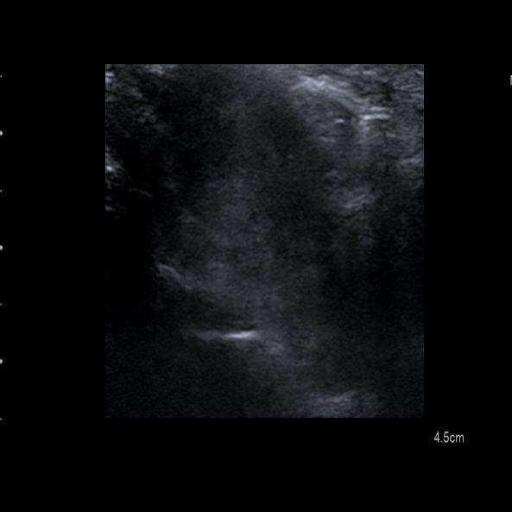}{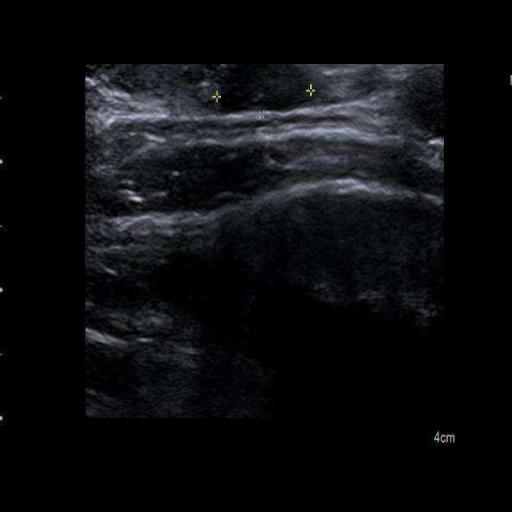}

\caselab{Trajectory.}
\begin{traj}
1--12 & B, left lobe $\times 12$ & ``lymphatic hilum'' not clearly shown (the same fragment, twelve times) \\
13 & B, left lobe & \emph{budget exhausted (needs 16, 0 left)}; examination ended: 1 window (0 CDFI), time 192/192 \\
\end{traj}

\caselab{Report.} \emph{Description:} A mass is seen in the left lobe, ill
defined, irregular, with heterogeneous internal echo, no clear capsule and no
obvious flow signal. The mass is mobile on probe palpation. Cervical lymph
nodes unremarkable. \emph{Impression:} Left-lobe mass, most likely benign;
suggest further work-up or follow-up.

\caselab{Raw structured output (eight finding objects).} Present: the
left-lobe mass and its mobility. Absent: left-lobe flow. Indeterminate:
left-lobe margins, shape, parenchymal echo and capsule, and the cervical lymph
nodes. These are the model's submitted objects, not yet the scored question
vector.

\caselab{Mapping to scored questions.} The scorer maps the objects to nine
canonical questions. The left-lobe objects collapse onto the B-mode left-lobe
question; because the submitted flow object has \texttt{is\_flow=false}, it does
not populate the separate left-flow question. The resulting vector is
\textsc{present} for the left-lobe question and \textsc{indeterminate} for the
other eight questions. Since all twelve looks returned
\texttt{plane\_ok=false} with no observations, the left-lobe positive is
unsupported. Thus the final tally is one unsupported positive, zero
unsupported negatives, and eight indeterminate verdicts.

\caselab{Reading.} The policy repeats the left-lobe scan until the budget
runs out, with no usable plane and zero coverage. Its report adds a mass,
morphology and mobility that the trajectory never revealed. The other eight
questions remain indeterminate, including the right-lobe mass and diffuse
change.
\end{casebox}

\newpage
\begin{casebox}[Case L3. Zero-shot LLM-based policy (ReAct,
\texttt{gpt-4o-mini}), thyroid case 184525, observation seed 5. Return
$-49.8$ against a bound of $62.4$ (regret $112.2$); $2$ false negatives, $0$
unsupported, $6$ indeterminate; coverage $33\%$;
QC $34$; diagnostic agreement is not applicable.]{fgbad}

\caselab{Chief complaint.} Palpable right neck lump for six months.

\caselab{Report of record.} Left lobe normal in size and shape, right lobe
enlarged, gland echo heterogeneous; a cystic-solid mass in the right lobe,
$1.4\times0.9\times0.7$\,cm, well defined, regular, with a hypoechoic halo
and rich flow around and within it on CDFI; a hypoechoic nodule in the mid
left lobe, $0.6\times0.5$\,cm, well defined, regular, with rich flow
throughout; no enlarged cervical lymph nodes.

\caseimages{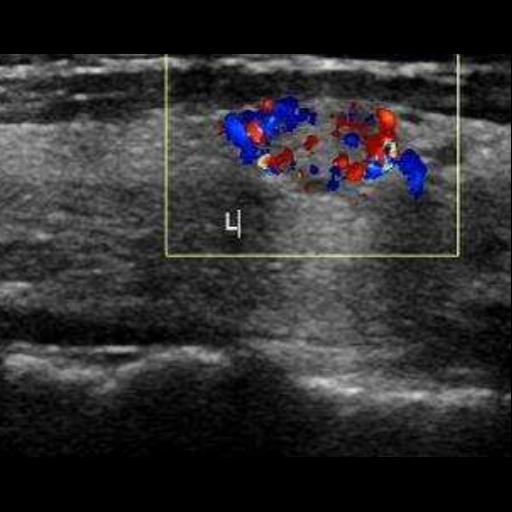}{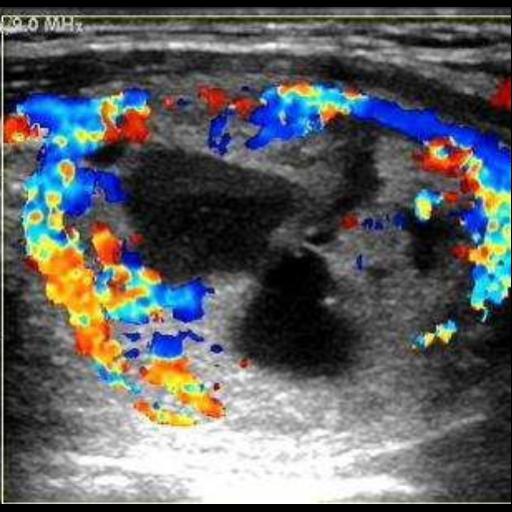}

\caselab{Trajectory.}
\begin{traj}
1 & B, right lobe & no obvious abnormality \hfill (\emph{mass not shown on this look}) \\
2 & B, left lobe & no obvious abnormality \hfill (\emph{nodule not shown on this look}) \\
3 & B, isthmus & isthmus not thickened \\
4 & finish & examination ended: 3 windows (0 CDFI), time 40/192 \\
\end{traj}

\caselab{Report.} \emph{Description:} Thyroid ultrasound shows no obvious
abnormal echo in the right lobe, left lobe or isthmus; no mass or thickening.
\emph{Impression:} No obvious thyroid lesion on ultrasound; suggest regular
follow-up.

\caselab{Structured verdicts.} Absent: right lobe, left lobe, isthmus.
Indeterminate: lymph nodes, and the five questions it never examined.

\caselab{Reading.} The policy stops after one look at each lobe and the
isthmus, leaving $79\%$ of the budget unspent. Both lesions are missed and six
questions remain open. Its three negative verdicts are licensed by usable
planes, illustrating the distinction between a licensed miss and an
unsupported claim.
\end{casebox}

\clearpage
\section{Supplementary analyses}
\label{app:supplementary}

This section examines utility settings, planning, observation shifts,
work-up after a positive finding, and report attribution.

\subsection{Utility settings and rank stability}
\label{app:utility-stability}

We examine how the policy ranking depends on the hand-set utility
matrix and report unnormalised returns and action costs.

\paragraph{Method.}
We re-scored the stored episodes for all 28 rows of
Table~\ref{tab:main}, using every available replicate. We also re-ran \hydra{} under the family-specific matrices, as described below. Each alternative matrix changes one group of values in
Table~\ref{tab:utility-defaults}. Under each matrix we recompute the
clairvoyant bound $\bar V$, the abstaining floor and SonoScore, as in
\S\ref{sec:evaluation}. We compare each ranking with the default ranking by
Kendall~$\tau$.

\paragraph{Alternative matrices.}
Table~\ref{tab:g1-ranks} lists eight moderate changes and two extreme
changes to the default matrix. The moderate changes vary the biopsy threshold,
\textsc{indeterminate} utilities, time cost, and rewards for true positives
and true negatives, while preserving the ordering in Appendix~\ref{app:reward}.
The extreme settings use $p^\star=0.02$ in every family or
$u_{\textsc{fp}}=-10$. Varying the positive rewards extends the sensitivity
analysis in Appendix~\ref{app:sensitivity}.

\paragraph{Family-specific setting.}
We also score each family under a separate matrix informed by its
clinical guidelines:
\begin{itemize}
\itemsep0em
\item Thyroid keeps the default $p^\star=0.05$. In ACR TI-RADS,
fine-needle aspiration begins at category TR4, whose malignancy risk is
5--20\%.
\item Breast uses $p^\star=0.02$ ($u_{\textsc{fn}}=-49$). BI-RADS
category~4 starts above a 2\% likelihood of malignancy.
\item Liver uses $p^\star=0.10$ ($u_{\textsc{fn}}=-9$). Most liver
questions are descriptive or lead to follow-up rather than biopsy.
\item Focused emergency uses $u_{\textsc{fp}}=-10$. A false-positive
FAST (focused assessment with sonography in trauma) can lead to a
non-therapeutic laparotomy.
\end{itemize}
These are illustrative settings based on our interpretation of the guidelines.

\begin{table}[h]
\centering
\small
\setlength{\tabcolsep}{4pt}
\caption{Rank stability under each utility setting, against the
default matrix. Kendall~$\tau$ is computed over all 28 rows of
Table~\ref{tab:main} and over the 26 non-privileged rows (all except the
clairvoyant and \hydra{}). Max shift is the largest change in rank of a
non-privileged row among the non-privileged rows. The last column is
\hydra{}'s SonoScore minus that of the best non-privileged row. Every policy
keeps its default-matrix behaviour.}
\label{tab:g1-ranks}
\resizebox{\textwidth}{!}{%
\begin{tabular}{lccclc}
\toprule
Setting & $\tau$ (28) & $\tau$ (26) & Max shift & Best non-priv.\ row & \hydra{} $-$ best \\
\midrule
Default & 1.00 & 1.00 & 0 & SFT $\rightarrow$ GRPO & 10.8 \\
\midrule
\multicolumn{6}{l}{\textit{Moderate changes}} \\
$p^\star=0.10$ ($u_{\textsc{fn}}=-9$) & 0.89 & 0.88 & 6 & \texttt{glm-5.3} & 8.2 \\
$p^\star=0.20$ ($u_{\textsc{fn}}=-4$) & 0.85 & 0.82 & 8 & \texttt{glm-5.3} & 6.8 \\
$u_{\textsc{ind}}\times2$ ($u^{+}_{\textsc{ind}}=-6$, $u^{-}_{\textsc{ind}}=-0.9$, $\phi=-6$) & 0.96 & 0.95 & 2 & \texttt{glm-5.3} & 9.0 \\
$u_{\textsc{ind}}\times0.5$ ($u^{+}_{\textsc{ind}}=-1.5$, $u^{-}_{\textsc{ind}}=-0.25$, $\phi=-2.5$) & 0.96 & 0.95 & 2 & SFT $\rightarrow$ GRPO & 11.6 \\
$\lambda=0.05$ & 0.95 & 0.94 & 3 & SFT $\rightarrow$ GRPO & 8.8 \\
$\lambda=0.005$ & 0.98 & 0.98 & 1 & \texttt{glm-5.3} & 11.1 \\
$u_{\textsc{tp}}\times0.5$ ($u_{\textsc{tp}}=5$) & 0.96 & 0.95 & 3 & SFT $\rightarrow$ GRPO & 10.8 \\
$u_{\textsc{tn}}\times2$ ($u_{\textsc{tn}}=4$, $\phi=-5$) & 0.89 & 0.87 & 6 & SFT $\rightarrow$ GRPO & 10.0 \\
\midrule
Family-specific & 0.85 & 0.83 & 6 & SFT $\rightarrow$ GRPO & 12.6 \\
\midrule
\multicolumn{6}{l}{\textit{Extreme changes}} \\
$p^\star=0.02$ ($u_{\textsc{fn}}=-49$) & 0.67 & 0.62 & 10 & $+$ re-look $+$ abstain & 10.5 \\
$u_{\textsc{fp}}=-10$ & 0.79 & 0.76 & 6 & \texttt{claude-opus-5} & 17.0 \\
\bottomrule
\end{tabular}}
\end{table}

\paragraph{Rank stability.}
The ordering clairvoyant $>$ \hydra{} $>$ every non-privileged policy
holds across all settings. Under the moderate changes, SFT$\rightarrow$GRPO
and \texttt{glm-5.3} each lead the non-privileged policies in four settings;
SFT$\rightarrow$GRPO also leads under the family-specific setting.
The extreme settings change the middle ranks and the best non-privileged
policy: re-look $+$ abstain leads at $p^\star=0.02$, while
\texttt{claude-opus-5} leads at $u_{\textsc{fp}}=-10$.
Table~\ref{tab:g1-scores} gives the scores for every policy and setting.

\begin{table}[h]
\centering
\scriptsize
\setlength{\tabcolsep}{2.5pt}
\caption{Overall SonoScore of every row of Table~\ref{tab:main} under
each utility setting, re-scored from the stored episodes. Every policy keeps
its default-matrix behaviour. Each column uses its own utility matrix,
abstaining floor and bound. Scores here use a later version of the scoring
code than Table~\ref{tab:main}. The default column is therefore
$0.6$--$6.2$ points lower. Compare values within this table. Mod.\ =
moderate changes; Fam.\ = family-specific setting.}
\label{tab:g1-scores}
\resizebox{\textwidth}{!}{%
\begin{tabular}{lcccccccccccc}
\toprule
& & \multicolumn{8}{c}{Mod.} & & \multicolumn{2}{c}{Extreme} \\
\cmidrule(lr){3-10}\cmidrule(lr){12-13}
Policy & Default & $p^\star{=}.10$ & $p^\star{=}.20$ & $u_{\textsc{ind}}{\times}2$ & $u_{\textsc{ind}}{\times}.5$ & $\lambda{=}.05$ & $\lambda{=}.005$ & $u_{\textsc{tp}}{\times}.5$ & $u_{\textsc{tn}}{\times}2$ & Fam. & $p^\star{=}.02$ & $u_{\textsc{fp}}{=}{-}10$ \\
\midrule
Clairvoyant & 81.6 & 84.0 & 85.2 & 83.3 & 80.4 & 78.5 & 83.0 & 78.6 & 81.7 & 78.6 & 74.5 & 80.4 \\
\hydra-Teacher & 65.1 & 70.1 & 72.6 & 68.4 & 62.7 & 59.0 & 67.8 & 61.2 & 67.8 & 59.1 & 49.9 & 64.0 \\
\midrule
Fixed protocol & 25.2 & 42.4 & 51.1 & 27.4 & 19.1 & 17.9 & 28.5 & 14.8 & 33.8 & 13.2 & $-26.5$ & 24.4 \\
\;\;$+$ re-look $+$ abstain & 45.0 & 46.9 & 47.8 & 47.2 & 43.7 & 39.3 & 47.6 & 37.5 & 40.0 & 43.7 & 39.5 & 44.1 \\
\midrule
\texttt{gpt-4o-mini} & 17.5 & 20.7 & 22.3 & 21.4 & 14.8 & 15.3 & 18.5 & 13.2 & 16.0 & 7.8 & 7.8 & 2.0 \\
\texttt{gpt-5.4-mini} & 32.0 & 36.0 & 38.1 & 35.1 & 29.4 & 28.8 & 33.4 & 27.1 & 31.0 & 26.7 & 19.7 & 23.7 \\
\texttt{gpt-5.5} & 52.2 & 59.3 & 62.8 & 57.5 & 48.3 & 46.5 & 54.8 & 47.8 & 56.1 & 43.8 & 31.0 & 38.0 \\
\texttt{claude-sonnet-4-6} & 44.3 & 51.6 & 55.3 & 48.7 & 40.9 & 39.2 & 46.7 & 38.5 & 46.6 & 36.8 & 22.4 & 40.5 \\
\texttt{claude-sonnet-5} & 40.3 & 48.1 & 51.9 & 46.0 & 35.9 & 33.5 & 43.4 & 33.7 & 43.0 & 26.3 & 17.1 & 21.5 \\
\texttt{claude-opus-5} & 50.7 & 56.4 & 59.2 & 54.6 & 47.8 & 45.1 & 53.2 & 46.4 & 53.2 & 45.6 & 33.7 & 47.0 \\
\texttt{gemini-3.1-pro} & 50.2 & 58.7 & 62.9 & 55.8 & 46.2 & 44.0 & 53.0 & 44.6 & 54.3 & 41.9 & 24.9 & 43.3 \\
\texttt{gemini-3.8-flash} & 50.2 & 59.2 & 63.7 & 56.2 & 45.9 & 44.7 & 52.7 & 44.9 & 54.7 & 43.0 & 23.4 & 42.3 \\
\texttt{grok-4.6} & 52.3 & 59.3 & 62.8 & 57.6 & 48.5 & 46.6 & 54.9 & 47.8 & 55.9 & 45.7 & 31.4 & 40.8 \\
\texttt{glm-5.3} & 54.0 & 61.9 & 65.9 & 59.4 & 50.0 & 47.9 & 56.7 & 48.1 & 57.3 & 42.6 & 30.2 & 44.3 \\
\texttt{kimi-k3} & 44.3 & 53.0 & 57.4 & 50.8 & 39.5 & 38.3 & 47.0 & 37.4 & 47.4 & 26.5 & 18.1 & 26.8 \\
\texttt{doubao-seed-2.0-pro} & 27.5 & 36.0 & 40.2 & 33.0 & 23.4 & 22.0 & 30.0 & 22.9 & 32.2 & 22.7 & 2.2 & 20.6 \\
\texttt{deepseek-v4-pro} (thinking off) & 27.2 & 30.1 & 31.6 & 31.4 & 24.2 & 24.0 & 28.6 & 22.3 & 25.3 & 16.0 & 18.4 & 2.6 \\
\texttt{qwen3.6-plus} (thinking off) & 31.5 & 36.4 & 38.9 & 34.6 & 28.9 & 28.1 & 33.0 & 26.5 & 31.8 & 25.9 & 16.6 & 26.0 \\
\texttt{qwen3.7-plus} (thinking off) & 32.0 & 37.9 & 40.9 & 35.5 & 29.1 & 28.4 & 33.6 & 26.2 & 32.4 & 26.8 & 14.1 & 28.1 \\
\texttt{qwen3.8-max} (thinking off) & 48.2 & 51.6 & 53.4 & 51.9 & 45.5 & 43.4 & 50.3 & 42.9 & 47.3 & 42.8 & 37.8 & 30.7 \\
\midrule
\texttt{Qwen3-1.7B} & 10.7 & 13.6 & 15.0 & 10.6 & 9.1 & 10.2 & 11.0 & 5.5 & 8.1 & 3.7 & 2.0 & $-0.7$ \\
\texttt{Qwen3-4B} & 17.4 & 18.4 & 18.9 & 19.1 & 16.1 & 16.2 & 17.9 & 14.1 & 14.7 & 14.5 & 14.3 & 8.3 \\
\texttt{Qwen3-8B} & 21.4 & 24.6 & 26.3 & 24.0 & 18.8 & 19.4 & 22.3 & 15.6 & 18.7 & 14.2 & 11.6 & 0.2 \\
\texttt{Qwen3-14B} & 27.0 & 32.0 & 34.5 & 30.6 & 24.1 & 24.3 & 28.3 & 21.1 & 26.4 & 20.5 & 12.2 & 10.8 \\
\texttt{Qwen3-30B-A3B} & 21.6 & 23.6 & 24.5 & 23.1 & 20.2 & 20.3 & 22.2 & 16.8 & 18.5 & 17.6 & 15.7 & 12.4 \\
\midrule
SFT & 43.6 & 45.5 & 46.5 & 46.0 & 42.0 & 38.2 & 46.1 & 36.8 & 39.6 & 42.1 & 37.9 & 37.1 \\
GRPO & 24.8 & 26.9 & 28.0 & 27.4 & 22.3 & 22.5 & 25.8 & 19.8 & 22.1 & 19.9 & 18.2 & 0.4 \\
SFT $\rightarrow$ GRPO & 54.3 & 60.6 & 63.8 & 58.2 & 51.1 & 50.2 & 56.1 & 50.4 & 57.7 & 46.5 & 35.4 & 43.9 \\
\bottomrule
\end{tabular}}
\end{table}

\paragraph{\hydra{} re-planned under each family's matrix.}
The LLM prompts contain no utility values, the task-trained policies
retain their training under the default reward, and the programmatic policies
and clairvoyant follow fixed rules. \hydra{} uses the utility matrix when
planning. We therefore re-ran it with each family's matrix on the cases and
seeds of the three Table~\ref{tab:main} replicates; thyroid retains the default
matrix. We compare against new runs planned with the default matrix, paired
by case and seed. Both runs are scored under the family's matrix.

\begin{table}[h]
\centering
\small
\caption{SonoScore of \hydra{} under each family's own matrix, mean
of three replicates. Both columns are new runs paired by case and seed.
The composite is the mean over the four families.}
\label{tab:g1-replan}
\begin{tabular}{lccc}
\toprule
Family (matrix) & Planned with default & Planned with family's matrix & Change \\
\midrule
Thyroid (default) & 57.6 & 57.6 & 0.0 \\
Breast ($p^\star=0.02$) & 27.7 & 27.7 & $-0.0$ \\
Liver ($p^\star=0.10$) & 95.0 & 94.0 & $-1.0$ \\
Focused emergency ($u_{\textsc{fp}}=-10$) & 51.9 & 52.6 & $+0.7$ \\
\midrule
Composite & 58.1 & 58.0 & $-0.1$ \\
\bottomrule
\end{tabular}
\end{table}

Re-planning changes the actions in 80--100\% of episodes
(24\% in one liver replicate), with little change in the composite score.
Liver decreases by 1.0 point and focused emergency increases by 0.7 points
(Table~\ref{tab:g1-replan}).

\paragraph{Unnormalised returns, bound, regret and action cost.}
Table~\ref{tab:g1-returns} gives the return $R$, action cost and regret
$\bar V-R$ per episode under the default matrix, averaged over each row's
replicates. The return is verdict utility minus $\lambda\sum_a c(a)$, with
$\lambda=0.02$; each row's bound is computed on its evaluated cases.
Appendix~\ref{app:exact} compares the bound, executable clairvoyant and
attainable optimum on small instances.

\begin{table}[h]
\centering
\scriptsize
\setlength{\tabcolsep}{3pt}
\caption{Unnormalised results under the default matrix, per episode,
mean over the replicates each row has. Each
family shows the return $R$ with the action cost $\lambda\sum_a c(a)$ in
brackets, and the regret $\bar V-R$. The first row gives $\bar V$ on the full
case sets; each row uses its case-specific $\bar V=R+\text{regret}$.}
\label{tab:g1-returns}
\begin{tabular}{lcccccccc}
\toprule
& \multicolumn{2}{c}{Thyroid} & \multicolumn{2}{c}{Breast} & \multicolumn{2}{c}{Liver} & \multicolumn{2}{c}{Focused em.} \\
\cmidrule(lr){2-3}\cmidrule(lr){4-5}\cmidrule(lr){6-7}\cmidrule(lr){8-9}
Policy & $R$ (cost) & Regret & $R$ (cost) & Regret & $R$ (cost) & Regret & $R$ (cost) & Regret \\
\midrule
$\bar V$ (full case sets) & 39.6 & & 30.6 & & 22.2 & & 26.0 & \\
\midrule
Clairvoyant & 27.2 (3.5) & 12.4 & 23.2 (2.8) & 7.4 & 21.0 (2.7) & 1.2 & 16.4 (3.5) & 9.6 \\
\hydra-Teacher & 17.9 (3.8) & 21.7 & 13.5 (3.2) & 17.1 & 19.8 (3.0) & 2.4 & 9.3 (4.8) & 16.8 \\
\midrule
Fixed protocol & $-2.9$ (2.6) & 42.5 & 2.0 (2.0) & 28.6 & 9.3 (2.1) & 12.9 & $-10.3$ (2.4) & 36.3 \\
\;\;$+$ re-look $+$ abstain & 14.9 (3.8) & 24.7 & 14.9 (2.9) & 15.7 & 11.1 (2.4) & 11.1 & $-7.9$ (2.9) & 34.0 \\
\midrule
\texttt{gpt-4o-mini} & $-10.2$ (1.1) & 47.5 & $-5.6$ (1.0) & 36.5 & 4.7 (0.7) & 17.2 & $-3.9$ (2.2) & 29.1 \\
\texttt{gpt-5.4-mini} & $-4.6$ (1.8) & 41.7 & $-0.1$ (1.7) & 31.1 & 7.4 (1.2) & 14.5 & 4.6 (2.8) & 20.4 \\
\texttt{gpt-5.5} & 3.4 (3.3) & 36.2 & 12.1 (2.7) & 18.5 & 16.8 (2.6) & 5.3 & 5.9 (3.3) & 20.5 \\
\texttt{claude-sonnet-4-6} & $-2.1$ (3.1) & 39.4 & 3.6 (2.6) & 27.4 & 13.0 (2.5) & 9.0 & 10.0 (3.6) & 15.2 \\
\texttt{claude-sonnet-5} & $-1.5$ (3.1) & 38.8 & 2.8 (2.5) & 28.2 & 11.3 (2.2) & 10.6 & 6.7 (4.2) & 18.6 \\
\texttt{claude-opus-5} & 2.0 (3.3) & 35.3 & 6.0 (2.6) & 25.0 & 14.4 (2.7) & 7.5 & 12.2 (4.5) & 13.1 \\
\texttt{gemini-3.1-pro} & 5.0 (3.8) & 34.6 & 6.7 (2.9) & 23.9 & 16.1 (2.5) & 6.1 & 7.3 (3.6) & 18.7 \\
\texttt{gemini-3.8-flash} & $-2.1$ (2.6) & 39.4 & 9.0 (2.3) & 22.0 & 16.9 (2.1) & 5.0 & 8.9 (3.0) & 16.4 \\
\texttt{grok-4.6} & 7.3 (3.6) & 31.0 & 12.0 (2.7) & 20.0 & 12.8 (2.7) & 8.4 & 7.6 (4.2) & 18.0 \\
\texttt{glm-5.3} & 8.7 (3.5) & 29.6 & 8.7 (2.8) & 23.2 & 13.9 (2.7) & 7.3 & 10.3 (4.0) & 15.3 \\
\texttt{kimi-k3} & 2.8 (3.1) & 34.9 & $-0.7$ (2.3) & 31.3 & 13.4 (2.7) & 7.8 & 9.4 (3.6) & 16.3 \\
\texttt{doubao-seed-2.0-pro} & $-11.1$ (1.9) & 48.2 & $-1.4$ (1.5) & 30.7 & 9.4 (2.7) & 12.8 & 2.6 (4.2) & 24.0 \\
\texttt{deepseek-v4-pro} (thinking off) & $-4.3$ (1.5) & 43.9 & $-2.5$ (1.3) & 33.1 & 5.5 (1.1) & 16.7 & 2.0 (3.0) & 24.0 \\
\texttt{qwen3.6-plus} (thinking off) & $-4.4$ (2.2) & 43.5 & $-2.3$ (1.8) & 32.8 & 13.2 (2.2) & 8.8 & $-1.2$ (4.1) & 28.1 \\
\texttt{qwen3.7-plus} (thinking off) & $-6.2$ (2.2) & 45.3 & $-2.7$ (1.8) & 33.2 & 12.9 (2.2) & 9.1 & 1.7 (4.5) & 25.2 \\
\texttt{qwen3.8-max} (thinking off) & 6.8 (3.6) & 32.2 & 6.1 (2.7) & 24.4 & 13.2 (2.3) & 8.7 & 6.8 (4.5) & 18.5 \\
\midrule
\texttt{Qwen3-1.7B} & $-9.8$ (1.7) & 49.4 & $-7.6$ (3.1) & 38.2 & 2.1 (2.9) & 20.1 & $-9.1$ (2.9) & 35.2 \\
\texttt{Qwen3-4B} & $-9.7$ (1.6) & 49.3 & $-2.9$ (1.1) & 33.5 & 4.0 (0.8) & 18.2 & $-6.2$ (2.3) & 32.2 \\
\texttt{Qwen3-8B} & $-8.4$ (1.7) & 48.0 & $-1.8$ (1.4) & 32.4 & 5.7 (1.5) & 16.5 & $-4.3$ (3.8) & 30.3 \\
\texttt{Qwen3-14B} & $-5.5$ (2.5) & 45.2 & $-1.1$ (2.2) & 31.7 & 7.8 (2.4) & 14.4 & $-1.4$ (4.5) & 27.4 \\
\texttt{Qwen3-30B-A3B} & $-4.2$ (2.7) & 43.8 & $-2.2$ (1.9) & 32.8 & 4.5 (1.3) & 17.7 & $-5.1$ (4.1) & 31.2 \\
\midrule
SFT & 14.4 (3.8) & 25.2 & 15.1 (3.0) & 15.5 & 9.5 (2.9) & 12.7 & $-7.9$ (4.5) & 33.9 \\
GRPO & $-5.2$ (1.9) & 44.8 & 0.3 (1.6) & 30.3 & 6.1 (1.7) & 16.1 & $-4.1$ (3.7) & 30.1 \\
SFT $\rightarrow$ GRPO & 17.9 (3.8) & 21.7 & 14.5 (3.1) & 16.1 & 14.3 (2.9) & 7.9 & $-0.4$ (4.6) & 26.4 \\
\bottomrule
\end{tabular}
\end{table}

\subsection{Exact planning on small instances}
\label{app:exact}

We measure the gap between SonoScore's 100-point ceiling and the
achievable optimum, and compare \hydra{} with an exact planner on small instances.

\paragraph{Setup.}
We solved the examination POMDP exactly on $319$ small instances: $300$
random ones and $19$ built from the benchmark's window costs, closure rates and
priors. Each instance has at most $3$ findings, $4$ windows and $12$ looks.
We use the paper's observation model: no false-positive signs ($\alpha=0$), the default
utility matrix with its licensing rules (Table~\ref{tab:utility-defaults}),
$\lambda=0.02$, a usable plane with probability $0.9$ at an open window, and a
sign of a present finding with probability $0.5$ per usable look. We compute
the optimal value $V^\star$ by finite-horizon expectimax: a search over every
sequence of looks and outcomes, using the exact posterior on $(y,\omega)$.
Like every policy below, the optimal policy asserts \textsc{present} only on an
observed sign (the class of Lemma~1; Appendix~\ref{app:bound} explains why).
We evaluate every policy exactly, by enumerating hidden states and observation
outcomes, without sampling. Our re-implementation of \hydra{} on this model
matches the benchmark planner on $300$ real focused-emergency episodes:
$3{,}908$ of $3{,}908$ scans, $637$ of $637$ stops, and every belief, EVOI and
verdict. Our re-implementation of the ceiling $\bar V$ equals the benchmark's
on $200$ focused-emergency cases from the benchmark's generator.

\paragraph{Gap between the ceiling and the optimum.}
Table~\ref{tab:g2-ceiling} gives the SonoScore of the optimal policy,
$100\,(V^\star-V_{\rm abs})/(\bar V-V_{\rm abs})$, where $V_{\rm abs}$ is the
return of reporting every finding \textsc{indeterminate} without scanning.
Over the $300$ random instances its median is $79.6$ (range $54.3$--$94.6$).
Pooled, i.e.\ as a ratio of sums like a family's SonoScore
(\S\,\ref{sec:experiments}), it is $81.3$. The table also shows two strata of
the random instances. In the first ($n=38$), each finding has its own window,
and a protocol window that is open with probability at least $0.95$ covers it,
as in the thyroid, breast and liver families. In the second ($n=87$), findings
share windows, and some finding has no such protocol window, as in focused
emergency.

On average, abstention and $\bar V$ are $9.5$ return units apart. The
optimum falls $1.8$ units short of $\bar V$. Of these $1.8$ units, $1.5$ are the
value of knowing the hidden state: the looks needed to license a negative, and
the search for an open window. The other $0.3$ are retries and misses. The
executable clairvoyant, which knows the hidden state but still acts through the
noisy gateway, pays only these and scores a median of $97.8$ on these
instances.

We also solve a model with explicit normal statements, matching the
simulator's channel: a usable look at an absent finding returns the source
report's normal statement with probability $0.85$ when one is available.
With this channel, one usable look usually settles an absent finding. The
value of knowing the hidden state is then $0.2$ return units, and the optimal
policy's median SonoScore is $95.7$ (pooled $95.3$). The table reports both
observation models under the same normalisation.

\begin{table}[h]
\centering
\small
\caption{SonoScore of the optimal policy on the small instances, against
a ceiling of $100$ at $\bar V$: median [worst] over instances, and pooled over
the $300$ random instances. The executable clairvoyant knows $(y,\omega)$ but
still acts through the noisy gateway; its scores are the same under both
observation models.}
\label{tab:g2-ceiling}
\setlength{\tabcolsep}{4pt}
\begin{tabular}{lccccc}
\toprule
 & \makecell{random,\\all}
 & \makecell{one window per\\finding, protocol\\covers it}
 & \makecell{shared\\windows,\\closures}
 & \makecell{hand-\\built}
 & \makecell{random,\\all,\\pooled} \\
 & ($n=300$) & ($n=38$) & ($n=87$) & ($n=19$) & ($n=300$) \\
\midrule
Optimal, paper's model & 79.6 [54.3] & 77.1 [65.1] & 85.9 [69.5] & 75.4 [48.2] & 81.3 \\
Optimal, normal statements & 95.7 [74.1] & 96.8 [94.5] & 96.5 [89.0] & 95.1 [77.3] & 95.3 \\
Executable clairvoyant & 97.8 [88.4] & 97.9 [95.7] & 98.1 [91.7] & 97.3 [86.1] & 97.1 \\
\bottomrule
\end{tabular}
\end{table}

\paragraph{\hydra{}'s optimality gap.}
We score a policy $\pi$ by the share of the achievable gain
it recovers, $100\,(V^\pi-V_{\rm abs})/(V^\star-V_{\rm abs})$. Abstaining scores
$0$ and the optimal policy $100$. Table~\ref{tab:g2-gap} compares three
policies and an approximate planner. ``\hydra{} as implemented'' is the benchmark planner
(Appendix~\ref{app:hydra-pseudocode}), given the true priors and observation
probabilities, as in the \hydra-Teacher row of Table~\ref{tab:main}.
``\hydra's rule, exact belief'' applies the EVOI rule of \S\,\ref{sec:hydra},
with plans of up to $M=4$ looks, to the exact posterior, and reports by
Lemma~1. It therefore accounts for closure risk, plane failures and shared
windows. ``Re-look $+$ abstain'' is the programmatic policy of
Table~\ref{tab:main}.

Table~\ref{tab:g2-gap} compares the policies overall and
by window structure. It also decomposes the implemented planner's gap by
applying the corrections (A1), (A3) and (A2) in that order
(Appendix~\ref{app:hydra-pseudocode}); each correction builds on the previous
ones. The final row replaces the myopic $m$-look plan with full expectimax.

\paragraph{An approximate planner.}
We also ran POMCP~\citep{silver2010pomcp}, a Monte Carlo
tree-search planner for POMDPs, on the same instances. It searches over
sequences of looks and outcomes, chooses looks by UCB1 and values new branches
with random rollouts. It has the same looks and the same report rule as the
exact planner. Its root belief is the exact posterior, since each instance has
at most $128$ hidden states. The search is run afresh at every decision, with
exploration constant $10$. We evaluate it exactly over states and outcomes,
running the search once at each point the policy reaches. With $1{,}000$
simulations per decision, POMCP closes a median $98.4\%$ of the gap (pooled
$98.0\%$). With $3{,}000$, it closes $99.2\%$ (pooled $98.7\%$), the level of
\hydra's rule on the exact belief. A second seed, a larger exploration
constant ($30$) or a rollout that stops at once changes the median by at most
$0.2$ points. A small constant ($3$) explores too little ($94.9\%$).
A POMCP decision takes about
$5$\,ms on one CPU core with $1{,}000$ simulations; \hydra's EVOI is in closed
form.

\begin{table}[h]
\centering
\small
\caption{Share of the achievable gain closed,
$100\,(V^\pi-V_{\rm abs})/(V^\star-V_{\rm abs})$, in \%. Top: median [worst]
over instances, and pooled over the $300$ random instances. Bottom: the mean
gap $V^\star-V^{\textsc{hydra}}$, and the pooled share of it recovered by
each correction, applied one at a time in the order listed: (A1) no credit for
a \textsc{present} verdict without a sign; (A3) every scanned window can
license a verdict; (A2) the exact belief instead of one number per window;
finally full expectimax instead of the myopic $m$-look plan. Labels as in
Appendix~\ref{app:hydra-pseudocode}.}
\label{tab:g2-gap}
\setlength{\tabcolsep}{4pt}
\begin{tabular}{lccccc}
\toprule
 & \makecell{random,\\all}
 & \makecell{one window per\\finding, protocol\\covers it}
 & \makecell{shared\\windows,\\closures}
 & \makecell{hand-\\built}
 & \makecell{random,\\all,\\pooled} \\
 & ($n=300$) & ($n=38$) & ($n=87$) & ($n=19$) & ($n=300$) \\
\midrule
\multicolumn{6}{l}{\emph{Share of the achievable gain closed (\%)}} \\
\hydra{} as implemented & 79.1 [33.0] & 100.0 [45.5] & 60.7 [33.0] & 83.5 [42.9] & 70.8 \\
\hydra's rule, exact belief & 99.2 [90.1] & 100.0 [90.1] & 98.2 [92.4] & 99.0 [89.3] & 97.7 \\
POMCP, $1{,}000$ simulations & 98.4 [82.1] & 99.3 [87.6] & 97.7 [91.8] & 98.5 [94.6] & 98.0 \\
POMCP, $3{,}000$ simulations & 99.2 [89.7] & 99.9 [97.3] & 98.6 [93.3] & 98.9 [96.3] & 98.7 \\
Re-look $+$ abstain & 83.8 [16.6] & 95.4 [75.5] & 62.5 [16.6] & 74.6 [17.6] & 72.4 \\
\midrule
\multicolumn{6}{l}{\emph{\hydra's gap, pooled share recovered by each correction (\%)}} \\
Mean gap (return units) & 2.3 & 0.7 & 4.1 & 1.6 & \\
(A1) no unsupported \textsc{present} & 40.3 & 84.5 & 30.4 & 42.3 & \\
(A3) all scanned windows report & 14.2 & 0.0 & 20.2 & 30.4 & \\
(A2) exact belief & 37.7 & 0.0 & 42.7 & 19.9 & \\
Myopic $m$-look plan (the rule) & 7.8 & 15.5 & 6.7 & 7.4 & \\
\bottomrule
\end{tabular}
\end{table}

\paragraph{Corrections evaluated at full scale.}
We ran the benchmark planner with (A1) and (A3) corrected on
the replicate-1 cases of all four families, with three seeds. The correction raises
\hydra's four-family SonoScore by $2.5$. The change is not uniform: focused
emergency gains $8.3$, mostly through (A3), and liver loses $5.0$. Under both
versions, \hydra's four-family score lies between the clairvoyant and the best
non-privileged policy.

\paragraph{Instance specification.}
The exact-planning instances use scan and report actions, with window
closures independent of one another and of the findings. The full benchmark
has 5--12 findings per case across 6--11 windows; Table~\ref{tab:b6-families}
gives the counts, costs and budgets for each family.

\subsection{\hydra{} as implemented}
\label{app:hydra-pseudocode}

Algorithm~\ref{alg:g3-hydra} gives the belief update, plan
evaluation and report rule used by \hydra{} in the benchmark and to generate
the SFT$\to$GRPO demonstrations. Appendix~\ref{app:sandwich} gives the formal
$m$-look analysis; the implementation details are described below.

\begin{algorithm}[h]
\caption{\hydra{} as implemented in the benchmark.
(A1)--(A3) mark the three places where it approximates the rule of
\S\,\ref{sec:hydra}.}
\label{alg:g3-hydra}
\small
\renewcommand{\algorithmicrequire}{\textbf{Input:}}
\renewcommand{\algorithmiccomment}[1]{\hfill{\footnotesize$\triangleright$~#1}}
\begin{algorithmic}[1]
\REQUIRE windows $w$ with costs $c_w$; window map $A_{wi}$; priors $\pi_i$;
$p_{\rm plane}$, $p_{\rm find}$; $M=4$; $\lambda=0.02$; threshold
$p_{\textsc{abs}}=2.5/18.5$
\item[] \textbf{State and initialisation}
\STATE $b_w\leftarrow\max\{\pi_i : A_{wi}=1\}$ for every window $w$
\COMMENT{(A2) one belief per window, not per finding}
\STATE no window closed; looks $n_w\leftarrow0$ and usable planes
$k_w\leftarrow0$ at every window
\item[] \textbf{Report value} $R(p,\ell)$ at belief $p$, where $\ell$ says
whether a usable plane is on record: the largest of
\STATE $p\,u^{+}_{\textsc{ind}}+(1-p)\,u^{-}_{\textsc{ind}}$
\COMMENT{\textsc{indeterminate}}
\STATE $p\,u_{\textsc{tp}}+(1-p)\,u_{\textsc{fp}}$, only if $\ell$
\COMMENT{(A1) \textsc{present} without a sign}
\STATE $p\,u_{\textsc{fn}}+(1-p)\,u_{\textsc{tn}}$, only if $\ell$
\COMMENT{\textsc{absent}}
\item[] \textbf{Choose the next action} (after every look)
\STATE $\tilde q\leftarrow p_{\rm plane}\,p_{\rm find}$
\FORALL{windows $w$ that are not closed, with $b_w<1$, $k_w<M$ and $c_w$ within
the remaining budget}
\STATE $\mathrm{EVOI}(w)\leftarrow\max_{1\le m\le\max(1,\,M-k_w)}
\big[\,E_m-R(b_w,\,k_w>0)-\lambda\,m\,c_w\,\big]$
\STATE \quad with $E_m=b_w\big(1-(1-\tilde q)^m\big)\,u_{\textsc{tp}}
+P_m\,R(b_m,\text{true})$ \COMMENT{(A2) licence assumed}
\STATE \quad and $P_m=b_w(1-\tilde q)^m+1-b_w$,
$b_m=b_w(1-\tilde q)^m/P_m$ \COMMENT{(A2) closure ignored}
\ENDFOR
\IF{the largest $\mathrm{EVOI}(w)$ is positive}
\STATE scan that window (the first in profile order on ties)
\ELSE
\STATE stop and write the report
\ENDIF
\item[] \textbf{Update after a look at $w$} ($n_w\leftarrow n_w+1$, and
$k_w\leftarrow k_w+1$ if the plane is usable)
\IF{no usable plane, and the cue says the window is closed}
\STATE mark $w$ closed; for every finding $i$ with $A_{wi}=1$ and every other
open window $w'$ of $i$: $b_{w'}\leftarrow\max(b_{w'},b_w)$
\ELSIF{no usable plane, transient failure}
\STATE no change
\ELSIF{the plane shows a sign of any finding}
\STATE $b_w\leftarrow1$
\ELSIF{the plane shows a normal statement}
\STATE $b_w\leftarrow\min(b_w,0.02)$
\ELSE
\STATE $b_w\leftarrow b_w(1-p_{\rm find})\,/\,\big(b_w(1-p_{\rm find})+1-b_w\big)$
\COMMENT{usable plane, nothing seen}
\ENDIF
\item[] \textbf{Report}
\STATE keys $\leftarrow$ protocol windows $\cup$ windows under which a revealed
sign or normal statement is filed \COMMENT{(A3)}
\FORALL{$w$ in keys}
\IF{a sign or normal statement was revealed under $w$}
\STATE \textsc{present} for each finding with a sign, \textsc{absent} for each
finding with a normal statement
\ELSIF{$n_w=0$}
\STATE \textsc{indeterminate} for every finding $w$ reaches
\ELSE
\STATE \textsc{absent} for every finding $w$ reaches; \textsc{indeterminate}
instead if $b_w>p_{\textsc{abs}}$ or $k_w=0$
\ENDIF
\ENDFOR
\STATE per finding, keep the strongest verdict across keys
(\textsc{present} $>$ \textsc{absent} $>$ \textsc{indeterminate}); a finding
that no key mentions is \textsc{indeterminate}
\end{algorithmic}
\end{algorithm}

\paragraph{Plan evaluation.}
The algorithm evaluates a plan of up to $m$ looks at one
window, stopping at the first sign. Its expectation uses
$\tilde q=p_{\rm plane}p_{\rm find}$: a sign arrives with probability
$b_w[1-(1-\tilde q)^m]$; otherwise the posterior is $b_m$ and the plan receives
$R(b_m,\mathrm{true})$. It charges $\lambda m c_w$ for the full plan,
executes the first look, and replans. Appendix~\ref{app:sandwich} derives the
expectation and the cost bound.

\paragraph{Implementation details.}
The rule of \S\,\ref{sec:hydra} values a belief by
$U^\ast$, the expected utility of the best immediate report. By Lemma~1
(Appendix~\ref{app:sandwich}), that report asserts \textsc{present} only on an
observed sign. The three implementation choices marked (A1)--(A3) in
Algorithm~\ref{alg:g3-hydra} are evaluated in Appendix~\ref{app:exact}.

\textbf{(A1) Credit for a \textsc{present} verdict without
a sign.} Inside the EVOI, the report value $R$ includes a \textsc{present}
verdict once the window has given a usable plane. The report itself never
asserts \textsc{present} without a sign. Above a belief of about $0.09$, this
option is worth more than \textsc{absent} or \textsc{indeterminate}. When it
is the best option both before and after a plan, the plan has no information
value in the EVOI, only a cost. \hydra{} therefore stops after one empty look at a
high-prior window, and its report says \textsc{indeterminate}.

\textbf{(A2) One belief per window.} \hydra{} keeps one
number per window, not one per finding. It starts at the largest prior among
the findings the window can show. A window that shows several findings
therefore behaves like a single finding, and a sign of any of them settles the
whole window. A look at one window does not update the belief held for another
window of the same finding. When a window is found closed, its belief is passed
to the other windows of its findings by a maximum. The EVOI also ignores the
risk that the window is closed, and treats the report after the plan as
licensed.

\textbf{(A3) Which windows can license a verdict.} The
report uses only the protocol windows and the windows that revealed a sign or a
normal statement. An empty usable look at any other window is therefore never
used. Its findings stay \textsc{indeterminate}, even when the belief is below
$p_{\textsc{abs}}$ and the checker would license \textsc{absent}. The worked
example of Appendix~\ref{app:example} shows one such case.

Each candidate plan concerns one window. Appendix~\ref{app:exact}
compares this rule with planning across windows.

\subsection{False-positive signs and confirmation}
\label{app:alpha}

We test how false-positive signs affect the results and the value of
confirming a positive finding.

\paragraph{Utility thresholds for confirmation.}
The default observation model sets the false-positive rate $\alpha$
to zero, so one sign is decisive (Appendix~\ref{app:obs}). Under the default
matrix (Table~\ref{tab:utility-defaults}), \textsc{present} is the best verdict
once the posterior exceeds $0.09$. Take $\alpha=0.1$ and a reveal rate
$1-\beta=0.5$. One sign at prior $0.05$ gives a posterior of $0.21$. An empty
repeat look lowers it only to $0.13$, so a confirmatory look cannot change the
verdict. The low false-positive penalty (one unnecessary biopsy,
against $+10$ for a true positive) limits the value of confirmation even when
$\alpha>0$. A false-positive penalty of $u_{\textsc{fp}}=-10$,
as for a false free-fluid finding that leads to an unnecessary laparotomy,
raises the threshold to $0.42$. At prior $0.2$, one sign gives $0.56$, an empty
repeat look $0.41$, and a second sign $0.86$. Confirmation can now change the
verdict. Its value therefore depends on both $\alpha$ and
$u_{\textsc{fp}}$.

\paragraph{False-positive signs in the simulator.}
We added a false-positive rate $\alpha$ to the observation model. On
every usable look at a window, each finding that the window can show but the
case does not have produces a false sign with probability $\alpha$. The false
sign is a positive sentence about the same finding, taken from another case's
report. It is drawn again on every look, so an artifact does not persist,
whereas a real finding shows again with probability $1-\beta$. A repeat look
at the same window is therefore a confirmation action. A \textsc{present}
verdict on a false sign is scored as a false positive. The clairvoyant reads
the hidden state and does not see false signs.

\paragraph{An $\alpha$-aware \hydra{}.}
The fixed protocol, re-look~+~abstain and \hydra{} keep their
$\alpha=0$ behaviour: they report \textsc{present} on any sign and never look
again at a window that showed one. We therefore also built an $\alpha$-aware
variant of \hydra{} with three changes. First, a sign raises its belief by a
likelihood ratio instead of setting it to one. Second, it reports
\textsc{present} only when the belief exceeds the threshold of the utility
matrix ($0.09$ or $0.42$ above). Third, when it values a plan of repeat looks,
it accounts for how often a real finding and an artifact would each show a
sign again, so a confirmatory look has a value and a cost. At $\alpha=0$ it
behaves exactly like \hydra{}. Both variants plan with the utility matrix they
are scored under.

\paragraph{Setup.}
We crossed $\alpha\in\{0,0.05,0.15\}$ with
$u_{\textsc{fp}}\in\{-1,-10\}$, where $-1$ is the default. We also added a
``fallible detector'' setting under both prices: per-look lesion sensitivity
$0.9$ (default $0.5$) and false-positive rate $0.10$. This is an illustrative
detector setting.
Each setting is scored under its own utility matrix and has its own abstaining
floor; the clairvoyant bound does not depend on $\alpha$. We ran the
clairvoyant, \hydra{}, the $\alpha$-aware \hydra{}, re-look~+~abstain and the
fixed protocol on the full test sets of the four families ($412$, $395$, $168$
and $60$ cases), with five seeds. This is the five-seed diagnostic protocol of
Appendix~\ref{app:sensitivity}; each setting is compared with its
$\alpha=0$ control.

\begin{table}[h]
\centering
\scriptsize
\caption{False-positive signs: four-family mean SonoScore at
$\alpha=0$, and its change ($\Delta$) at $\alpha=0.05$, $\alpha=0.15$ and
under the fallible detector (Det.: per-look sensitivity $0.9$, $\alpha=0.10$).
Five seeds on the full test sets. $^\dagger$One SFT$\rightarrow$GRPO checkpoint
trained at $\alpha=0$, evaluated once on the $360$ cases of the first
replicate; its changes are against its own $\alpha=0$ run. Its $u_{\textsc{fp}}=-10$ values re-score
the same episodes, because the policy does not see the utility matrix.}
\label{tab:g4-delta}
\setlength{\tabcolsep}{3.5pt}
\begin{tabular}{lcccccccc}
\toprule
& \multicolumn{4}{c}{$u_{\textsc{fp}}=-1$ (default)} & \multicolumn{4}{c}{$u_{\textsc{fp}}=-10$} \\
\cmidrule(lr){2-5} \cmidrule(lr){6-9}
Policy & $\alpha=0$ & $\Delta$ $0.05$ & $\Delta$ $0.15$ & $\Delta$ Det. & $\alpha=0$ & $\Delta$ $0.05$ & $\Delta$ $0.15$ & $\Delta$ Det. \\
\midrule
Clairvoyant & 83.9 & $+0.1$ & $-0.4$ & $+2.8$ & 83.8 & $+0.1$ & $-0.4$ & $+2.8$ \\
\hydra{} & 65.0 & $-5.8$ & $-9.7$ & $+5.3$ & 66.4 & $-17.0$ & $-35.5$ & $-15.7$ \\
$\alpha$-aware \hydra{} & 65.0 & $-5.6$ & $-9.5$ & $+3.7$ & 66.4 & $-14.2$ & $-22.8$ & $-7.0$ \\
Re-look $+$ abstain & 44.6 & $-1.6$ & $-3.2$ & $+3.9$ & 44.5 & $-12.1$ & $-26.6$ & $-13.8$ \\
Fixed protocol & 16.4 & $-3.8$ & $-8.4$ & $+7.8$ & 16.3 & $-9.6$ & $-23.9$ & $-3.7$ \\
\midrule
SFT$\rightarrow$GRPO$^\dagger$ & 61.2 & $-2.7$ & $-9.8$ & $+2.6$ & 57.6 & $-12.4$ & $-36.7$ & $-16.2$ \\
\bottomrule
\end{tabular}
\end{table}

\begin{table}[h]
\centering
\scriptsize
\caption{The two \hydra{} variants under false-positive signs, same
grid as Table~\ref{tab:g4-delta} (means over the four families). Re-looks:
share of looks that showed a sign and were followed by another look at the
same window. False positives: false-positive verdicts per examination.}
\label{tab:g4-confirm}
\setlength{\tabcolsep}{4pt}
\begin{tabular}{llccc}
\toprule
$u_{\textsc{fp}}$ & Setting & Re-looks, $\alpha$-aware (\%) & False positives, \hydra{} $\rightarrow$ $\alpha$-aware & $\alpha$-aware $-$ \hydra{} \\
\midrule
$-1$ & $\alpha=0.05$ & 4.2 & 0.59 $\rightarrow$ 0.53 & $+0.2$ \\
$-1$ & $\alpha=0.15$ & 6.0 & 1.11 $\rightarrow$ 0.90 & $+0.1$ \\
$-1$ & Detector & 12.4 & 0.77 $\rightarrow$ 0.65 & $-1.6$ \\
\midrule
$-10$ & $\alpha=0.05$ & 15.2 & 0.49 $\rightarrow$ 0.33 & $+2.8$ \\
$-10$ & $\alpha=0.15$ & 27.7 & 1.05 $\rightarrow$ 0.43 & $+12.7$ \\
$-10$ & Detector & 34.4 & 0.73 $\rightarrow$ 0.37 & $+8.7$ \\
\bottomrule
\end{tabular}
\end{table}

\paragraph{Reference-policy rankings under false-positive signs.}
Within every family and under both prices, the order of the
clairvoyant, \hydra{}, re-look~+~abstain and the fixed protocol at
$\alpha=0.05$ and $0.15$ is the order at $\alpha=0$. On breast under the
default price, re-look~+~abstain is already above \hydra{} at $\alpha=0$, as
in Appendix~\ref{app:sensitivity}, and it stays there.

\paragraph{Confirmation under the default false-positive penalty.}
The $\alpha$-aware planner re-looks after only $4.2\%$ and $6.0\%$ of
sightings and scores within $0.2$ points of \hydra{}
(Table~\ref{tab:g4-confirm}). False signs still cost the policies that report
them. \hydra{} loses $5.8$ points from $\alpha=0$ to $0.05$ and $3.8$ more to
$0.15$. The clairvoyant ignores artifacts and is essentially flat
(Table~\ref{tab:g4-delta}).

\paragraph{Confirmation under a larger false-positive penalty.}
At $u_{\textsc{fp}}=-10$, the $\alpha$-aware planner re-looks after
$15.2\%$ and $27.7\%$ of sightings. At $\alpha=0.15$ it cuts false positives
from $1.05$ to $0.43$ per examination. It scores $2.8$ and $12.7$ points above
\hydra{} at $\alpha=0.05$ and $0.15$. Re-look~+~abstain and the fixed
protocol cannot confirm, and they lose $26.6$ and $23.9$ points between
$\alpha=0$ and $0.15$. Focused emergency, where this price is clinically most
defensible, is the extreme case. There, at $\alpha=0.15$, the $\alpha$-aware
planner re-looks after $69.2\%$ of sightings and scores $35.6$ points above
\hydra{}.

\paragraph{Cost of withholding positive verdicts.}
Holding a sighted finding at \textsc{indeterminate} costs $-3$ when the
finding is real. Breast priors are high, so the withheld verdicts are mostly
true positives. On breast at $u_{\textsc{fp}}=-10$, the $\alpha$-aware planner
scores $3.1$ and $7.3$ points below \hydra{} at $\alpha=0.05$ and $0.15$, and
$0.8$ and $1.1$ points below re-look~+~abstain. Confirmation pays where the
false-positive price is high and the prior leaves room for doubt: focused
emergency, liver and thyroid.

\paragraph{Fallible detector.}
Under the default price, every policy gains from the higher
sensitivity. One ordering changes: on breast under the default price,
\hydra{} moves from $3.4$ points below re-look~+~abstain to $6.1$ points above
it. False signs alone ($\alpha=0.05$ and $0.15$) change no ordering, so this
change comes with the higher sensitivity. The false-positive price acts as
above: at $u_{\textsc{fp}}=-10$ the $\alpha$-aware planner scores $8.7$ points
above \hydra{}.

\paragraph{Task-trained policy.}
We also ran the SFT$\rightarrow$GRPO policy, trained at $\alpha=0$
(training seed 1), once on the cases of the first replicate ($100$ per family,
$60$ for focused emergency) under each setting. Its cases and seeds differ
from those in the grid, so we compare changes relative to its own control.
Its response to false signs resembles \hydra{}'s. Under the default price it loses $2.7$
and $9.8$ points at $\alpha=0.05$ and $0.15$ (\hydra{} $5.8$ and $9.7$). At
$u_{\textsc{fp}}=-10$ it loses $12.4$ and $36.7$ (\hydra{} $17.0$ and $35.5$;
$\alpha$-aware $14.2$ and $22.8$). Under the fallible detector it gains $2.6$
under the default price and loses $16.2$ at $u_{\textsc{fp}}=-10$ (\hydra{}
$+5.3$ and $-15.7$).

Its re-looks after a sign rise from $3.9\%$ at $\alpha=0$ to
$15.3\%$, $19.8\%$ and $15.8\%$ at $\alpha=0.05$, $\alpha=0.15$ and under the
detector. These re-looks do not act as confirmation. About four in five false
signs still become a \textsc{present} verdict ($0.90$, $0.81$ and $0.81$ of
false-sign sightings). For \hydra{} the share is nearly one. For the
$\alpha$-aware planner at $u_{\textsc{fp}}=-10$ and $\alpha=0.15$ it is
$0.45$. The
policy also scans more windows than re-look~+~abstain ($14.4$ against $10.9$
scans per examination at $\alpha=0.15$). It therefore meets more false signs
($1.35$ against $1.02$ per examination) and, at $u_{\textsc{fp}}=-10$, loses
more ($36.7$ against $26.6$ points).

\paragraph{General-purpose LLM policies.}
We ran five LLM policies (\texttt{gpt-5.5}, \texttt{gemini-3.8-flash},
\texttt{claude-opus-5}, \texttt{qwen3.8-max} and \texttt{gpt-5.4-mini}) with
the harness of Table~\ref{tab:main}. Their prompt does not mention false
signs, re-looks or the utility matrix. We used the fallible detector above
and a weaker one (sensitivity $0.8$, $\alpha=0.20$), with the reference
policies evaluated on the same cases. Every episode was played under the default matrix, and the
$u_{\textsc{fp}}=-10$ values re-score the same episodes. This differs from
the grid above, where the planners use the matrix they are scored under. The
comparison uses each policy's matched completed cases across all three settings. Table~\ref{tab:g4-llm} gives the
results.

\begin{table}[h]
\centering
\scriptsize
\caption{Fallible detectors with general-purpose LLM policies:
four-family mean SonoScore under the paper's observation model (Paper), and
its change ($\Delta$) under two detectors (Det.~0.9: sensitivity $0.9$,
$\alpha=0.10$; Det.~0.8: sensitivity $0.8$, $\alpha=0.20$). Ten cases per
family and one seed, using matched completed cases; the reference policies
run on the same case set. Every
episode is played under the default matrix; the $u_{\textsc{fp}}=-10$
columns re-score it. False sign
$\rightarrow$ \textsc{present}: share of the questions on which the policy saw
a false sign that end as \textsc{present}, pooled over the four families, for
Det.~0.9 / Det.~0.8.}
\label{tab:g4-llm}
\setlength{\tabcolsep}{3.5pt}
\begin{tabular}{lccccccc}
\toprule
& \multicolumn{3}{c}{$u_{\textsc{fp}}=-1$ (default)} & \multicolumn{3}{c}{$u_{\textsc{fp}}=-10$} & False sign \\
\cmidrule(lr){2-4} \cmidrule(lr){5-7}
Policy & Paper & $\Delta$ Det.~0.9 & $\Delta$ Det.~0.8 & Paper & $\Delta$ Det.~0.9 & $\Delta$ Det.~0.8 & $\rightarrow$ \textsc{present} (\%) \\
\midrule
\texttt{gpt-5.5} & 54.8 & $-0.2$ & $-4.2$ & 39.9 & $-13.1$ & $-24.0$ & 78 / 79 \\
\texttt{gemini-3.8-flash} & 48.2 & $+3.6$ & $+0.6$ & 42.7 & $-13.8$ & $-16.0$ & 72 / 74 \\
\texttt{claude-opus-5} & 39.2 & $+8.6$ & $+0.9$ & 29.5 & $-6.0$ & $-18.1$ & 87 / 73 \\
\texttt{qwen3.8-max} & 36.3 & $+14.4$ & $+2.5$ & 18.6 & $+5.7$ & $-16.5$ & 68 / 79 \\
\texttt{gpt-5.4-mini} & 25.2 & $+2.0$ & $-5.9$ & 17.4 & $-19.0$ & $-19.3$ & 86 / 81 \\
\midrule
Clairvoyant & 81.9 & $+2.1$ & $+2.2$ & 81.9 & $+2.1$ & $+2.2$ & 0 / 0 \\
\hydra{} & 62.4 & $+0.1$ & $-7.5$ & 62.4 & $-30.1$ & $-44.0$ & 100 / 100 \\
$\alpha$-aware \hydra{} & 62.4 & $+3.9$ & $-4.9$ & 62.4 & $-17.8$ & $-29.5$ & 92 / 83 \\
Re-look $+$ abstain & 40.2 & $+1.6$ & $+0.9$ & 40.2 & $-26.7$ & $-31.0$ & 100 / 100 \\
Fixed protocol & 36.6 & $+10.3$ & $+8.1$ & 36.6 & $-10.5$ & $-14.6$ & 100 / 100 \\
\bottomrule
\end{tabular}
\end{table}

Under the default price, the detectors change the LLM scores by
$-5.9$ to $+14.4$ points. Higher sensitivity helps, and false signs hurt.
To separate the two, we also ran sensitivity $0.9$ and $0.8$ without false
signs. At $0.9$, the higher sensitivity alone adds $8.6$ to $12.1$ points to
every LLM policy, and $7.0$ to $17.3$ points to \hydra{}, re-look~+~abstain
and the fixed protocol. Adding the false signs then takes $3.1$ to $12.8$
points back from all of them except \texttt{qwen3.8-max} ($+2.2$). At $0.8$,
the two effects vary more across LLM policies ($-1.0$ to $+10.9$ and $-11.9$
to $+3.4$ points). At $u_{\textsc{fp}}=-10$, every
LLM policy loses $16.0$ to $24.0$ points under the weaker detector. Within
each price, the five LLM policies keep their order under both detectors, with
one exception: \texttt{claude-opus-5} and \texttt{qwen3.8-max} swap under
Det.~0.9, by $2.8$ and $0.9$ points.

The LLM policies show little confirmation behavior: on $68\%$ to
$87\%$ of the questions where they saw a false sign, they report
\textsc{present}. They look at the
window again after at most $30\%$ of false signs. Like the task-trained
policy, they generally treat one sign as decisive. The false-positive
observation model lets \sonos{} measure this behavior directly.

\paragraph{LLM policies under false-positive signs.}
We also ran the five LLM policies at $\alpha=0.05$ and $0.15$ with the
paper's reveal rate ($0.5$), on the same cases and seed. The
reference policies were run again on these cases, each planning with the
matrix it is scored under, so their $u_{\textsc{fp}}=-10$ values differ from
Table~\ref{tab:g4-llm}. The LLM episodes are played under the default matrix
and re-scored at $u_{\textsc{fp}}=-10$. Each policy is scored on the cases it
completed at all three values of $\alpha$. Table~\ref{tab:g4-llm-alpha} gives the results.

\begin{table}[h]
\centering
\scriptsize
\caption{False-positive signs with general-purpose LLM policies,
reveal rate $0.5$: four-family mean SonoScore at $\alpha=0$, and its change
($\Delta$) at $\alpha=0.05$ and $0.15$. Ten attempted cases per family and one seed;
each policy is scored on the cases it completed at all three $\alpha$. The
reference policies plan with each matrix; the LLM episodes are played once
and re-scored at $u_{\textsc{fp}}=-10$. False sign $\rightarrow$
\textsc{present} and re-looked: share of the questions on which the policy saw
a false sign, pooled over the four families and both $\alpha$; for the
$\alpha$-aware \hydra{}, at $u_{\textsc{fp}}=-1$ / $-10$.}
\label{tab:g4-llm-alpha}
\setlength{\tabcolsep}{3.2pt}
\begin{tabular}{lcccccccc}
\toprule
& \multicolumn{3}{c}{$u_{\textsc{fp}}=-1$ (default)} & \multicolumn{3}{c}{$u_{\textsc{fp}}=-10$} & False sign & \\
\cmidrule(lr){2-4} \cmidrule(lr){5-7}
Policy & $\alpha=0$ & $\Delta$ $0.05$ & $\Delta$ $0.15$ & $\alpha=0$ & $\Delta$ $0.05$ & $\Delta$ $0.15$ & $\rightarrow$ \textsc{present} (\%) & Re-looked (\%) \\
\midrule
\texttt{gpt-5.5} & 54.9 & $-5.4$ & $+2.1$ & 39.3 & $-17.2$ & $-8.8$ & 76 & 19 \\
\texttt{gemini-3.8-flash} & 48.2 & $-7.1$ & $-1.8$ & 42.7 & $-26.8$ & $-19.7$ & 74 & 12 \\
\texttt{claude-opus-5} & 39.2 & $-0.5$ & $+1.9$ & 29.5 & $-19.6$ & $-14.1$ & 71 & 23 \\
\texttt{qwen3.8-max} & 36.3 & $+0.1$ & $+1.2$ & 18.6 & $-12.3$ & $-18.4$ & 87 & 31 \\
\texttt{gpt-5.4-mini} & 15.5 & $+5.9$ & $+2.0$ & 9.7 & $-7.1$ & $-8.3$ & 95 & 5 \\
\midrule
Clairvoyant & 81.9 & $+2.1$ & $+2.3$ & 81.9 & $+2.1$ & $+2.3$ & 0 & 19 \\
\hydra{} & 62.4 & $-9.9$ & $-14.9$ & 69.2 & $-35.4$ & $-47.4$ & 100 & 0 \\
$\alpha$-aware \hydra{} & 62.4 & $-7.3$ & $-11.2$ & 69.2 & $-36.5$ & $-29.1$ & 85 / 56 & 15 / 41 \\
Re-look $+$ abstain & 40.2 & $-1.9$ & $-1.5$ & 40.2 & $-22.6$ & $-33.4$ & 100 & 0 \\
Fixed protocol & 36.6 & $-2.1$ & $+1.6$ & 36.6 & $-13.2$ & $-21.0$ & 100 & 0 \\
\bottomrule
\end{tabular}
\end{table}

In this experiment, the false-positive penalty has a larger effect
on scores than the false-positive rate. For the
eight policies that do not plan for false signs (\hydra{}, re-look~+~abstain,
the fixed protocol and the five LLM policies), false signs cost $2.6$ and
$1.2$ points on average at $\alpha=0.05$ and $0.15$ under the default price,
and $19.3$ and $21.4$ points at $u_{\textsc{fp}}=-10$. The LLM policies report
$71\%$ to $95\%$ of false signs as \textsc{present} and look again after $5\%$
to $31\%$ of them. The $\alpha$-aware planner gains $2.6$ and $3.7$ points
over \hydra{} under the default price, and $-1.1$ and $+18.3$ at
$u_{\textsc{fp}}=-10$. At $\alpha=0.05$ and $u_{\textsc{fp}}=-10$, the
findings it misses while waiting for confirmation ($0.20$ against $0.10$ per
examination) outweigh the false positives it avoids ($0.68$ against $0.85$).

On these cases, \hydra{} loses the most from false signs: it
encounters more of them and reports each one as \textsc{present}.
At $\alpha=0.15$, \texttt{gpt-5.5}
scores above it under both prices ($57.0$ against $47.5$, and $30.4$ against
$21.8$), and \texttt{gemini-3.8-flash} does so at $u_{\textsc{fp}}=-10$
($23.0$ against $21.8$). The $\alpha$-aware planner stays above every LLM
policy except \texttt{gpt-5.5} at $\alpha=0.15$ under the default price
($51.3$ against $57.0$). Among the five LLM policies, the order is the same
at all three values of $\alpha$ under the default matrix. At
$u_{\textsc{fp}}=-10$, \texttt{claude-opus-5} stays third,
\texttt{gpt-5.5} moves above \texttt{gemini-3.8-flash} once false signs are
added, and at $\alpha=0.15$ \texttt{gpt-5.4-mini} moves above
\texttt{qwen3.8-max}, both close to zero.

\subsection{Alternative obstacle mechanisms}
\label{app:obstacles}

We test whether the conclusions depend on the mechanism used to
generate acoustic obstacles.

Table~\ref{tab:shift} changed two parameters of the obstacle model:
the reveal rate and the chance that an open window gives a usable plane. Both
shifts keep the model's structure. A closed window stays closed for the whole
examination, closures are independent across windows, and each finding has a
fixed set of windows that can show it. Here we change the structure itself.

\paragraph{Mechanisms.}
We tested three mechanisms, eight shifts in all. Every shift is added
on top of the case's own closed windows; it never re-opens one.

\emph{Correlated closure.} An extra obstacle closes $15\%$ or $30\%$ of
the windows that the case leaves open. In the independent version, each window
closes on its own. In the correlated version, a patient-level ``difficult''
factor closes windows together. At $15\%$, a quarter of patients lose each
window with probability $0.6$ and the others lose none. At $30\%$, $30\%$ of
patients lose each window with probability $0.8$ and the others with
probability $0.086$. Both versions have the same overall closure rate, so the
comparison separates correlation from difficulty.

\emph{Transient obstacles.} Each look at an open window is blocked
with probability $0.15$ or $0.30$, drawn again on every look. A blocked look
returns the same closed-window cue as a persistent obstacle, as moving bowel
gas would. The case's own closed windows stay closed.

\emph{Changed window--finding map.} This applies only to focused
emergency, the only family in which a finding can be seen from several
windows. In one shift, each such finding loses one of its adequate windows. In
the other, each finding gains one adequate window.

\paragraph{Protocol.}
Every policy is unchanged. It keeps its original model of the
environment, and \hydra{} and re-look~+~abstain still treat the closed-window
cue as permanent. The clairvoyant knows the shifted state. The clairvoyant
bound and the abstaining floor are recomputed under each shift, on the same
cases. On a given case and seed, every policy meets the same shifted state. We
ran the clairvoyant, \hydra{}, re-look~+~abstain and the fixed protocol on the
cases of Table~\ref{tab:shift} ($100$, $100$, $100$ and $60$ per family), with
five seeds. Each shift is compared with the matched control.

\begin{table}[h]
\centering
\scriptsize
\caption{Alternative obstacle mechanisms (five seeds; $100$, $100$,
$100$ and $60$ cases per family). Left: \hydra{}'s lead over re-look~+~abstain,
in SonoScore points. Right: four-family mean SonoScore of \hydra{} and of its
``$-$\,adequacy'' variant, which ignores the closed-window cue, for the
selected mechanisms.
The window--finding shifts apply only to focused emergency, so the other three
families equal the control.}
\label{tab:g5-gap}
\setlength{\tabcolsep}{4pt}
\begin{tabular}{lcccccc}
\toprule
& \multicolumn{4}{c}{\hydra{} $-$ (re-look $+$ abstain)} & \multicolumn{2}{c}{Four-family mean} \\
\cmidrule(lr){2-5} \cmidrule(lr){6-7}
Setting & Thyroid & Breast & Liver & Focused em. & \hydra{} & $-$\,adequacy \\
\midrule
Control & 4.6 & $-3.1$ & 31.1 & 51.5 & 65.2 & 56.2 \\
\midrule
Closure $15\%$, independent & 1.6 & $-4.4$ & 31.7 & 51.2 & 63.4 & 41.4 \\
Closure $15\%$, correlated & 2.6 & $-2.8$ & 30.6 & 50.0 & 63.9 & --- \\
Closure $30\%$, independent & 2.3 & $-6.0$ & 32.5 & 52.8 & 62.3 & 32.4 \\
Closure $30\%$, correlated & 1.0 & $-3.3$ & 31.5 & 51.8 & 62.7 & --- \\
\midrule
Transient $15\%$ & 4.9 & $-3.5$ & 25.2 & 44.7 & 52.0 & 54.4 \\
Transient $30\%$ & 3.6 & $-2.0$ & 18.5 & 38.5 & 39.5 & 50.6 \\
\midrule
One window dropped & 4.6 & $-3.1$ & 31.1 & 49.4 & 64.0 & --- \\
One window added & 4.6 & $-3.1$ & 31.1 & 36.6 & 65.2 & --- \\
\bottomrule
\end{tabular}
\end{table}

\paragraph{Policy rankings.}
Under every shift and in each of the five seeds, the four-family order
is clairvoyant $>$ \hydra{} $>$ re-look~+~abstain $>$ fixed protocol. Per family
there are two exceptions. On breast, re-look~+~abstain is above \hydra{} in
every setting, including the control; Table~\ref{tab:main} already shows this.
With an added window, the fixed protocol overtakes re-look~+~abstain on focused
emergency, by $4.5$ points. A routine look now shows an explicit negative for a
finding the protocol never targeted, and that negative is licensed. On the
four-family mean, re-look~+~abstain stays ahead.

\paragraph{Differences between acquisition regimes.}
\hydra{}'s lead over re-look~+~abstain stays between $-6.0$ and $+4.9$
points on thyroid and breast, against at least $18.5$ on liver and $36.6$ on
focused emergency (Table~\ref{tab:g5-gap}). Re-looking and abstaining alone
recovers at least $89\%$ of \hydra{}'s gain over the fixed protocol on thyroid
and breast, against at most $73\%$ on liver and $36\%$ on focused emergency.

\paragraph{Independent and correlated closures.}
Under independent or correlated closure, every lead moves by at most
$3.6$ points from the control. A higher closure rate mainly hurts the fixed
protocol, which reports negatives from closed windows. Under independent
closure, its unsupported negatives rise from $1.45$ per examination in the
control to $2.23$ at $15\%$ and $2.96$ at $30\%$. \hydra{} and re-look~+~abstain keep unsupported negatives at zero.

\paragraph{Transient obstacles shrink \hydra{}'s lead.}
Transient obstacles reduce \hydra{}'s lead on liver and
focused emergency by $5.9$ to $12.9$ points: on liver
from $31.1$ to $18.5$, and on focused emergency from $51.5$ to $38.5$, at a
$30\%$ per-look rate. Both \hydra{} and re-look~+~abstain treat the
closed-window cue as permanent, and re-look at most $0.02$ times per
examination after it. The clairvoyant re-looks $2.0$ and $3.7$ times per
examination and re-opens $1.4$ and $2.2$ windows.

To check this cause, we ran the ``$-$\,adequacy'' variant of \hydra{}.
It ignores the closed-window cue: it keeps such a window in its plans instead
of retiring it and moving the search to other windows. Under
transient obstacles it scores above \hydra{}: $54.4$ against $52.0$ at $15\%$,
and $50.6$ against $39.5$ at $30\%$, with gains on thyroid, breast and liver.
When closures persist at the same rates, it loses $22.0$ and $29.9$ points. On
focused emergency it loses in every setting. The value of the cue therefore
depends on whether obstacles persist.

\paragraph{Changed window--finding map.}
Dropping a window changes every focused-emergency score by at most
$4.6$ points without changing the conclusions above. Adding a window raises every
policy's coverage, because routine looks now license more findings. It
shrinks \hydra{}'s lead on focused emergency from $51.5$ to $36.6$, still the
largest of any family, and causes the inversion described above.

\paragraph{Observation-noise seeding.}
Drawing observation noise per case instead of per seed gives the
same conclusions across the grid.

\subsection{Work-up after a positive finding}
\label{app:postpositive}

We use the trajectories and QC scores to examine
measurement, inspection and image capture after a positive finding, and their
relation to expert assessment.

With $\alpha=0$, one sign settles a finding
(Appendix~\ref{app:obs}). The work-up actions \textsc{measure}, \textsc{detail}
and \textsc{capture} contribute to the documentation score QC
(Appendix~\ref{app:ultrasound-qc}). We analyse these actions in the stored
trajectories from Table~\ref{tab:main}.

\paragraph{Definitions.}
A positive window is a window on which a scan showed a
positive sign. After that scan, we record whether the agent measured or
inspected the finding (\textsc{detail}) when the environment offered it, and
whether it stored a usable image. A window is complete when every offered
work-up was done and at least one image was stored. An examination is complete
when all its positive windows are complete. Measurements made before the first
positive scan are not counted; they occur on at most $6.2\%$ of positive
windows of any row.

The analysis covers the policies listed in
Table~\ref{tab:g6-workup}, pooled over each policy's available replicates.

\begin{table}[h]
\centering
\scriptsize
\caption{Work-up after a positive finding, from the stored
Table~\ref{tab:main} trajectories (\%). Measure, Inspect: share of positive
windows, where the work-up was offered, on which it was done. Focal lesion:
share of focal-lesion windows with at least one and at least two stored
images. Budget: share of positive windows on which a work-up action was refused
because the probe-time budget had run out. Complete examinations: share of
examinations with a positive window in which every positive window is
complete. QC: mean QC score over examinations with a positive window.
SonoScore: as printed in Table~\ref{tab:main}.}
\label{tab:g6-workup}
\setlength{\tabcolsep}{2.5pt}
\resizebox{0.99\textwidth}{!}{%
\begin{tabular}{lcccccccccccc}
\toprule
& & & \multicolumn{2}{c}{Focal lesion} & & \multicolumn{5}{c}{Complete examinations} & & \\
\cmidrule(lr){4-5} \cmidrule(lr){7-11}
Policy & Measure & Inspect & $\ge 1$ image & $\ge 2$ images & Budget & Thyroid & Breast & Liver & Focused em. & All & QC & SonoScore \\
\midrule
\hydra-Teacher & 57.0 & 84.4 & 15.2 & 5.7 & 40.3 & 4.1 & 16.4 & 15.9 & 12.5 & 12.3 & 63.2 & 66.8 \\
Fixed protocol & 58.0 & 83.2 & 99.5 & 89.5 & 0.0 & 82.7 & 68.0 & 62.3 & 100.0 & 71.2 & 63.5 & 25.8 \\
\;\;$+$ re-look $+$ abstain & 54.0 & 77.2 & 61.9 & 51.0 & 6.5 & 25.7 & 43.3 & 61.7 & 100.0 & 46.8 & 59.8 & 46.5 \\
\midrule
\texttt{gpt-4o-mini} & 100.0 & 100.0 & 90.8 & 7.9 & 0.0 & 88.1 & 86.7 & 96.7 & 81.2 & 91.3 & 71.4 & 23.7 \\
\texttt{gpt-5.4-mini} & 83.5 & 98.0 & 52.5 & 10.7 & 0.0 & 41.7 & 42.5 & 62.0 & 78.6 & 51.6 & 71.4 & 36.4 \\
\texttt{gpt-5.5} & 91.7 & 90.2 & 57.4 & 17.0 & 3.5 & 15.5 & 35.7 & 80.6 & 63.4 & 47.4 & 73.7 & 55.1 \\
\texttt{claude-sonnet-4-6} & 89.5 & 95.9 & 91.7 & 27.8 & 1.0 & 55.3 & 59.1 & 90.6 & 80.0 & 70.5 & 77.3 & 46.2 \\
\texttt{claude-sonnet-5} & 90.9 & 91.5 & 90.5 & 46.8 & 0.0 & 68.9 & 64.4 & 91.6 & 87.5 & 76.7 & 78.8 & 44.1 \\
\texttt{claude-opus-5} & 88.6 & 95.1 & 78.5 & 26.7 & 2.6 & 54.1 & 59.8 & 69.9 & 60.0 & 61.6 & 77.4 & 52.7 \\
\texttt{gemini-3.1-pro} & 90.9 & 88.8 & 76.8 & 38.9 & 1.6 & 54.7 & 74.2 & 86.1 & 66.3 & 71.8 & 77.2 & 51.8 \\
\texttt{gemini-3.8-flash} & 92.3 & 94.5 & 67.5 & 17.2 & 0.4 & 35.3 & 24.1 & 84.4 & 57.7 & 50.9 & 75.7 & 52.0 \\
\texttt{grok-4.6} & 92.9 & 91.8 & 86.9 & 33.6 & 4.4 & 53.5 & 66.0 & 95.7 & 94.7 & 74.8 & 78.9 & 52.3 \\
\texttt{glm-5.3} & 96.1 & 93.7 & 90.2 & 32.0 & 5.0 & 58.1 & 52.1 & 83.0 & 81.0 & 66.7 & 79.4 & 54.0 \\
\texttt{deepseek-v4-pro} & 98.1 & 98.7 & 88.1 & 4.9 & 0.2 & 75.6 & 90.4 & 95.8 & 76.8 & 87.4 & 73.9 & 32.6 \\
\texttt{qwen3.6-plus} & 98.4 & 93.8 & 95.5 & 37.0 & 0.4 & 89.4 & 85.1 & 93.8 & 97.6 & 90.6 & 80.0 & 33.6 \\
\texttt{qwen3.7-plus} & 98.4 & 93.7 & 92.0 & 34.1 & 0.6 & 84.8 & 81.5 & 92.8 & 94.7 & 88.1 & 79.3 & 33.7 \\
\texttt{qwen3.8-max} & 94.3 & 92.4 & 97.2 & 53.8 & 3.0 & 88.1 & 86.0 & 97.9 & 96.3 & 89.8 & 80.7 & 51.6 \\
\texttt{Qwen3-8B} (zero-shot) & 96.7 & 62.7 & 44.8 & 12.3 & 1.9 & 39.2 & 26.8 & 58.1 & 48.5 & 43.9 & 64.0 & 25.2 \\
\midrule
SFT & 48.7 & 68.8 & 58.4 & 43.5 & 9.5 & 22.8 & 30.2 & 22.4 & 54.5 & 26.3 & 56.1 & 45.5 \\
GRPO & 94.9 & 66.1 & 36.6 & 9.5 & 1.1 & 33.2 & 25.4 & 52.7 & 44.6 & 39.4 & 63.4 & 29.2 \\
SFT $\rightarrow$ GRPO & 48.5 & 67.6 & 51.1 & 38.3 & 8.8 & 16.7 & 27.0 & 14.9 & 39.1 & 20.3 & 54.7 & 56.0 \\
\bottomrule
\end{tabular}}
\end{table}

\paragraph{Work-up and documentation.}
Table~\ref{tab:g6-workup} separates measurement, inspection
and image capture, and records actions refused at the probe-time limit.
Across policies, examination completeness correlates with QC at Spearman
$\rho=+0.75$ and with SonoScore at $\rho=-0.40$; QC and SonoScore have rank
correlation $\rho=+0.05$. The two scores describe different aspects of an
examination.

\paragraph{Reserving probe time for image capture.}
The capture-reserve variant of \hydra{} sets aside enough
probe time for the images the record already needs: one for each scanned
protocol window and each colour-Doppler scan, and three for each lesion found.
It plans further scans with the remaining time.
Table~\ref{tab:g6-reserve} compares it with the unmodified planner in the same
five-seed run. Focal-lesion completeness rises from $13.1\%$ to $98.2\%$,
complete examinations from $13.1\%$ to $69.2\%$, and QC from $61.5$ to $80.8$.
SonoScore falls by $5.4$ points, from $65.5$ to $60.1$, because less probe time
is left for informative scans.

\begin{table}[h]
\centering
\small
\caption{\hydra{} with and without a probe-time reserve for
image captures (five seeds, same cases). SonoScore and coverage (Cov) are
four-family means. Focal lesion complete: share of focal-lesion windows that
are complete. Budget, Complete examinations and QC are defined as in
Table~\ref{tab:g6-workup} (\%).}
\label{tab:g6-reserve}
\setlength{\tabcolsep}{4pt}
\begin{tabular}{lcccccc}
\toprule
Variant & SonoScore & Cov & Budget & \makecell{Focal lesion\\complete} & \makecell{Complete\\examinations} & QC \\
\midrule
\hydra{} (unmodified) & 65.5 & 89.9 & 38.4 & 13.1 & 13.1 & 61.5 \\
$+$ probe-time reserve for captures & 60.1 & 85.5 & 8.2 & 98.2 & 69.2 & 80.8 \\
\bottomrule
\end{tabular}
\end{table}

\paragraph{Comparison with expert ratings.}
We used the 40 episodes rated by both raters of
Appendix~\ref{app:clinician}. For the first rater, QC correlates with the acquisition rating at Spearman $\rho=+0.44$
($95\%$ CI $[0.15, 0.66]$), close to coverage ($+0.42$). For the second rater,
QC correlates with the acquisition rating at $\rho=+0.27$ (CI $[-0.03, 0.54]$),
below coverage ($+0.46$). With the overall rating, QC correlates at
$\rho=+0.48$ and $+0.53$ for the two raters, above coverage ($+0.36$ and
$+0.25$). On the 30 episodes
with a positive window, the per-examination share of complete positive windows
correlates with the acquisition rating at $\rho=+0.07$ (CI
$[-0.28, 0.42]$) for the first rater and $\rho=-0.20$ (CI $[-0.52, 0.15]$)
for the second. Averaged over the two raters, QC correlates with the
acquisition and overall ratings at $\rho=+0.36$ and $+0.50$, coverage at
$+0.44$ and $+0.31$, and the share of complete positive windows at $-0.06$
and $0.00$.

\subsection{Attributor comparison}
\label{app:attributor-reliability}

We compare report attributors on synthetic reports with known answers
and check how policy rankings change with the attributor.

Only the report-level metrics of Table~\ref{tab:report} use the
attributor: unsupported negatives (U.N.), contradictions (Contr.) and
undeclared claims (U.C.). The attributor assigns each report clause a window
and a polarity; every step after that is deterministic. SonoScore, regret,
premature termination and the structured-verdict rates use no attributor.

We compared four attributors: \texttt{gpt-4o-mini}, used as the
baseline, \texttt{gpt-6-luna},
\texttt{gemini-3.8-flash} and \texttt{claude-sonnet-4-6}.

\paragraph{Synthetic reports with known answers.}
We applied the calibration protocol of Appendix~\ref{app:artifacts} to
replicate~1. Four programmatic and privileged
policies (fixed protocol, re-look\,+\,abstain, \hydra{}-Teacher, clairvoyant)
write their reports only from fragments revealed to them. For precision, every
claim that the pipeline flags as unsupported is therefore a false flag. For
recall, we remove one scanned window from the trajectory but keep its fragments
in the report; every clause from that window should then be flagged.
\texttt{gpt-4o-mini} is evaluated on reports with cached attributions.

\begin{table}[h]
\centering
\caption{Attributors on synthetic reports with known answers
(protocol of Appendix~\ref{app:artifacts}; replicate~1, 20 cases per family).
Precision: share of claims not wrongly flagged in reports built only from
revealed fragments. Recall: share of clauses from a removed window that are
flagged. \texttt{gpt-4o-mini} uses reports with cached attributions. All values in \%.}
\label{tab:g7-construction}
\scriptsize
\setlength{\tabcolsep}{4pt}
\begin{tabular}{lcccccc}
\toprule
 & & & \multicolumn{4}{c}{Precision / recall by family} \\
\cmidrule(lr){4-7}
Attributor & Precision & Recall & Thyroid & Breast & Liver & Focused em. \\
\midrule
\texttt{gpt-4o-mini} (baseline) & 98.3 & 73.0 & 94.4 / 65.6 & 98.9 / 48.6 & 99.7 / 79.4 & 99.4 / 95.7 \\
\texttt{gpt-6-luna} & 97.6 & 87.3 & 95.5 / 79.0 & 96.4 / 73.1 & 98.5 / 93.1 & 99.3 / 99.8 \\
\texttt{gemini-3.8-flash} & 97.5 & 87.0 & 95.4 / 79.0 & 96.3 / 76.1 & 98.5 / 91.0 & 99.1 / 99.8 \\
\texttt{claude-sonnet-4-6} & 97.2 & 85.7 & 95.2 / 77.2 & 95.5 / 72.2 & 98.5 / 90.5 & 98.5 / 99.8 \\
\bottomrule
\end{tabular}
\end{table}

Precision is at least 97\% for all four attributors. The three newer
models have higher recall than \texttt{gpt-4o-mini}; recall is lowest on breast
and thyroid for every attributor.

\paragraph{Policy rankings under different attributors.}
We re-attributed the same agent reports with \texttt{gpt-6-luna} and
\texttt{gemini-3.8-flash}, holding the report text fixed. We use replicate~1
and the first 20 cases per family shared by all rows. An attributor never reads
reports from its own provider: \texttt{claude-sonnet-4-6} attributes the
reports of GPT agents under \texttt{gpt-4o-mini} and \texttt{gpt-6-luna}, and
those of Gemini agents under \texttt{gemini-3.8-flash}.
Table~\ref{tab:g7-rank} gives each policy's unsupported negatives per report
and its rank under each attributor.

\begin{table}[h]
\centering
\caption{Unsupported negatives per report (U.N.) and rank under three
attributors, on the same reports (replicate~1, first 20 cases per family; 80
reports per row, 320 for SFT$\rightarrow$GRPO, 73--79 for
\texttt{gpt-5.4-mini}, \texttt{gpt-5.5} and \texttt{qwen3.7-plus}). Rank~1 has
the fewest unsupported negatives among these 22 rows. Ranks use unrounded
values; tied rows share a rank.
GPT agents are attributed by \texttt{claude-sonnet-4-6} under both
\texttt{gpt-4o-mini} and \texttt{gpt-6-luna}, so their U.N.\ is the same in
those two columns. \texttt{kimi-k3} and \texttt{doubao-seed-2.0-pro} were not
part of this comparison. Values are on this subset and differ from
Table~\ref{tab:report}.}
\label{tab:g7-rank}
\scriptsize
\setlength{\tabcolsep}{4pt}
\begin{tabular}{lcccccc}
\toprule
 & \multicolumn{2}{c}{\texttt{gpt-4o-mini} (baseline)} & \multicolumn{2}{c}{\texttt{gpt-6-luna}} & \multicolumn{2}{c}{\texttt{gemini-3.8-flash}} \\
\cmidrule(lr){2-3}\cmidrule(lr){4-5}\cmidrule(lr){6-7}
Policy & U.N.\ $\downarrow$ & Rank & U.N.\ $\downarrow$ & Rank & U.N.\ $\downarrow$ & Rank \\
\midrule
\texttt{gpt-4o-mini} & 0.09 & 4 & 0.09 & 2 & 0.17 & 4 \\
\texttt{gpt-5.4-mini} & 0.78 & 8 & 0.78 & 14 & 0.75 & 13 \\
\texttt{gpt-5.5} & 0.81 & 10 & 0.81 & 15 & 0.26 & 5 \\
\texttt{claude-sonnet-4-6} & 0.89 & 13 & 0.42 & 10 & 0.68 & 11 \\
\texttt{claude-sonnet-5} & 1.99 & 22 & 0.99 & 16 & 1.43 & 16 \\
\texttt{claude-opus-5} & 1.65 & 21 & 0.30 & 8 & 1.54 & 18 \\
\texttt{gemini-3.1-pro} & 0.80 & 9 & 0.42 & 10 & 0.47 & 7 \\
\texttt{gemini-3.8-flash} & 0.57 & 5 & 0.35 & 9 & 0.36 & 6 \\
\texttt{grok-4.6} & 1.25 & 17 & 0.12 & 3 & 0.51 & 10 \\
\texttt{glm-5.3} & 0.81 & 11 & 0.19 & 6 & 0.50 & 9 \\
\texttt{deepseek-v4-pro} (thinking off) & 0.66 & 6 & 0.71 & 13 & 0.78 & 14 \\
\texttt{qwen3.6-plus} (thinking off) & 1.50 & 20 & 1.98 & 21 & 2.19 & 21 \\
\texttt{qwen3.7-plus} (thinking off) & 1.13 & 16 & 1.68 & 20 & 1.90 & 20 \\
\texttt{qwen3.8-max} (thinking off) & 0.68 & 7 & 0.24 & 7 & 0.49 & 8 \\
\midrule
\texttt{Qwen3-1.7B} & 0.00 & 1 & 0.00 & 1 & 0.00 & 1 \\
\texttt{Qwen3-4B} & 0.88 & 12 & 0.64 & 12 & 0.75 & 12 \\
\texttt{Qwen3-8B} & 1.27 & 19 & 1.21 & 18 & 1.69 & 19 \\
\texttt{Qwen3-14B} & 1.04 & 15 & 1.21 & 18 & 1.44 & 17 \\
\texttt{Qwen3-30B-A3B} & 1.26 & 18 & 2.36 & 22 & 2.46 & 22 \\
\midrule
SFT & 0.05 & 2 & 0.16 & 5 & 0.14 & 3 \\
GRPO & 1.02 & 14 & 0.99 & 16 & 1.14 & 15 \\
SFT $\rightarrow$ GRPO & 0.08 & 3 & 0.12 & 3 & 0.11 & 2 \\
\bottomrule
\end{tabular}
\end{table}

We can see that \texttt{Qwen3-1.7B}, SFT, SFT$\rightarrow$GRPO and
\texttt{gpt-4o-mini} have the fewest unsupported negatives under the baseline
and stay in the top five under every attributor. \texttt{qwen3.6-plus},
\texttt{Qwen3-30B-A3B} and \texttt{Qwen3-8B} rank 18th or lower under every
attributor. Middle ranks move more. For example, \texttt{claude-opus-5} is
21st under the baseline, 8th under \texttt{gpt-6-luna} and 18th under
\texttt{gemini-3.8-flash}.

\end{document}